\pdfoutput=1
\newif\ifarxiv
\arxivtrue %

\documentclass{article}
\usepackage{iclr2027_conference,times}
\ifarxiv\iclrfinalcopy\fi

\usepackage{amsmath,amsfonts,bm}

\def\eqref#1{equation~\ref{#1}}

\def\1{\bm{1}}

\DeclareMathAlphabet{\mathsfit}{\encodingdefault}{\sfdefault}{m}{sl}
\SetMathAlphabet{\mathsfit}{bold}{\encodingdefault}{\sfdefault}{bx}{n}

\usepackage{hyperref}
\hypersetup{hidelinks}
\ifarxiv\hypersetup{pdftitle={Reading Point Tracks from Frozen Video Diffusion Transformers},pdfauthor={Luca Scharr, Paolo Favaro}}\fi
\usepackage{url}
\usepackage{booktabs}
\usepackage{array}
\usepackage{graphicx}
\usepackage{amsmath,amssymb}
\usepackage{placeins}
\newcommand{\notrep}{-} %
\newcommand{\nopred}{$\varnothing$} %
\newcommand{\supf}{\textbf{S}}
\newcommand{\selfs}{\textbf{V}}
\newcommand{\zeros}{\textbf{Z}}
\ifarxiv\else\usepackage{review}\fi

\newcommand{\OursAJ}{45.31}  %
\newcommand{\OursDelta}{61.29}  %
\newcommand{\DiffTrackKinDelta}{36.35}  %
\newcommand{\PPKinAJ}{27.36}  %
\newcommand{\PPKinDelta}{41.51}  %
\newcommand{\PPKinOA}{71.39}  %
\newcommand{\HeFTcogDavAJ}{39.54}  %
\newcommand{\HeFTcogDavDelta}{54.14}  %
\newcommand{\HeFTcogDavOA}{81.46}  %
\newcommand{\HeFTcogKinAJ}{29.33}  %
\newcommand{\HeFTcogKinDelta}{46.78}  %
\newcommand{\HeFTcogKinOA}{72.15}  %
\newcommand{\HeFTwanDavAJ}{41.27}  %
\newcommand{\HeFTwanDavDelta}{55.94}  %
\newcommand{\HeFTwanDavOA}{80.09}  %
\newcommand{\HeFTwanKinAJ}{30.06}  %
\newcommand{\HeFTwanKinDelta}{47.68}  %
\newcommand{\HeFTwanKinOA}{73.63}  %
\newcommand{\HeFTcosmosDavAJ}{48.61}  %
\newcommand{\HeFTcosmosDavDelta}{63.50}  %
\newcommand{\HeFTcosmosDavOA}{82.47}  %
\newcommand{\HeFTcosmosKinAJ}{36.64}  %
\newcommand{\HeFTcosmosKinDelta}{54.47}  %
\newcommand{\HeFTcosmosKinOA}{78.60}  %
\newcommand{\CTthreeDavAJ}{64.45}  %
\newcommand{\CTthreeDavDelta}{77.13}  %
\newcommand{\CTthreeDavOA}{90.90}  %
\newcommand{\CTthreeKinAJ}{54.35}  %
\newcommand{\CTthreeKinDelta}{65.99}  %
\newcommand{\CTthreeKinOA}{89.43}  %
\newcommand{\TAPNextDavAJ}{64.48}  %
\newcommand{\TAPNextDavDelta}{77.29}  %
\newcommand{\TAPNextDavOA}{91.71}  %
\newcommand{\TAPNextKinAJ}{54.94}  %
\newcommand{\TAPNextKinDelta}{65.23}  %
\newcommand{\TAPNextKinOA}{90.06}  %
\newcommand{\OptCWMDavAJ}{46.50}  %
\newcommand{\OptCWMDavDelta}{62.05}  %
\newcommand{\OptCWMDavOA}{80.07}  %
\newcommand{\OptCWMKinAJ}{43.70}  %
\newcommand{\OptCWMKinDelta}{53.74}  %
\newcommand{\OptCWMKinOA}{84.45}  %
\newcommand{\DIFTDavAJ}{21.51}  %
\newcommand{\DIFTDavDelta}{39.55}  %
\newcommand{\DIFTDavOA}{69.71}  %
\newcommand{\DIFTKinAJ}{15.10}  %
\newcommand{\DIFTKinDelta}{25.56}  %
\newcommand{\DIFTKinOA}{63.17}  %
\newcommand{\PPaj}{42.21}  %
\newcommand{\PPdelta}{57.29}  %
\newcommand{\PPoa}{82.90}  %
\newcommand{\DiffTrackPaperDelta}{46.30}  %
\newcommand{\PPwanSmallDelta}{58.77}  %
\newcommand{\PPwanLargeDelta}{63.47}  %
\newcommand{\HiresAJ}{39.93}  %
\newcommand{\HiresDelta}{56.37}  %
\newcommand{\HiresOA}{70.52}  %
\newcommand{\OursKinAJ}{44.00}  %
\newcommand{\OursKinDelta}{59.53}  %
\newcommand{\OursKinOA}{79.08}  %
\newcommand{\BBWanKinAJ}{38.98}  %
\newcommand{\BBWanKinDelta}{53.10}  %
\newcommand{\BBWanKinOA}{79.55}  %
\newcommand{\BBCosKinAJ}{39.63}  %
\newcommand{\BBCosKinDelta}{54.70}  %
\newcommand{\BBCosKinOA}{77.58}  %
\newcommand{\PPWanScaleGain}{+4.70}  %
\newcommand{\NumGridCells}{1,098}  %
\newcommand{\AblRefDelta}{69.72}  %
\newcommand{\AblBlocksFifteenSeventeen}{68.54}  %
\newcommand{\AblBlocksSeventeenTwenty}{66.69}  %
\newcommand{\AblBlocksThree}{67.01}  %
\newcommand{\KubricClips}{20}  %
\newcommand{\CachedAJdrop}{1.27}  %
\newcommand{\BBWanBlock}{18}  %
\newcommand{\BBWanT}{129}  %
\newcommand{\BBWanBeta}{2}  %
\newcommand{\BBWanDavisAJ}{43.64}  %
\newcommand{\BBWanDavisDelta}{57.42}  %
\newcommand{\BBWanDavisOA}{79.22}  %
\newcommand{\BBCogBlock}{17}  %
\newcommand{\BBCogT}{19}  %
\newcommand{\BBCogBeta}{2}  %
\newcommand{\BBCosBlock}{26}  %
\newcommand{\BBCosT}{308}  %
\newcommand{\BBCosBeta}{1}  %
\newcommand{\BBCosDavisAJ}{39.73}  %
\newcommand{\BBCosDavisDelta}{54.83}  %
\newcommand{\BBCosDavisOA}{74.64}  %
\newcommand{\KLdelta}{65.20}  %
\newcommand{\KLaj}{44.16}  %
\newcommand{\KLoa}{74.58}  %
\newcommand{\KineticsClipsFull}{1,147}  %
\newcommand{\KineticsClipsOurs}{1,144}  %
\newcommand{\CTKineticsPaperAJ}{54.70}  %
\newcommand{\CTKineticsAJ}{55.06}  %
\newcommand{\EvalRes}{256}  %
\newcommand{\DavisVideos}{30}  %
\newcommand{\DiagCogUniform}{57.70}  %
\newcommand{\DiagCogFixed}{56.56}  %
\newcommand{\DiagCogVideo}{58.77}  %
\newcommand{\DiagCogQuery}{66.04}  %
\newcommand{\DiagWanUniform}{56.51}  %
\newcommand{\DiagWanFixed}{56.91}  %
\newcommand{\DiagWanVideo}{58.38}  %
\newcommand{\DiagWanQuery}{63.37}  %
\newcommand{\DiagCosUniform}{54.72}  %
\newcommand{\DiagCosFixed}{50.37}  %
\newcommand{\DiagCosVideo}{52.30}  %
\newcommand{\DiagCosQuery}{57.81}  %
\newcommand{\HeadlineSeconds}{18.77}  %
\newcommand{\KLForwardSeconds}{0.230}  %
\newcommand{\KLProjectedHoursVideo}{7.45}  %
\newcommand{\KLMaskForwardSeconds}{0.262}  %
\newcommand{\KLMaskProjectedHoursVideo}{8.49}  %
\newcommand{\AuditedDavisFrames}{1,999}  %
\newcommand{\AuditedDavisQueries}{650}  %
\newcommand{\AuditedDavisEntries}{38,881}  %
\newcommand{\AuditedHeadlineForwards}{1,040}  %
\newcommand{\AuditedKLForwards}{3,499,290}  %
\newcommand{\AuditedCachedForwards}{277}  %
\newcommand{\MixBestScore}{66.05}  %
\newcommand{\MixReferenceScore}{65.94}  %
\newcommand{\ciCachedAJdrop}{[0.66, 1.91]}  %
\newcommand{\ciMixBestDrop}{[-0.28, 0.05]}  %
\newcommand{\ciHiresGainDelta}{[-0.29, 3.37]}  %
\newcommand{\ciHiresGainOA}{[-6.37, -2.16]}  %

\newcommand{\RevHeFTCogDavAJ}{32.11}  %
\newcommand{\RevHeFTCogDavDelta}{47.44}  %
\newcommand{\RevHeFTCogDavOA}{77.99}  %
\newcommand{\RevHeFTOwnCogDavAJ}{38.56}  %
\newcommand{\RevHeFTCogKinAJ}{25.37}  %
\newcommand{\RevOursCogKinAJ}{44.00}  %
\newcommand{\RevLeadCogKinAJ}{+18.62}  %
\newcommand{\ciRevLeadCogKinAJ}{[+18.06, +19.20]}  %
\newcommand{\RevHeFTCogKinDelta}{42.15}  %
\newcommand{\RevOursCogKinDelta}{59.53}  %
\newcommand{\RevHeFTCogKinOA}{71.64}  %
\newcommand{\RevOursCogKinOA}{79.08}  %
\newcommand{\RevHeFTOwnCogKinAJ}{25.82}  %
\newcommand{\RevClipsCogKin}{1,144}  %
\newcommand{\RevHeFTWanDavAJ}{34.33}  %
\newcommand{\RevLeadWanDavAJ}{+9.31}  %
\newcommand{\ciRevLeadWanDavAJ}{[+6.91, +11.70]}  %
\newcommand{\RevHeFTWanDavDelta}{48.94}  %
\newcommand{\RevHeFTWanDavOA}{79.04}  %
\newcommand{\RevHeFTOwnWanDavAJ}{39.55}  %
\newcommand{\RevHeFTWanKinAJ}{26.21}  %
\newcommand{\RevOursWanKinAJ}{38.98}  %
\newcommand{\RevLeadWanKinAJ}{+12.77}  %
\newcommand{\ciRevLeadWanKinAJ}{[+12.29, +13.23]}  %
\newcommand{\RevHeFTWanKinDelta}{43.23}  %
\newcommand{\RevOursWanKinDelta}{53.10}  %
\newcommand{\RevHeFTWanKinOA}{71.20}  %
\newcommand{\RevOursWanKinOA}{79.55}  %
\newcommand{\RevHeFTOwnWanKinAJ}{26.35}  %
\newcommand{\RevClipsWanKin}{1,144}  %
\newcommand{\RevHeFTCosDavAJ}{41.47}  %
\newcommand{\RevLeadCosDavAJ}{-1.54}  %
\newcommand{\ciRevLeadCosDavAJ}{[-4.81, +1.82]}  %
\newcommand{\RevHeFTCosDavDelta}{58.07}  %
\newcommand{\RevHeFTCosDavOA}{79.19}  %
\newcommand{\RevHeFTOwnCosDavAJ}{47.77}  %
\newcommand{\RevHeFTCommonCogDavAJ}{31.79}  %
\newcommand{\RevCommonShiftCogDavAJ}{-0.32}  %
\newcommand{\ciRevCommonShiftCogDavAJ}{[-1.07, +0.52]}  %
\newcommand{\RevHeFTCommonCogDavDelta}{47.01}  %
\newcommand{\RevHeFTCommonCogDavOA}{77.88}  %
\newcommand{\RevRmCosBandAJ}{-1.19}  %
\newcommand{\ciRevRmCosBandAJ}{[-1.85, -0.56]}  %
\newcommand{\RevBandCosDavAJ}{+3.30}  %
\newcommand{\ciRevBandCosDavAJ}{[+2.70, +3.95]}  %
\newcommand{\RevBandAbsCosDavAJ}{43.03}  %
\newcommand{\RevLeadLowresCosDavAJ}{-1.74}  %
\newcommand{\RevLeadBandCosDavAJ}{+1.56}  %
\newcommand{\ciRevLeadBandCosDavAJ}{[-1.45, +4.69]}  %
\newcommand{\RevBandEdgeCos}{0.05}  %
\newcommand{\RevBandWanDavAJ}{-0.04}  %
\newcommand{\ciRevBandWanDavAJ}{[-0.71, +0.57]}  %
\newcommand{\RevBandWanDavDelta}{-1.15}  %
\newcommand{\ciRevBandWanDavDelta}{[-1.93, -0.47]}  %
\newcommand{\RevBandEdgeWan}{0.15}  %
\newcommand{\RevDiffTrackAJ}{33.46}  %
\newcommand{\RevDiffTrackDelta}{45.04}  %
\newcommand{\RevDiffTrackOA}{74.14}  %
\newcommand{\RevRgbStackAJ}{54.21}  %
\newcommand{\RevRgbStackVideos}{50}  %
\newcommand{\RevRgbStackQueries}{1,498}  %
\newcommand{\RevRgbStackCoTrAJ}{74.49}  %
\newcommand{\RevLeadDiffTrackKinSubAJ}{+8.97}  %
\newcommand{\ciRevLeadDiffTrackKinSubAJ}{[+8.03, +9.93]}  %
\newcommand{\RevBandCosKinSubAJ}{+3.24}  %
\newcommand{\ciRevBandCosKinSubAJ}{[+2.69, +3.82]}  %
\newcommand{\RevBandCosKinSubDelta}{+1.91}  %
\newcommand{\ciRevBandCosKinSubDelta}{[+1.49, +2.33]}  %
\newcommand{\CxDirectionWanBwdMaskDelta}{+1.06} %
\newcommand{\ciCxDirectionWanBwdMaskDelta}{[-0.04, +2.20]} %
\newcommand{\CxSelectionDavisAJ}{45.33} %
\newcommand{\CxHeFTInitialCogAJ}{38.45} %
\newcommand{\CxHeFTInitialGap}{1.09} %
\newcommand{\CxReleaseCogAJ}{+12.28} %
\newcommand{\ciCxReleaseCogAJ}{[+8.19, +16.51]} %
\newcommand{\CxReleaseCogOursAJ}{50.85} %
\newcommand{\CxReleaseWanAJ}{+8.53} %
\newcommand{\ciCxReleaseWanAJ}{[+5.95, +11.20]} %
\newcommand{\CxReleaseWanOursAJ}{48.08} %
\newcommand{\CxReleaseCosAJ}{-2.82} %
\newcommand{\ciCxReleaseCosAJ}{[-6.21, +0.75]} %
\newcommand{\CxReleaseCosOursAJ}{44.95} %
\newcommand{\CxScaleCosOA}{+4.35} %
\newcommand{\ciCxScaleCosOA}{[+1.74, +7.02]} %
\newcommand{\CxRgbSingleJointAJ}{+0.11} %
\newcommand{\ciCxRgbSingleJointAJ}{[-0.54, +0.77]} %
\newcommand{\CxKinSubsetQueries}{5589} %
\newcommand{\CxBandCosKinFixedGain}{+3.22} %
\newcommand{\ciCxBandCosKinFixedGain}{[+2.66, +3.81]} %
\newcommand{\CxBandCosKinRecalGain}{+0.02} %
\newcommand{\ciCxBandCosKinRecalGain}{[-0.07, +0.12]} %
\newcommand{\CxMainCogDavAJ}{45.21} %
\newcommand{\CxLeadHeFTCogDavAJ}{+13.10} %
\newcommand{\ciCxLeadHeFTCogDavAJ}{[+9.28, +17.29]} %
\newcommand{\CxLeadCommonHeFTCogDavAJ}{+13.43} %
\newcommand{\ciCxLeadCommonHeFTCogDavAJ}{[+9.66, +17.59]} %
\newcommand{\CxLeadDiffTrackCogDavAJ}{+11.75} %
\newcommand{\ciCxLeadDiffTrackCogDavAJ}{[+9.25, +14.62]} %
\newcommand{\CxMainCogDavDelta}{61.27} %
\newcommand{\CxMainCogDavOA}{76.14} %
\newcommand{\CxCosInputNativeAJ}{41.47} %
\newcommand{\CxCosInputCommonAJ}{39.73} %
\newcommand{\CxCosInputOursAJ}{39.93} %
\newcommand{\CxCosInputLeadAJ}{+0.20} %
\newcommand{\ciCxCosInputLeadAJ}{[-2.78, +3.27]} %
\newcommand{\CxCosInputShiftAJ}{-1.75} %
\newcommand{\ciCxCosInputShiftAJ}{[-3.02, -0.66]} %
\newcommand{\CxCosKinSubHeFTAJ}{28.05} %
\newcommand{\CxCosKinSubOursAJ}{35.83} %
\newcommand{\CxCosKinSubLeadAJ}{+7.78} %
\newcommand{\ciCxCosKinSubLeadAJ}{[+6.69, +8.87]} %
\newcommand{\CxCosInputNativeDelta}{58.07} %
\newcommand{\CxCosInputCommonDelta}{56.82} %
\newcommand{\CxCosInputOursDelta}{56.37} %
\newcommand{\CxCosKinSubHeFTDelta}{47.21} %
\newcommand{\CxCosKinSubOursDelta}{50.90} %
\newcommand{\CxCosInputNativeOA}{79.19} %
\newcommand{\CxCosInputCommonOA}{79.00} %
\newcommand{\CxCosInputOursOA}{70.52} %
\newcommand{\CxCosInputLeadOA}{-8.48} %
\newcommand{\ciCxCosInputLeadOA}{[-13.73, -4.04]} %
\newcommand{\CxCosKinSubHeFTOA}{68.98} %
\newcommand{\CxCosKinSubOursOA}{75.37} %
\newcommand{\CxWanInputNativeAJ}{34.33} %
\newcommand{\CxWanInputCommonAJ}{33.19} %
\newcommand{\CxWanInputOursAJ}{43.64} %
\newcommand{\CxWanInputLeadAJ}{+10.45} %
\newcommand{\ciCxWanInputLeadAJ}{[+8.27, +12.65]} %
\newcommand{\CxWanInputShiftAJ}{-1.14} %
\newcommand{\ciCxWanInputShiftAJ}{[-1.95, -0.42]} %
\newcommand{\CxWanInputNativeDelta}{48.94} %
\newcommand{\CxWanInputCommonDelta}{48.05} %
\newcommand{\CxWanInputOursDelta}{57.42} %
\newcommand{\CxWanInputNativeOA}{79.04} %
\newcommand{\CxWanInputCommonOA}{77.16} %
\newcommand{\CxWanInputOursOA}{79.22} %
\newcommand{\CxDiTrackerDavAJ}{64.80} %
\newcommand{\CxDiTrackerDavDelta}{78.00} %
\newcommand{\CxDiTrackerDavOA}{89.00} %
\newcommand{\CxDiTrackerKinAJ}{55.20} %
\newcommand{\CxDiTrackerKinDelta}{68.30} %
\newcommand{\CxDiTrackerKinOA}{86.30} %
\newcommand{\CxLocalGain}{+13.56} %
\newcommand{\ciCxLocalGain}{[+11.31, +15.95]} %
\newcommand{\CxSourceArgmaxGain}{+2.31} %
\newcommand{\CxSourceLocalGain}{+12.13} %
\newcommand{\CxInteraction}{+9.82} %
\newcommand{\ciCxInteraction}{[+7.84, +12.06]} %
\newcommand{\CxSubtokenGain}{12.42} %
\newcommand{\ciCxSubtokenGain}{[10.20, 14.78]} %
\newcommand{\CxTokenChoiceGain}{+1.15} %
\newcommand{\ciCxTokenChoiceGain}{[+0.71, +1.62]} %
\newcommand{\CxDecoderCurrentDav}{61.27} %
\newcommand{\CxWanLocalGain}{+11.18} %
\newcommand{\ciCxWanLocalGain}{[+9.40, +13.00]} %
\newcommand{\CxWanInteraction}{+7.91} %
\newcommand{\ciCxWanInteraction}{[+6.32, +9.62]} %
\newcommand{\CxWanSubtokenGain}{10.06} %
\newcommand{\ciCxWanSubtokenGain}{[8.53, 11.64]} %
\newcommand{\CxWanDecoderRefDelta}{57.40} %
\newcommand{\CxHeadGain}{+2.90} %
\newcommand{\ciCxHeadGain}{[+2.24, +3.59]} %
\newcommand{\CxOracleGap}{+4.51} %
\newcommand{\ciCxOracleGap}{[+3.42, +5.58]} %
\newcommand{\CxRhoPeak}{0.432} %
\newcommand{\ciCxRhoPeak}{[0.394, 0.469]} %
\newcommand{\CxVisOracleDav}{50.70} %
\newcommand{\CxVisGapDav}{+5.48} %
\newcommand{\ciCxVisGapDav}{[+3.84, +7.31]} %
\newcommand{\CxVisOracleKin}{48.60} %
\newcommand{\CxVisGapKin}{+4.60} %
\newcommand{\ciCxVisGapKin}{[+4.31, +4.90]} %
\newcommand{\CxCosHeFTFalseOcc}{12.87} %
\newcommand{\CxCosHeFTMissedOcc}{54.23} %
\newcommand{\CxCosOursFalseOcc}{31.64} %
\newcommand{\CxCosOursMissedOcc}{26.64} %
\newcommand{\CxCosOracleDifference}{-2.38} %
\newcommand{\ciCxCosOracleDifference}{[-5.71, +1.15]} %
\newcommand{\CxCalOneMin}{41.31} %
\newcommand{\CxCalOneMax}{45.47} %
\newcommand{\CxCalFiveMin}{44.77} %
\newcommand{\CxCalFiveMax}{45.47} %
\newcommand{\CxCosKkGain}{-4.33} %
\newcommand{\CxCosBandGain}{+5.11} %
\newcommand{\ciCxCosBandGain}{[+3.99, +6.37]} %
\newcommand{\CxCosLayerStepGain}{-30.90} %
\newcommand{\CxCosAllAj}{20.50} %
\newcommand{\CxBandKubCosGain}{+0.87} %
\newcommand{\CxBandCosFixedGain}{+3.09} %
\newcommand{\ciCxBandCosFixedGain}{[+2.56, +3.71]} %
\newcommand{\CxBandCosRecalGain}{+0.21} %
\newcommand{\ciCxBandCosRecalGain}{[-0.12, +0.51]} %
\newcommand{\CxBandKubWanGain}{+0.41} %
\newcommand{\CxBandLeadWanAJ}{+9.27} %
\newcommand{\ciCxBandLeadWanAJ}{[+6.81, +11.71]} %
\newcommand{\CxHeFTSearchCheck}{+0.00} %
\newcommand{\ciCxHeFTSearchCheck}{[+0.00, +0.01]} %
\newcommand{\CxSizeCogLargeFixedGain}{+2.94} %
\newcommand{\ciCxSizeCogLargeFixedGain}{[+1.45, +4.46]} %
\newcommand{\CxSizeWanSmallFixedGain}{+0.41} %
\newcommand{\ciCxSizeWanSmallFixedGain}{[-0.83, +1.68]} %
\newcommand{\CxSizeWanLargeFixedGain}{+6.90} %
\newcommand{\ciCxSizeWanLargeFixedGain}{[+5.55, +8.40]} %
\newcommand{\CxReviewHeadAJ}{+2.28} %
\newcommand{\ciCxReviewHeadAJ}{[+1.51, +3.09]} %
\newcommand{\CxReviewScoreAJ}{+0.07} %
\newcommand{\ciCxReviewScoreAJ}{[-0.10, +0.26]} %
\newcommand{\CxReviewPeakAJ}{45.21} %
\newcommand{\CxReviewUniformAJ}{42.94} %
\newcommand{\CxReviewHeadDelta}{+2.90} %
\newcommand{\ciCxReviewHeadDelta}{[+2.24, +3.59]} %
\newcommand{\CxReviewPeakDelta}{61.27} %
\newcommand{\CxReviewUniformDelta}{58.37} %
\newcommand{\CxReviewHeadOA}{-0.27} %
\newcommand{\ciCxReviewHeadOA}{[-1.15, +0.62]} %
\newcommand{\CxReviewPeakOA}{76.14} %
\newcommand{\CxReviewUniformOA}{76.41} %
\newcommand{\RbHeftTrackerDelta}{47.32} %
\newcommand{\RbHeadKKGain}{-1.64} %
\newcommand{\RbHeadQKGain}{+0.78} %
\newcommand{\RbAllQKConfDelta}{47.19} %
\newcommand{\RbReadoutMinGain}{-1.64} %
\newcommand{\RbReadoutMaxGain}{+1.79} %
\newcommand{\RbConfGainQK}{0.94} %
\newcommand{\RbConfGainKK}{1.77} %
\newcommand{\RbFullGap}{13.95} %
\newcommand{\RbSplitRefDelta}{61.29} %
\newcommand{\RbSplitBlockDrop}{4.09} %
\newcommand{\RbSplitNoiseDrop}{1.01} %
\newcommand{\RbSplitCachedDrop}{1.06} %
\newcommand{\RbSplitConsecDrop}{13.41} %
\newcommand{\RbSplitConsecShortDrop}{19.91} %
\newcommand{\RbSplitAllDelta}{46.24} %
\newcommand{\RbSplitAllVsHeftFeat}{0.95} %
\newcommand{\RbDinoThreeDelta}{47.48} %
\newcommand{\RbDinoTwoDelta}{52.89} %
\newcommand{\RbDinoTwoGapAbs}{8.38} %
\newcommand{\RbSdThreeDelta}{45.91} %
\newcommand{\RbSdThreeTimestepRange}{0.54} %
 
\title{Reading Point Tracks from\\Frozen Video Diffusion Transformers}

\ifarxiv
\author{Luca Scharr \\
University of Bern \\
\texttt{luca.scharr@unibe.ch}
\And
Paolo Favaro \\
University of Bern}
\else
\author{Anonymous authors\\Paper under double-blind review}
\fi

\begin{document}
\maketitle
\ifarxiv
\lhead{}
\renewcommand{\headrulewidth}{0pt}
\vspace{-1.2em}
{\centering\href{https://luca-scharr.github.io/frozen-dit-tracks/}{\includegraphics[height=13pt]{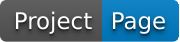}}\hspace{6pt}%
\href{https://github.com/luca-scharr/frozen-dit-tracks}{\includegraphics[height=13pt]{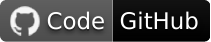}}\par}
\vspace{0.4em}
\fi

\begin{abstract}
We show that readout design substantially improves point tracking from frozen video diffusion transformers, without training a tracking network.
Our readout combines confidence-weighted attention heads, bilinear source sampling, local position decoding and visibility estimation from one transformer block.
All settings are selected on \KubricClips{} labelled synthetic clips and transferred unchanged to real videos.
CogVideoX-2B reaches \CxMainCogDavAJ{} average Jaccard (AJ) on TAP-Vid DAVIS and \OursKinAJ{} on Kinetics.
Evaluating released HeFT on the same videos, queries and checkpoints with the official TAP-Vid first-query metric establishes gains on both benchmarks for CogVideoX and Wan, including \RevLeadCogKinAJ{} and \RevLeadWanKinAJ{} AJ on Kinetics.
Controlled ablations on both backbones show why localisation improves: bilinear source sampling and local decoding reinforce each other, and most of the local-decoding gain comes from predicting positions between token centres.
On CogVideoX, confidence weighting further improves head aggregation, whereas tested block combinations give no clear gain on the synthetic selection set.
Across six checkpoints from three generator families, larger models do not consistently improve tracking under this readout.
Our readout improves zero-shot correspondence estimation while keeping the video generator frozen. \end{abstract}

\section{Introduction}
\label{sec:intro}
Point tracking follows physical locations as their position, appearance and visibility change.
Dedicated trackers learn this task from synthetic trajectories and real videos, including pseudo-labelled data~\citep{cotracker3}.
Video generators offer another source of motion representations: they learn from large image and video collections without trajectory annotations~\citep{cogvideox2024,wan2025}.
Reading correspondences from these models reuses that pretraining without fitting a separate tracking network.
It also provides a direct test of the motion information learned for video synthesis.

DiffTrack and HeFT demonstrate that internal video-generator features support correspondence~\citep{difftrack2025,heft2025}.
Turning those features into precise tracks requires decoding positions between tokens, combining features from different heads and deciding whether a match is visible.
A poor readout can therefore understate the correspondence information in otherwise useful frozen features.
We study which readout operations improve tracking, which effects interact, where the gain over prior frozen-generator trackers comes from, and how tracking accuracy changes with generator size.

\begin{figure}[t]
\centering
\includegraphics[width=\linewidth]{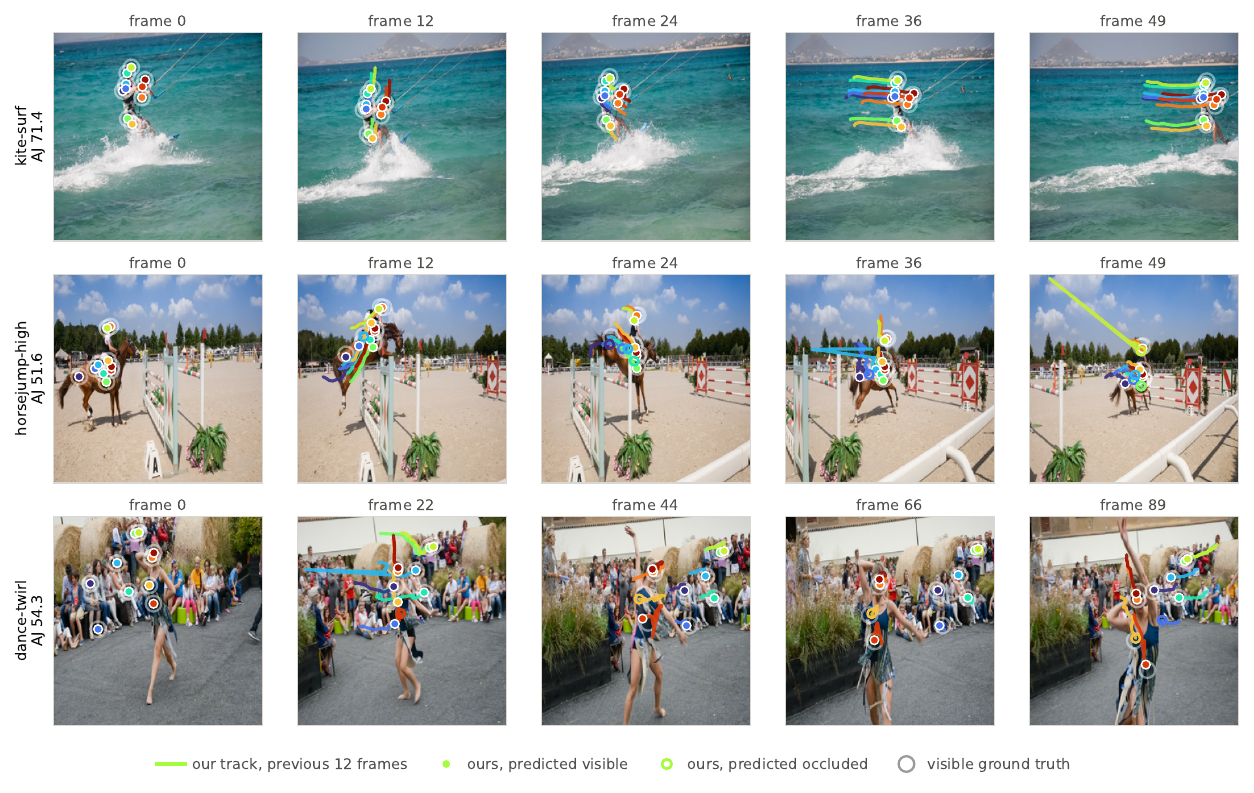}
\caption{\textbf{Point tracking with a frozen video generator.}
CogVideoX-2B predictions on three DAVIS videos.
Colours identify tracks; lines show the preceding 12 frames.
Filled/hollow markers denote predicted visibility/occlusion; pale rings mark visible ground truth.
Ten frame-zero queries are shown per video; each displayed video's AJ scores its full set of 25 queries over evaluated frames.
The examples include accurate motion and transient mismatches.}
\label{fig:qualitative}
\end{figure}

Building on DiffTrack's query-key matching, we read one frozen attention block and share extraction and matching across queries at the same frame.
Hyperparameters selected on labelled synthetic clips transfer unchanged to real-video benchmarks.
Figure~\ref{fig:qualitative} shows example tracks from our approach compared to ground truth.

\textbf{Our contributions are:}
\begin{itemize}
\item \textbf{A simplified tracking readout from frozen generative features.}
We combine heads according to matching confidence, sample matching maps at continuous query locations, decode positions locally and estimate visibility from scores and cycle consistency (Figure~\ref{fig:method}).
CogVideoX-2B reaches \CxMainCogDavAJ{} average Jaccard on DAVIS and \OursKinAJ{} on Kinetics with the same synthetic calibration.

\item \textbf{Controlled improvements over frozen-generator trackers.}
Using identical videos, queries, checkpoints and the official TAP-Vid first-query metric, our readout improves on released HeFT by \CxLeadHeFTCogDavAJ{} AJ on CogVideoX and \RevLeadWanDavAJ{} on Wan on DAVIS (Table~\ref{tab:matched}).
The gains increase to \RevLeadCogKinAJ{} and \RevLeadWanKinAJ{} on the same \RevClipsCogKin{} Kinetics clips.
Additional controls preserve the DAVIS advantages under identical input preprocessing and HeFT's own evaluator.
The gain comes from extraction rather than decoding: on HeFT's own features our decoder changes $\delta$ by \RbReadoutMinGain{} to \RbReadoutMaxGain{}, whereas processing the query frame jointly with targets from across the whole video accounts for \RbSplitConsecDrop{}, and image backbones, which lack this joint attention, stay below CogVideoX-2B under the same readout (Appendices~\ref{app:heft_attribution} and~\ref{app:image_baselines}).

\item \textbf{An explanation of localisation gains and the limits of scaling.}
Factorial ablations on CogVideoX and Wan show that bilinear source sampling and local decoding reinforce each other, with most of the decoding gain coming from positions between token centres.
We test whether confidence identifies useful heads and whether combining heads or blocks improves correspondence.
Evaluating six checkpoints across three model families shows that larger generators do not consistently improve tracking under this readout.
\end{itemize}

\section{Related work}
\label{sec:related}
\paragraph{Point tracking.}
TAP-Vid evaluates point trajectories and visibility across videos with motion, deformation and occlusion~\citep{tapvid2022}.
TAPIR combines per-frame matching with temporal refinement~\citep{tapir2023}.
CoTracker3 trains a tracking model with synthetic data and pseudo-labelled real videos~\citep{cotracker3}; TAPNext formulates tracking as sequential token decoding~\citep{tapnext2025}.
Their reported results provide trained references for our setting.
Without tracking annotations, contrastive random walks train cycle-consistent matching~\citep{gmrw2024}, while Opt-CWM learns counterfactual probes~\citep{optcwm2025}.
Our readout uses synthetic annotations for selection but trains no tracking parameters.

\paragraph{Correspondence from generative representations.}
DIFT demonstrates that image-diffusion features support several forms of correspondence without task-specific fine-tuning~\citep{dift2023}.
Diffusion Hyperfeatures learns to aggregate features across layers and timesteps for semantic correspondence~\citep{hyperfeatures2023}.
Track4Gen jointly trains video generation and point tracking to improve temporal consistency~\citep{track4gen2025}.
TED propagates first-frame object labels with features from a pretrained video diffusion UNet at high noise levels, which it finds encode motion, and separates visually similar objects without tracking supervision~\citep{ted2025}.
For video diffusion transformers, DiffTrack constructs temporal matches from query-key features~\citep{difftrack2025}.
HeFT uses selected key features, frequency filtering, descriptor refinement and consistency checks~\citep{heft2025}.
We study how head weighting, local decoding and synthetic visibility calibration affect these readouts.

\paragraph{Query-conditioned inference.}
Point Prompting adds a marker at a query and tracks it through counterfactual video generation~\citep{pointprompting2025}.
KL-tracing uses changes in predictive distributions under perturbations to estimate correspondences~\citep{kltracing2025}.
Both access the model through its response to a query, requiring repeated inference when many points are tracked.
Our comparison examines that computation alongside the accuracy of a shared feature readout.

\paragraph{Adaptation of pretrained features.}
DINO-Tracker adapts DINO features and a tracker to an individual video using self-supervised objectives~\citep{dinotracker2024}.
DRIFT combines temporal label propagation from an image diffusion model with test-time optimisation and mask refinement for video object segmentation~\citep{drift2025}.
DiTracker incorporates video DiT features into trained trackers through matching costs, feature fusion and LoRA adaptation~\citep{ditracker2025}.
Our main readout fits no tracking parameters; the separate adaptation experiments in Appendix~\ref{app:tto} examine restricted alternatives under their own reference configurations. %
\section{Tracking with a frozen video generator}
\label{sec:method}
\begin{figure}[t]
\centering
\includegraphics[width=\linewidth]{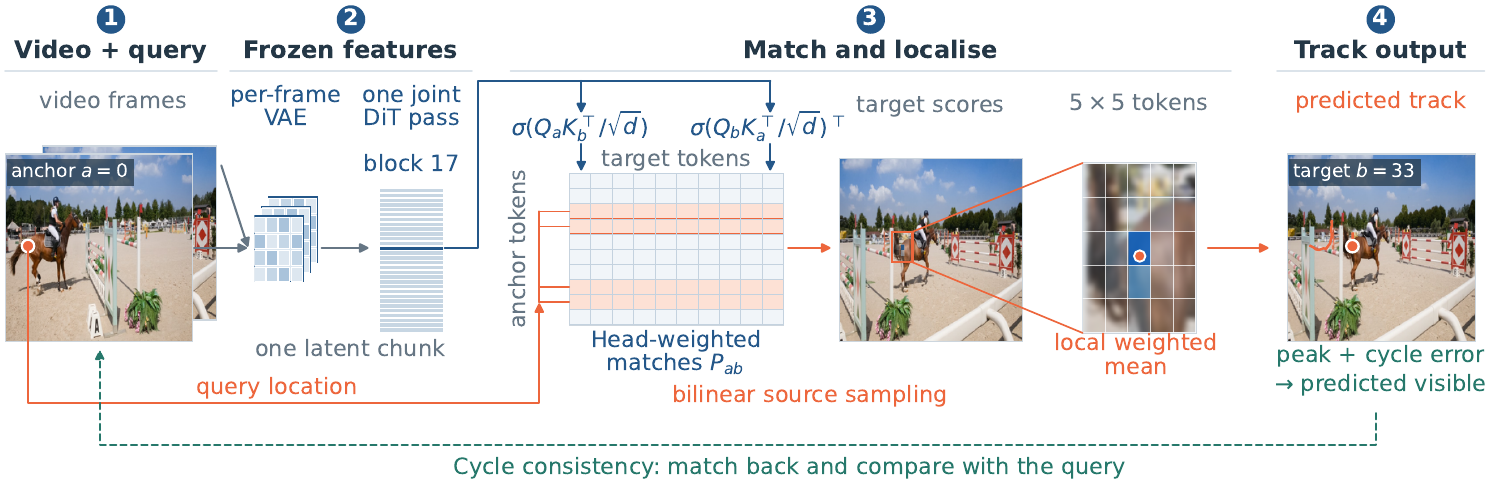}
\caption{\textbf{Tracking from a frozen generator's attention.}
Frames are VAE-encoded separately, then processed jointly in one DiT chunk.
Per head, $\sigma$ is row-wise softmax and $d$ is head width; the reverse map is transposed before averaging.
Peak weights per anchor row give $P_{ab}$ (schematic).
Four neighbouring anchor rows (orange) are bilinearly sampled and reshaped to the target grid; a local mean around the maximum gives the position.
Image panels show a real CogVideoX example.
The separate return match supplies cycle error for visibility.}
\label{fig:method}
\end{figure}

Given $T$ frames $I_{0:T-1}$, query $q$ specifies anchor frame $a_q$ and 2D pixel position $x_q$.
We predict its subsequent position and visibility relative to that anchor (Figure~\ref{fig:method}), without training tracking parameters.

\subsection{Feature extraction}
\label{sec:extraction}
Each frame is encoded separately by the pretrained variational autoencoder (VAE).
Following DiffTrack's interleaved chunks~\citep{difftrack2025}, each transformer pass jointly processes the anchor and up to twelve targets.
We remove the anchor from the frame list, sample at stride $\max(1,\lfloor T/12\rfloor)$, and shift the start one entry per chunk until all targets are covered.
For 50 frames, five passes cover 49 targets.
Queries at the same anchor share these \emph{anchor passes}.
Temporal positions are chunk-local: the anchor takes index 0 and its targets the following indices, as if they were consecutive frames, so the model is not given the sampling stride.
Processing the anchor jointly with targets from across the video matters: consecutive chunks lower DAVIS $\delta$ by \RbSplitConsecDrop{} (Appendix~\ref{app:heft_attribution}).

The frozen transformer receives clean latents at a fixed conditioning timestep $t$, without added noise or denoising.
We capture queries and keys from one block after query/key normalisation and positional encoding where present.

We use CogVideoX, Wan2.1 and Cosmos-Predict2 \citep{cogvideox2024,wan2025,cosmospredict2025}.
Spatial tokens are 16 model pixels apart, giving a $30\times45$ grid at $480\times720$ input.
More implementation details are in Appendix~\ref{app:implementation}.

\subsection{Correspondence estimation}
\label{sec:decoding}
Let $Q_f^h,K_f^h\in\mathbb{R}^{M\times d}$ be head $h$'s query and key matrices for frame $f$, with $M$ spatial tokens and $d$ channels per head.
For anchor $a=a_q$ and target $b$, we form per-head scores $S^h_{ab}$ and their weighted aggregate $P_{ab}$:
\begin{equation}
 S^h_{ab} = \tfrac12 \left[ \sigma(Q^h_a{K^h_b}^{\top} / \sqrt d) + \sigma(Q^h_b{K^h_a}^{\top} / \sqrt d)^\top\right], \qquad P_{ab}(i,j) = \sum_h w^{ab}_{h,i} S^h_{ab}(i,j).
 \label{eq:corr}
\end{equation}
In Equation~\ref{eq:corr}, $i,j$ index source and target tokens, and $\sigma$ is a row-wise softmax over the other frame's tokens.
Transposition aligns the reverse scores with the forward scores before averaging.
The resulting rows do not necessarily sum to one: $S^h_{ab}$ and $P_{ab}$ are matching scores, not row-normalised probability distributions.

We use each head's peak matching score as a confidence proxy, assigning weights separately for each source token and target frame.
The confidence exponent is $\beta$; $g$ ranges over all attention heads:
\begin{equation}
 w^{ab}_{h,i} = \frac{[\max_j S^h_{ab}(i,j)]^\beta}  {\sum_g[\max_j S^g_{ab}(i,j)]^\beta}.
 \label{eq:conf}
\end{equation}
Equation~\ref{eq:conf} averages heads uniformly at $\beta=0$; $\beta>0$ favours higher peaks.
The scores are not calibrated correctness probabilities.
Weights are computed directly, without fitting parameters to a video.

We average repeated anchor-target pairs' head-weighted maps across chunks.
Expressing the query relative to token centres, we bilinearly sample the source rows at its continuous location to obtain query $q$'s target score map $p_{qb}$.
With $j^\star=\arg\max_j p_{qb}(j)$, the predicted token coordinate is
\begin{equation}
 \widehat{x}_{qb} = \frac{\sum_{j\in\mathcal{W}(j^\star)}p_{qb}(j)\,u_j} {\sum_{j\in\mathcal{W}(j^\star)}p_{qb}(j)},
 \label{eq:local}
\end{equation}
where $u_j\in\mathbb{R}^2$ is token $j$'s coordinate and $\mathcal{W}(j^\star)$ is the $5\times5$ window centred on the maximum, clipped at image boundaries.
We convert Equation~\ref{eq:local}'s weighted mean to evaluation coordinates: token index zero maps to model pixel eight, versus zero in DiffTrack (more coordinate details in Appendix~\ref{app:decoder}).
Local weighted decoding is established in tracking, including TAPIR's thresholded soft argmax~\citep{tapir2023}; we test its effect on frozen DiT maps.
Predictions do not update the original query descriptor.

\subsection{Visibility estimation}
We use the peak score $s_{qb}=\max_j p_{qb}(j)$ and cycle-consistency error $e_{qb}$.
We bilinearly sample rows of $P_{ab}^{\top}$ at the predicted target position and apply the same local decoder to return to the anchor.
Head weights are not recomputed.
The Euclidean return distance to the original query in token coordinates is $e_{qb}$.
A visible match should have a sufficiently high score and a sufficiently small return error, although an incorrect match can also satisfy these conditions.

Synthetic annotations select cues, thresholds and optional three-frame median smoothing.
CogVideoX and Cosmos select both smoothed cues; Wan-1.3B selects unsmoothed cycle error.
The later visibility ablation expands the original candidate set and reports its selections separately (more details in Appendix~\ref{app:visibility}).
At the query frame, we enforce the supplied position and visibility.

\subsection{Hyperparameter selection on synthetic data}
\label{sec:hyper}
We select extraction settings and the confidence exponent by position accuracy on \KubricClips{} Kubric MOVi-E validation clips~\citep{kubric2022}, then select visibility by average Jaccard.
Changes that alter the score distribution, such as head weighting or input resolution, receive their own synthetic visibility calibration.
All settings transfer unchanged to real video.
The selected (block, $t$, $\beta$) are $(\BBCogBlock,\BBCogT,\BBCogBeta)$ for CogVideoX-2B, $(\BBWanBlock,\BBWanT,\BBWanBeta)$ for Wan-1.3B and $(\BBCosBlock,\BBCosT,\BBCosBeta)$ for Cosmos-2B.
More selection details are in Appendix~\ref{app:configuration}.

\subsection{Sharing computation across queries}
\label{sec:cost}
Queries at the same anchor share extraction and matching; each needs only map lookup, decoding and visibility checks.
A cached variant reuses features from frame-zero chunks across anchors, saving passes but changing temporal context.
Sections~\ref{sec:efficiency} and~\ref{sec:decoder_analysis} assess its computational saving and accuracy cost. %
\section{Experiments}
\label{sec:experiments}
We ask how accurately frozen video generators can track points without training a tracker.
We compare zero-shot methods, test transfer of synthetic calibration across benchmarks, then control the HeFT comparison to distinguish readout improvements from protocol differences.

\subsection{Evaluation protocol}
With settings fixed on Kubric, we evaluate transfer using TAP-Vid first mode~\citep{tapvid2022}: each point is queried at its first visible frame and evaluated strictly afterwards.
DAVIS has \DavisVideos{} videos and \AuditedDavisQueries{} queries; all defaults use the same \KineticsClipsOurs{} of 1,147 Kinetics clips recoverable from the available archive (more details in Appendix~\ref{app:protocol}).
Position accuracy $\delta$ averages the fractions of annotated visible positions within 1, 2, 4, 8 and 16 pixels in $256\times256$ evaluation coordinates.
Occlusion accuracy (OA) measures visibility classification; average Jaccard (AJ) evaluates localisation and visibility jointly.
Scores range from 0 to 100 and are averaged over videos.
In tables, $\uparrow$ means higher is better and $\downarrow$ means lower is better; $\Delta$ denotes a difference in score points, with subtraction order stated.

Oracle diagnostics use benchmark annotations retrospectively to select heads or supply visibility.
Unless labelled otherwise, $[l,u]$ denotes the lower and upper limits of a 95\% confidence interval (CI), computed from 10,000 percentile-bootstrap video resamples at fixed queries and calibration.
Paired comparisons resample videos jointly.
Intervals are not adjusted for multiple comparisons; those containing zero leave the direction of a difference uncertain.

\subsection{Zero-shot benchmark results}
\label{sec:benchmarks}
Our primary comparison is with the zero-shot methods in Table~\ref{tab:main}.
CogVideoX-2B reaches \CxMainCogDavAJ{} AJ and \CxMainCogDavDelta{} position accuracy on DAVIS.
Its AJ exceeds the published Point Prompting and KL-tracing scores, although KL-tracing retains higher position accuracy.
Both CogVideoX and Wan also exceed HeFT's published AJ for the corresponding backbone.
A shared attention readout is therefore competitive with both feature-based trackers and query-conditioned generation.
Published protocols differ; Section~\ref{sec:matched} tests the HeFT gains on identical examples.
Trained trackers and Opt-CWM provide context for methods with additional learning.
\begin{table}[t]
\centering\footnotesize
\setlength{\tabcolsep}{3pt}
\caption{\textbf{Benchmark comparison with published methods.}
Reference scores use their published protocols and do not establish a matched ranking; Table~\ref{tab:matched} evaluates HeFT under TAP-Vid first mode.
Input is the backbone resolution; metrics use $\EvalRes\times\EvalRes$ coordinates.
Training: \supf{} uses annotated tracks; \selfs{} uses additional learning from
video without track labels; \zeros: no additional tracker training.
Our \zeros{} rows use synthetic annotations for hyperparameter selection.
$*$ Point Prompting selects one query per DAVIS video.
$\ddagger$ DiffTrack's DAVIS result uses frame-zero queries.
$\dagger$ Point Prompting's Kinetics result uses 30 sampled clips.
Published values and source citations are given in
Appendix~\ref{app:protocol}; HeFT's exact Kinetics clip set is unverified.
Our completed Kinetics evaluation uses \KineticsClipsOurs{} clips.
\notrep{} unreported; \nopred{} no visibility prediction supplied.}
\label{tab:main}
\begin{tabular*}{\linewidth}{@{\extracolsep{\fill}}llccrrrrrr@{}}
\toprule
& & & & \multicolumn{3}{c}{DAVIS} & \multicolumn{3}{c}{Kinetics} \\
\cmidrule(lr){5-7}\cmidrule(lr){8-10}
Method & Backbone & Training & Input & AJ$\uparrow$ & $\delta\!\uparrow$ & OA$\uparrow$ & AJ$\uparrow$ & $\delta\!\uparrow$ & OA$\uparrow$ \\
\midrule
CoTracker3 & \notrep & \supf & \notrep & \CTthreeDavAJ & \CTthreeDavDelta & \CTthreeDavOA & \CTthreeKinAJ & \CTthreeKinDelta & \CTthreeKinOA \\
TAPNext & \notrep & \supf & \notrep & \TAPNextDavAJ & \TAPNextDavDelta & \TAPNextDavOA & \TAPNextKinAJ & \TAPNextKinDelta & \TAPNextKinOA \\
DiTracker & \mbox{CogVideoX-2B} & \supf & \notrep & \CxDiTrackerDavAJ & \CxDiTrackerDavDelta & \CxDiTrackerDavOA & \CxDiTrackerKinAJ & \CxDiTrackerKinDelta & \CxDiTrackerKinOA \\
\midrule
Opt-CWM & \notrep & \selfs & \notrep & \OptCWMDavAJ & \OptCWMDavDelta & \OptCWMDavOA & \OptCWMKinAJ & \OptCWMKinDelta & \OptCWMKinOA \\
\midrule
DIFT & SD2.1 & \zeros & \notrep & \DIFTDavAJ & \DIFTDavDelta & \DIFTDavOA & \DIFTKinAJ & \DIFTKinDelta & \DIFTKinOA \\
DiffTrack$^{\ddagger}$ & \mbox{CogVideoX-2B} & \zeros & 480$\times$720 & \nopred & \DiffTrackPaperDelta & \nopred & \nopred & \DiffTrackKinDelta & \nopred \\
Point Prompting$^{*}$ & \mbox{Wan2.1-14B} & \zeros & 480$\times$832 & \PPaj & \PPdelta & \PPoa & \PPKinAJ$^\dagger$ & \PPKinDelta & \PPKinOA \\
KL-tracing & \mbox{LRAS-7B} & \zeros & $256\times256$ & \KLaj & \KLdelta & \KLoa & \notrep & \notrep & \notrep \\
\addlinespace[2pt]
HeFT (published) & \mbox{CogVideoX-2B} & \zeros & 480$\times$720 & \HeFTcogDavAJ & \HeFTcogDavDelta & \HeFTcogDavOA & \HeFTcogKinAJ & \HeFTcogKinDelta & \HeFTcogKinOA \\
HeFT (published) & \mbox{Wan2.1-1.3B} & \zeros & 480$\times$832 & \HeFTwanDavAJ & \HeFTwanDavDelta & \HeFTwanDavOA & \HeFTwanKinAJ & \HeFTwanKinDelta & \HeFTwanKinOA \\
HeFT (published) & \mbox{Cosmos-2B} & \zeros & \textit{704$\times$1280} & \HeFTcosmosDavAJ & \HeFTcosmosDavDelta & \HeFTcosmosDavOA & \HeFTcosmosKinAJ & \HeFTcosmosKinDelta & \HeFTcosmosKinOA \\
\midrule
\textbf{Ours} & \mbox{CogVideoX-2B} & \zeros & 480$\times$720 & \CxMainCogDavAJ & \CxMainCogDavDelta & \CxMainCogDavOA & \OursKinAJ & \OursKinDelta & \OursKinOA \\
\textbf{Ours} & \mbox{Wan2.1-1.3B} & \zeros & 480$\times$832 & \BBWanDavisAJ & \BBWanDavisDelta & \BBWanDavisOA & \BBWanKinAJ & \BBWanKinDelta & \BBWanKinOA \\
\textbf{Ours} & \mbox{Cosmos-2B} & \zeros & 480$\times$720 & \BBCosDavisAJ & \BBCosDavisDelta & \BBCosDavisOA & \BBCosKinAJ & \BBCosKinDelta & \BBCosKinOA \\
\textbf{Ours} & \mbox{Cosmos-2B} & \zeros & \textit{704$\times$1280} & \HiresAJ & \HiresDelta & \HiresOA & \notrep & \notrep & \notrep \\
\bottomrule
\end{tabular*}
\end{table}
 
\subsection{Cross-benchmark transfer}
\label{sec:transfer}
Our clearest advantage in Table~\ref{tab:main} is on Kinetics.
With the DAVIS configuration unchanged, CogVideoX-2B
reaches \OursKinAJ{} AJ and \OursKinDelta{} position accuracy, the highest Kinetics values for both metrics among the zero-shot entries shown.
These scores remain close to its DAVIS performance without retuning.
Wan and Cosmos reach \BBWanKinAJ{} and \BBCosKinAJ{} AJ on the same clips, showing that the synthetic calibration transfers across all three generator families.

RGB-Stacking tests the same readout beyond natural video, on \RevRgbStackVideos{} synthetic robot-manipulation videos and \RevRgbStackQueries{} first-mode queries.
Without retuning, CogVideoX-2B reaches \RevRgbStackAJ{} AJ.
CoTracker3 scores \RevRgbStackCoTrAJ{} on identical queries, so this establishes transfer of the frozen readout while leaving an accuracy gap to supervised tracking (more details in Appendix~\ref{app:protocol}).

\subsection{Comparison with HeFT under a common protocol}
\label{sec:matched}
To separate readout quality from protocol, we run released HeFT~\citep{heft2025} on first-visible queries with the official TAP-Vid first metric, retaining its settings and preprocessing (Table~\ref{tab:matched}).
Its own evaluator restricts queries to frame zero, drops incomplete final chunks and counts the query frame.

\begin{table}[t]
\centering\small
\setlength{\tabcolsep}{4pt}
\caption{\textbf{DAVIS comparison under TAP-Vid first.}
All 30 videos and 650 queries, with identical checkpoints, full video lengths and matched input dimensions within each backbone.
Each method retains native preprocessing.
Differences are ours minus HeFT, with paired 95\% intervals.
Adapted DiffTrack supports later query frames and adds Kubric-selected visibility.}
\label{tab:matched}
\begin{tabular*}{\linewidth}{@{\extracolsep{\fill}}lrrrl@{}}
\toprule
Method & AJ$\uparrow$ & $\delta\!\uparrow$ & OA$\uparrow$ & Ours - HeFT AJ$\uparrow$ [95\% CI]\\
\midrule
\multicolumn{5}{l}{\textit{CogVideoX-2B, $480\times720$}}\\
HeFT (TAP-Vid first) & \RevHeFTCogDavAJ & \RevHeFTCogDavDelta & \RevHeFTCogDavOA & \notrep\\
DiffTrack readout + visibility & \RevDiffTrackAJ & \RevDiffTrackDelta & \RevDiffTrackOA & \notrep\\
Ours & \CxMainCogDavAJ & \CxMainCogDavDelta & \CxMainCogDavOA & \CxLeadHeFTCogDavAJ{} \ciCxLeadHeFTCogDavAJ\\
\addlinespace
\multicolumn{5}{l}{\textit{Wan2.1-1.3B, $480\times832$}}\\
HeFT (TAP-Vid first) & \RevHeFTWanDavAJ & \RevHeFTWanDavDelta & \RevHeFTWanDavOA & \notrep\\
Ours & \BBWanDavisAJ & \BBWanDavisDelta & \BBWanDavisOA & \RevLeadWanDavAJ{} \ciRevLeadWanDavAJ\\
\addlinespace
\multicolumn{5}{l}{\textit{Cosmos-2B, $704\times1280$}}\\
HeFT (TAP-Vid first) & \RevHeFTCosDavAJ & \RevHeFTCosDavDelta & \RevHeFTCosDavOA & \notrep\\
Ours & \HiresAJ & \HiresDelta & \HiresOA & \RevLeadCosDavAJ{} \ciRevLeadCosDavAJ\\
\bottomrule
\end{tabular*}
\end{table}

On DAVIS, our readout improves AJ for CogVideoX and Wan; the Cosmos difference remains uncertain.
This pattern also holds under HeFT's evaluator and frame selection.
Giving HeFT our exact input frames and physical query locations preserves gains of \CxLeadCommonHeFTCogDavAJ{} \ciCxLeadCommonHeFTCogDavAJ{} AJ for CogVideoX and \CxWanInputLeadAJ{} \ciCxWanInputLeadAJ{} for Wan.
Cosmos remains uncertain at \CxCosInputLeadAJ{} \ciCxCosInputLeadAJ{}, with higher OA for HeFT.

The CogVideoX and Wan advantages also hold on all \RevClipsCogKin{} Kinetics clips: \RevLeadCogKinAJ{} \ciRevLeadCogKinAJ{} and \RevLeadWanKinAJ{} \ciRevLeadWanKinAJ{} AJ, respectively.
Cosmos gains \CxCosKinSubLeadAJ{} \ciCxCosKinSubLeadAJ{} on a seeded 200-clip subset, with ours at $480\times720$ and HeFT at $704\times1280$.
HeFT's published Kinetics scores remain incompletely reproduced.
With its driver unreleased and clip overlap unverified, our comparison concerns released tracking code on identical recovered clips.

To locate the CogVideoX gain, we decode HeFT's own stored features with our readout.
Relative to HeFT's tracker on the same features, $\delta$ changes by \RbReadoutMinGain{} to \RbReadoutMaxGain{}, and every interval includes zero; HeFT already decodes with a soft-argmax.
Moving our extraction toward HeFT's one choice at a time locates the gap instead: consecutive 25-frame chunks in place of anchor-interleaved ones lower $\delta$ by \RbSplitConsecDrop{}, block 15 in place of 17 by \RbSplitBlockDrop{}, and noised latents by \RbSplitNoiseDrop{}.
With all three, our pipeline reaches \RbSplitAllDelta{}, within \RbSplitAllVsHeftFeat{} of our readout on HeFT's features with the same similarity and head weighting (\RbAllQKConfDelta{}; Appendix~\ref{app:heft_attribution}).
Relative to HeFT, the gain therefore comes from extraction, chiefly from attending the anchor jointly with targets across the whole video; the local-decoding gains in Section~\ref{sec:decoder_analysis} are measured against argmax decoding, not against HeFT.
Image features lack this joint attention: DINOv2-g, DINOv3-B and SD3.5-medium through the same readout and Kubric selection reach \RbDinoTwoDelta{}, \RbDinoThreeDelta{} and \RbSdThreeDelta{} DAVIS $\delta$ (Appendix~\ref{app:image_baselines}).

Adapted DiffTrack interpolates per-source-token argmax positions from uniformly averaged heads.
Our readout gains \CxLeadDiffTrackCogDavAJ{} \ciCxLeadDiffTrackCogDavAJ{} AJ on DAVIS and \RevLeadDiffTrackKinSubAJ{} on the same Kinetics subset.
These complete-system gains motivate the controlled readout ablations in Section~\ref{sec:ablations} (more comparison details in Appendix~\ref{app:heft}).

\subsection{Computational efficiency}
\label{sec:efficiency}
Sharing extraction across queries avoids repeated backbone inference, as in DiffTrack and HeFT.
CogVideoX tracking through cycle-consistency checks averages \HeadlineSeconds{} seconds per DAVIS video on one H100 NVL.
Appendix~\ref{app:cost} details the timer and projects KL-tracing's repeated query-conditioned calls; end-to-end latency across trackers is not measured. %
\section{Ablations and readout analysis}
\label{sec:ablations}
System comparisons do not identify which operations cause the gains.
We isolate readout components and their interactions, then test whether other heads, blocks or larger generators improve correspondence.

\subsection{Localisation, visibility and feature reuse}
\label{sec:decoder_analysis}
The DiffTrack comparison changes several decoder operations together.
To attribute the gain, Table~\ref{tab:decoder_controlled} varies them independently at fixed features, queries and visibility, reporting position accuracy.
\begin{table}[t]
\centering\small
\setlength{\tabcolsep}{4pt}
\caption{\textbf{Separating source sampling, coordinates and local decoding.} Shared CogVideoX-2B features: block 17, $t=19$, clean latents, anchor passes, $480\times720$, $\beta=2$; fixed queries and visibility. \textit{DiffTrack} denotes its coordinate mapping, not its full readout: token 0 maps to pixel 0, versus pixel 8 for token centres. A $1\times1$ window is argmax.}
\label{tab:decoder_controlled}
\begin{tabular*}{\linewidth}{@{\extracolsep{\fill}}lllrr@{}}
\toprule
Source sampling & Coordinates & Window (tokens) & Kubric $\delta\!\uparrow$ & DAVIS $\delta\!\uparrow$\\
\midrule
Nearest token & DiffTrack & $1\times1$ & 43.79 & 40.84\\
Nearest token & DiffTrack & $5\times5$ & 47.60 & 44.09\\
Bilinear & DiffTrack & $1\times1$ & 47.04 & 43.35\\
Bilinear & DiffTrack & $5\times5$ & 59.19 & 52.42\\
Nearest token & Token centres & $1\times1$ & 47.66 & 45.40\\
Nearest token & Token centres & $5\times5$ & 51.81 & 49.14\\
Bilinear & Token centres & $1\times1$ & 50.34 & 47.71\\
Bilinear & Token centres & $5\times5$ & 69.74 & 61.27\\
\bottomrule
\end{tabular*}
\end{table}
 
At fixed bilinear source sampling and token-centre coordinates, replacing argmax with a $5\times5$ score-weighted mean increases DAVIS $\delta$ by \CxLocalGain{} \ciCxLocalGain{}.
Rounding to token centres removes \CxSubtokenGain{} \ciCxSubtokenGain{} points, leaving a gain over argmax of \CxTokenChoiceGain{} \ciCxTokenChoiceGain{}.
Thus the benefit comes mostly from positions between token centres, rather than better token selection.

Bilinear source sampling depends on the target decoder: it adds \CxSourceArgmaxGain{} $\delta$ with argmax but \CxSourceLocalGain{} with the local mean.
Their interaction is \CxInteraction{} \ciCxInteraction{}, so the effects are not additive. On Wan, local decoding gains \CxWanLocalGain{} \ciCxWanLocalGain{} $\delta$, with a source-sampling interaction of \CxWanInteraction{} \ciCxWanInteraction{} on DAVIS.
Separately, either matching direction alone lowers DAVIS AJ on all three backbones, both with reference visibility masks fixed and after synthetic recalibration (more details in Appendix~\ref{app:direction}).

\paragraph{Visibility at fixed positions.}
\label{sec:visibility_analysis}
To isolate visibility errors, we substitute annotated visibility at fixed positions.
This raises CogVideoX AJ by \CxVisGapDav{} \ciCxVisGapDav{} on DAVIS and \CxVisGapKin{} \ciCxVisGapKin{} on Kinetics.
The selected rule beats declaring all points visible.
Smoothed score alone changes DAVIS AJ by \CxReviewScoreAJ{} \ciCxReviewScoreAJ{} relative to the combined rule, so an added benefit from cycle error is not established here.
HeFT's higher Cosmos OA combines fewer false occlusions with more missed occlusions.
Appendix~\ref{app:visibility} reports the rules, class errors and sensitivity to the synthetic calibration subset.

\paragraph{Feature reuse.}
Caching features across anchors saves computation but changes temporal context.
To test whether reuse sacrifices accuracy, we compare extraction modes: DAVIS AJ falls by \CachedAJdrop{} \ciCachedAJdrop{} in the original paired runs.
Main results therefore retain anchor passes.

\subsection{Head aggregation and feature selection}
\label{sec:linear}
\label{sec:heads}
Head weighting requires a confidence signal that predicts accurate matches.
Within visible query/target pairs, higher peaks correlate with lower position error (video-averaged Spearman correlation \CxRhoPeak{} \ciCxRhoPeak{}).
Cycle consistency has a similar association; entropy and margin are weaker.

On CogVideoX, Kubric-selected peak weighting improves DAVIS $\delta$ over uniform averaging by \CxHeadGain{} \ciCxHeadGain{} (Table~\ref{tab:heads_controlled}). Calibrating each rule's visibility separately on Kubric gives an AJ gain of \CxReviewHeadAJ{} \ciCxReviewHeadAJ{}.
This tests head weighting with the local decoder; we have not varied both head weighting and decoder on one shared feature extraction.
\begin{table}[t]
\centering\small
\setlength{\tabcolsep}{4pt}
\caption{\textbf{Head aggregation with a fixed decoder and visibility.} All rows use Table~\ref{tab:decoder_controlled}\textquotesingle s anchor-pass features. Peak weighting and the fixed head are Kubric-selected; only peak weighting receives an exponent sweep. Oracles use DAVIS annotations. The per-query oracle selects one head per complete trajectory.}
\label{tab:heads_controlled}
\begin{tabular*}{\linewidth}{@{\extracolsep{\fill}}lrrr@{}}
\toprule
Head rule & Kubric $\delta\!\uparrow$ & DAVIS AJ$\uparrow$ & DAVIS $\delta\!\uparrow$\\
\midrule
\multicolumn{4}{l}{\textit{Uniform reference and Kubric-selected rule}}\\
Uniform mean & 66.08 & 42.96 & 58.37\\
Peak weighting (selected) & 69.74 & 45.21 & 61.27\\
\midrule\multicolumn{4}{l}{\textit{Other annotation-free candidates}}\\
Entropy weighting & 69.14 & 44.54 & 60.27\\
Margin weighting & 68.01 & 44.09 & 59.86\\
Cycle weighting & 68.60 & 44.33 & 59.91\\
Lowest-entropy four heads & 69.26 & 45.42 & 61.54\\
Fixed head selected on Kubric & 66.97 & 42.42 & 57.05\\
\midrule\multicolumn{4}{l}{\textit{Retrospective oracles using DAVIS annotations}}\\
Best fixed head (DAVIS oracle) & \notrep & 42.83 & 57.50\\
Per-video head (oracle) & \notrep & 43.54 & 59.50\\
Per-query head (oracle) & \notrep & 47.43 & 65.78\\
\bottomrule
\end{tabular*}
\end{table}
 
The four lowest-entropy heads score slightly higher on DAVIS but were not selected on Kubric.
Only peak weighting received an exponent sweep; other rules use fixed scales, so this comparison does not rank confidence measures under equal tuning budgets.

Even the DAVIS-selected fixed head underperforms averaging, whereas annotation-based selection per query gains \CxOracleGap{} \ciCxOracleGap{} $\delta$ over peak weighting.
This does not establish query-specific head specialisation: a simulation where heads differ only in average quality and
correlated noise gives comparable gains.
More analysis details are in Appendices~\ref{app:confidence} and~\ref{app:oracles}.

\paragraph{Block combinations.}
Beyond heads, combining blocks could recover complementary matches.
Three CogVideoX block averages score below the selected block on Kubric.
A broader sweep with uniform heads and cached features reaches \MixBestScore{} $\delta$ versus \MixReferenceScore{} for one block (reference minus mixture: \ciMixBestDrop{}).
Thus fixed averages show no clear selection-set benefit; joint decoding and refinement remain untested (more details in Appendix~\ref{app:blocks}).

\paragraph{Frequency bands.}
To test whether positional frequencies affect correspondence, we apply HeFT's rotary band, which restricts query/key channels to a frequency range.
Selecting the band on Kubric raises Cosmos AJ by \CxBandCosFixedGain{} \ciCxBandCosFixedGain{} on DAVIS and \CxBandCosKinFixedGain{} \ciCxBandCosKinFixedGain{} on the 200-clip Kinetics subset, with original visibility thresholds.
Recalibration raises the DAVIS gain to \RevBandCosDavAJ{} \ciRevBandCosDavAJ{}.

Cosmos then reaches \RevBandAbsCosDavAJ{} DAVIS AJ; its advantage over HeFT remains uncertain and inputs differ.
Wan shows no clear AJ gain, and the band does not apply to CogVideoX-2B's absolute positional embeddings.
All channels remain the common default; the Cosmos extension is reported separately (more band-selection details in Appendix~\ref{app:cosmos_components}).

\subsection{Model size and tracking accuracy}
\label{sec:scale}
Larger generators cost more to run.
To test whether they provide better correspondence, Table~\ref{tab:size_davis} compares three checkpoint pairs with Kubric-selected settings.
The cached-feature search tests every block at the same scheduler levels within each family; deeper models therefore have more candidates.
Final evaluation uses anchor passes (more details in Appendix~\ref{app:scale}).
\begin{table}[t]
\centering\footnotesize
\setlength{\tabcolsep}{4pt}
\caption{\textbf{Checkpoint size after synthetic selection.} DAVIS, 30 videos. Each checkpoint uses Kubric-selected settings. Differences are larger minus smaller, with paired 95\% video intervals. Input dimensions match within each family; all use anchor passes and peak weighting.}
\label{tab:size_davis}
\begin{tabular*}{\linewidth}{@{\extracolsep{\fill}}lrrrr@{}}
\toprule
Checkpoint pair & Small AJ$\uparrow$ & Large AJ$\uparrow$ & $\Delta$AJ$\uparrow$ [95\% CI] & $\Delta\delta\!\uparrow$ [95\% CI]\\
\midrule
CogVideoX $2B\to5B$ & 45.21 & 39.06 & -6.15 [-8.17, -4.40] & -6.62 [-8.15, -5.22]\\
Wan2.1 $1.3B\to14B$ & 43.64 & 42.33 & -1.31 [-3.33, +0.61] & +0.66 [-1.42, +2.71]\\
Cosmos $2B\to14B$ & 39.73 & 41.67 & +1.94 [+0.08, +3.74] & +1.48 [-0.69, +3.54]\\
\bottomrule
\end{tabular*}
\end{table}
 
CogVideoX-5B reduces AJ and position accuracy; Wan-14B's differences remain uncertain.
Cosmos-14B's AJ interval only narrowly excludes zero, while its position-accuracy interval includes zero.
Larger checkpoints provide no uniform benefit under this readout.
Each pair differs in more than size: CogVideoX-5B, for example, uses rotary positional embeddings where
CogVideoX-2B uses absolute ones, and pretraining differs, so these results do not isolate scale.

Aggregation may limit Wan-14B: its DAVIS-selected fixed head beats uniform averaging by \CxSizeWanLargeFixedGain{} \ciCxSizeWanLargeFixedGain{} $\delta$ in the cached-feature diagnostic.
This motivates testing whether annotation-free aggregation can recover that information. %
\section{Limitations}
\label{sec:limitations}
Full CogVideoX selection repeats on three synthetic subsets of a 47-clip pool; only visibility calibration was checked on subsets for other backbones.
Pretraining may contain benchmark videos, particularly Kinetics, so transfer does not guarantee unseen videos.

The fixed query descriptor can fail after appearance changes, and wrong matches can pass cycle consistency.
Trained trackers remain more accurate on these benchmarks.

Decoder controls cover CogVideoX and Wan; head-confidence analysis covers CogVideoX.
The Cosmos comparison with HeFT on Kinetics uses 200 clips and different input dimensions.
Checkpoints differ in architecture and pretraining as well as size.
Bootstrap intervals fix the selected settings.
Richer readouts and matched end-to-end timing comparisons remain untested. %
\section{Conclusion}
\label{sec:conclusion}
We improve zero-shot tracking from frozen video transformers, with matched gains over HeFT on CogVideoX and Wan.
Controlled ablations explain the benefits of source sampling, local decoding and head aggregation, while scaling results motivate better readouts for larger generators.
Our method offers a simple way to reuse video generative pretraining for point tracking, sharing computation across queries without training a separate tracking network. 
\clearpage
\subsection*{Reproducibility statement}
Section~\ref{sec:method} and Appendix~\ref{app:implementation} specify the
readout, coordinate conventions and selected configurations.
Evaluation uses the benchmark metric
implementation.
\ifarxiv
The tracker, the Kubric-selected settings of every checkpoint and the
predictions behind our results in Tables~\ref{tab:main},
\ref{tab:matched} and~\ref{tab:size_davis} are available at
\url{https://github.com/luca-scharr/frozen-dit-tracks}; rescoring the
released predictions with that code reproduces these results.
\fi

\subsection*{AI use statement}
Generative AI tools assisted implementation, experiment scripting and
design, result analysis, literature checking, figure preparation,
manuscript organisation, drafting and editing. The qualitative figures
are rendered from saved predictions and benchmark frames; charts use
recorded results, and the method diagram is a computation schematic.
The authors are responsible for the scientific claims, experimental
validity and final manuscript, including material developed with AI
assistance.

\subsection*{Ethics statement}
The study uses existing public benchmark videos and pretrained models,
with no new data collection. Its evaluation does not establish reliable
tracking outside those benchmarks or remove limitations inherited from
the source data and models.
 \ifarxiv
\subsection*{Acknowledgments}
This work was supported by the Swiss National Science Foundation (SNSF),
project 200304. Calculations were performed on UBELIX
(\url{https://www.id.unibe.ch/hpc}), the HPC cluster at the University of Bern.
\fi

\bibliographystyle{iclr2027_conference}

\clearpage
\appendix
\setcounter{table}{0}
\renewcommand{\thetable}{A\arabic{table}}
\renewcommand{\theHtable}{appendix.\arabic{table}}
\section{Implementation details}
\label{app:implementation}
We specify the implementation of Section~\ref{sec:method} below;
Table~\ref{tab:backbones} lists the selected settings.

\subsection{Frame encoding and video chunks}
We use the public CogVideoX, Wan2.1 and Cosmos-Predict2 checkpoints
\citep{cogvideox2024,wan2025,cosmospredict2025}, with revisions recorded
in each run. The wrappers preserve native query/key normalisation and
positional encoding.
Source frames follow the benchmark's $256\times256$ resize, then are
resized bilinearly to the backbone input. Each frame is encoded separately
using the VAE's deterministic latent representation and checkpoint-specific
scaling. Conditioning uses the empty text prompt. The encoded latent is
cached for reuse across anchor groups.

To construct chunks for anchor frame $a$, we remove $a$ from the ordered
frame list and sample the remaining list at stride
$\max(1,\lfloor T/12\rfloor)$. Each chunk contains the anchor followed
by up to twelve sampled targets. We shift the starting position by one
list entry between chunks until every target has appeared. We construct
and head-aggregate maps within each chunk, then average repeated
anchor-target pairs. Targets match directly to the anchor; predictions
are not chained through intermediate frames.

The cached variant runs only the chunks anchored at frame zero and stores
each frame's features from its first occurrence. Other query anchors reuse
these features, including pairs extracted in different chunks. This saves
passes but changes the temporal context relative to anchor passes.

\subsection{Frame-pair score normalisation}
Equation~\ref{eq:corr} computes similarities from the captured query and
key matrices. Each softmax compares a token with tokens in one other frame,
whereas the generator's original attention normalises over its full token
sequence. We therefore recompute the frame-pair scores rather than slice
them from a full-sequence attention matrix.

The forward scores have unit row sums. The reverse scores have unit row
sums before transposition; afterwards, their row sums can differ from one.
Their bidirectional average and the head-weighted map should thus be read
as matching scores, rather than row-normalised probabilities.
The decoder normalises these scores within its local window; visibility
thresholds are calibrated for the resulting score distribution.

\subsection{Pixel and token coordinates}
For a backbone input of height $H$ and width $W$, the spatial token grid
has dimensions $h=H/16$ and $w=W/16$. A query at evaluation coordinates
$(x,y)$ maps to token-centre coordinates $(u,v)$ as
\[
 u=\frac{xW}{256\cdot16}-\frac12,
 \qquad
 v=\frac{yH}{256\cdot16}-\frac12.
\]
We bilinearly interpolate score-map rows at this continuous source
position, using aligned grid corners and zero padding outside the grid.
Within half a token of an image boundary, zero padding can attenuate a
sampled score. We retain this operation across the controlled rows and
have not separately measured its effect on visibility near image borders.
The decoder takes a score-weighted mean within the $5\times5$ window
around the maximum, clipped to the token grid. A denominator floor of
$10^{-12}$ prevents division by zero. To return to evaluation coordinates,
we add $(1/2,1/2)$, multiply by the token stride 16, and scale each axis
by the ratio of evaluation size to backbone input size.

\subsection{Visibility and query-frame conventions}
The cycle-consistency check applies the same local decoder to the transpose of the
already aggregated matching map. Its Euclidean return error is measured
against the original query in token coordinates. When a rule uses temporal
smoothing, we replicate the endpoint values before taking the three-frame
median.

At the query frame, we set the predicted position to the supplied position,
the matching score to one and the cycle-consistency error to zero, and force predicted
visibility to true. Predictions before the query time are excluded from
evaluation and qualitative displays.

\clearpage
\section{Hyperparameter selection}
\label{app:configuration}
We configure each readout using synthetic annotations and transfer the
settings unchanged to real videos. Table~\ref{tab:backbones} lists the
configurations used in the benchmark and resolution comparisons.

\begin{table}[htbp]
\centering\footnotesize
\renewcommand{\arraystretch}{1.12}
\caption{\textbf{Selected readout configurations.} All rows use clean latents, anchor passes, chunks of up to 13 frames and a $5\times5$ decoder window. Blocks are zero-indexed; $t$ is the scheduler timestep and $\beta$ the confidence exponent. Visibility uses peak score $s$ and cycle-consistency error $e$, or $e$ alone. The combined rule smooths each cue with a three-frame median; the single-cue rule is unsmoothed. Thresholds list score then error (in token cells), selected on 20 Kubric clips. The first three configurations are used unchanged on both DAVIS and Kinetics.}
\label{tab:backbones}
\begin{tabular*}{\linewidth}{@{\extracolsep{\fill}}lrrrrll@{}}
\toprule
Checkpoint & Input size & Block & $t$ & $\beta$ & Visibility cues & Thresholds\\
\midrule
CogVideoX-2B & $480\times720$ & 17 & 19 & 2 & $s$ and $e$ & 0.16, 1\\
Wan2.1-1.3B & $480\times832$ & 18 & 129 & 2 & $e$ & 1.5\\
Cosmos-2B & $480\times720$ & 26 & 308 & 1 & $s$ and $e$ & 0.08, 1.75\\
Cosmos-2B (large input) & $704\times1280$ & 26 & 308 & 1 & $s$ and $e$ & 0.06, 1.75\\
Wan2.1-14B & $480\times832$ & 17 & 129 & 2 & $s$ and $e$ & 0.09, 1.25\\
\bottomrule
\end{tabular*}
\end{table}
 
\subsection{Synthetic data and selection procedure}
Kubric videos~\citep{kubric2022} are exported from the MOVi-E validation
split using the benchmark's point-sampling settings: 256 trajectories per
clip, no random crop and no vertical flip. The configuration and visibility
experiments use the first \KubricClips{} clips of the fixed exported list,
giving 5,120 queries. These annotations select hyperparameters; they do not
train tracking parameters.
The ordered selection IDs are \texttt{movi\_e\_val\_00000} through
\texttt{movi\_e\_val\_00019}. Export uses seed zero, sequential TFDS shard
reading and no shuffle buffer. This deterministic prefix is reproducible;
we have not tested its independence from generation or export ordering.

Selection proceeds in stages. Initial sweeps compare transformer blocks
and scheduler settings, followed by clean versus corrupted latents and
alternatives to uniform head aggregation. The confidence sweep includes
exponents $0.5,1,2,4,8,16$, with zero as the uniform reference. The chosen
exponents are then evaluated with anchor passes. We select extraction and
aggregation settings by position accuracy.

For each resulting score distribution, visibility calibration maximises
synthetic AJ over rules using the score, the cycle-consistency error or both.
Single-cue rules are tested with and without three-frame median smoothing.
Score-only thresholds range from $0$ to $1$ in steps of $0.01$;
cycle-consistency error thresholds range from $0$ to $8$ token cells in steps of
$0.25$. The combined rule uses separately smoothed signals and requires
both inequalities strictly. Its score thresholds range from $0.03$ to
$0.20$ in steps of $0.01$, and its cycle-consistency error thresholds from $0.5$ to
$4$ in steps of $0.25$. No threshold is selected on DAVIS or Kinetics.

\subsection{Block and scheduler search}
\begin{figure}[htbp]
\centering
\includegraphics[width=\linewidth]{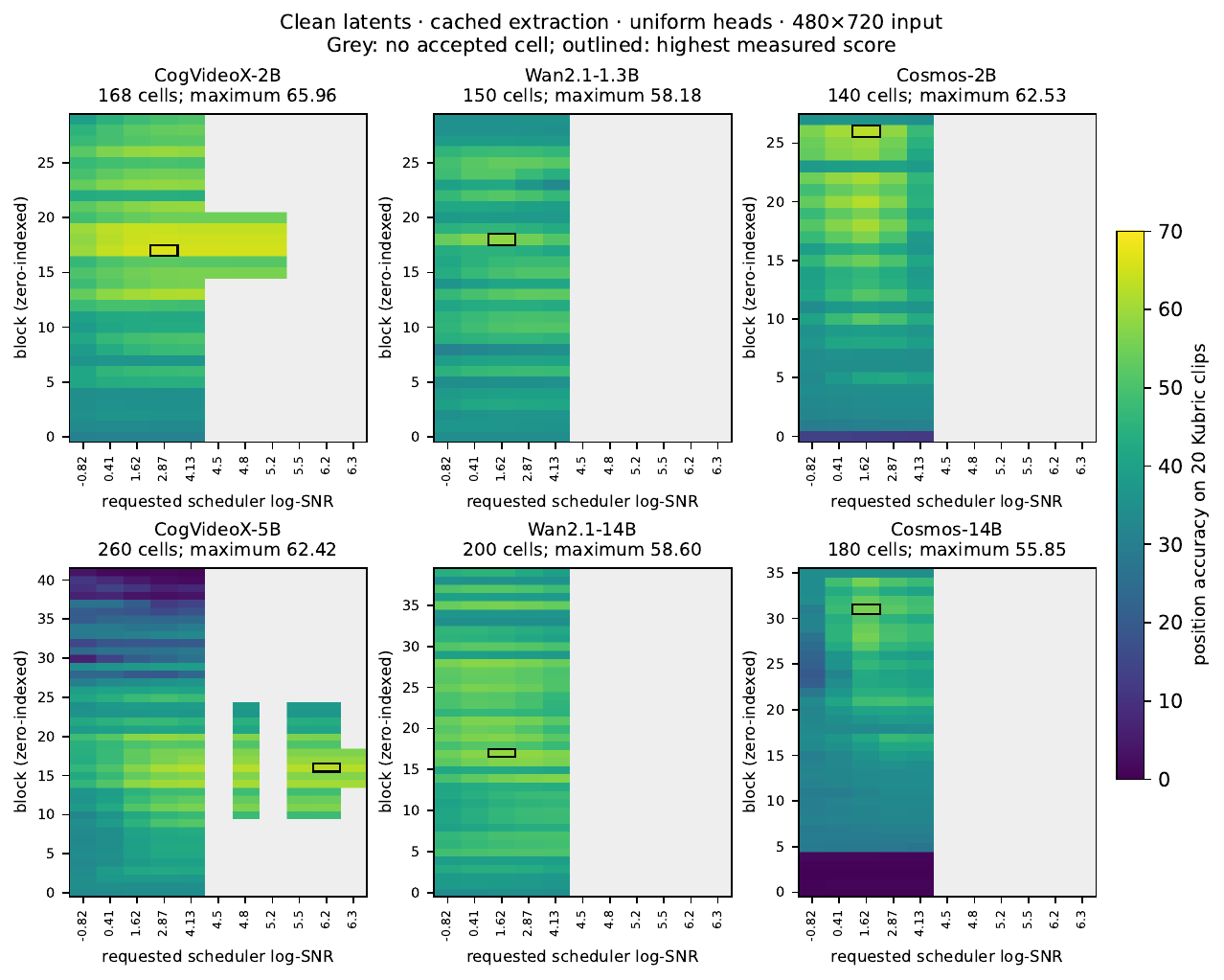}
\caption{\textbf{Block and scheduler search on synthetic videos.}
Position accuracy on the same \KubricClips{} Kubric clips, using clean
latents, cached features, uniform heads and $480\times720$ input.
All panels share an absolute colour scale; grey cells are unmeasured in
this comparison. Outlines mark each panel's highest measured score.
The horizontal axis gives the requested scheduler setting, with no noise
added to the input. Search coverage differs between checkpoints.}
\label{fig:grids}
\end{figure}

Figure~\ref{fig:grids} and Table~\ref{tab:gridcoverage} summarise
\NumGridCells{} distinct block/scheduler settings evaluated on the same
synthetic clips. To make these comparisons interpretable, they retain
only runs with clean latents, cached features, uniform heads and
$480\times720$ input. Later decoder, temperature and resolution variants
are considered separately.

The horizontal axis identifies the scheduler setting by its requested
log-SNR. We convert it to an integer timestep using each model's schedule:
$\log[\bar\alpha_t/(1-\bar\alpha_t)]$ for CogVideoX,
$2\log[(1-s)/s]$ for Wan, with $s=3u/(1+2u)$ and $u=t/1000$,
and $-2\log[u/(1-u)]$ for Cosmos. CogVideoX uses the checkpoint's cumulative
signal schedule $\bar\alpha_t$. The conversion searches the schedule and
rounds the resulting timestep; requested and attained levels can differ.
Because the input latents remain clean, this axis does not specify noise
added to an image. The actual timestep used by each checkpoint is retained
in the source manifest. Search coverage differs across checkpoints,
including finer sweeps for CogVideoX, so each maximum describes that
model's measured selection set. Positional encoding and pretraining can
also differ between checkpoints; these maxima do not isolate an effect
of parameter count.

An earlier translation probe tests matching between a frame and a copy
with a known spatial shift. This diagnostic checks whether the readout
recovers the shift; the headline results instead use the annotation-based
selection procedure above.

\begin{table}[htbp]
\centering\small
\renewcommand{\arraystretch}{1.12}
\caption{\textbf{Original synthetic block and scheduler search.} The same 20 Kubric clips, $480\times720$ input, clean latents, cached features and uniform heads. Each maximum is over that checkpoint's measured cells in Figure~\ref{fig:grids}. Unequal search coverage makes these selection summaries rather than a controlled scaling comparison.}
\label{tab:gridcoverage}
\begin{tabular*}{\linewidth}{@{\extracolsep{\fill}}lrrrr@{}}
\toprule
Checkpoint & Configurations & Best block & Best log-SNR & Best Kubric $\delta\!\uparrow$\\
\midrule
CogVideoX-2B & 168 & 17 & 2.87 & 65.96\\
CogVideoX-5B & 260 & 16 & 6.20 & 62.42\\
Wan2.1-1.3B & 150 & 18 & 1.62 & 58.18\\
Wan2.1-14B & 200 & 17 & 1.62 & 58.60\\
Cosmos-2B & 140 & 26 & 1.62 & 62.53\\
Cosmos-14B & 180 & 31 & 1.62 & 55.85\\
\bottomrule
\end{tabular*}
\end{table}

Table~\ref{tab:matched_grid_summary} extends the search to every block at
scheduler levels available to both sizes within each family.
This includes nine levels for CogVideoX and five for Wan and Cosmos.
CogVideoX-2B cannot reach the additional high-log-SNR levels available to
5B; those levels are excluded from this comparison. Deeper checkpoints
still have more blocks and hence more evaluated configurations.
The resulting maxima compare a common extraction and search procedure,
not parameter count alone: positional encoding and pretraining also differ.
\begin{table}[t]
\centering\footnotesize
\setlength{\tabcolsep}{4pt}
\caption{\textbf{Model-size comparison with matched scheduler coverage.} The same 20 Kubric clips, $480\times720$ input, clean latents, cached features and uniform heads. Both sizes are evaluated at every block and the same scheduler levels within each family. Deeper checkpoints therefore have more configurations. Best scores are synthetic selection maxima, not held-out test results or estimates of parameter-count effects alone.}
\label{tab:matched_grid_summary}
\begin{tabular*}{\linewidth}{@{\extracolsep{\fill}}lrrrrrr@{}}
\toprule
Checkpoint & Blocks & Levels & Configurations & Best block & Best log-SNR & Best $\delta\!\uparrow$\\
\midrule
CogVideoX-2B & 30 & 9 & 270 & 17 & 2.87 & 65.96\\
CogVideoX-5B & 42 & 9 & 378 & 16 & 5.25 & 62.28\\
Wan2.1-1.3B & 30 & 5 & 150 & 18 & 1.62 & 58.18\\
Wan2.1-14B & 40 & 5 & 200 & 17 & 1.62 & 58.60\\
Cosmos-2B & 28 & 5 & 140 & 26 & 1.62 & 62.53\\
Cosmos-14B & 36 & 5 & 180 & 31 & 1.62 & 55.85\\
\bottomrule
\end{tabular*}
\end{table}
 
\subsection{Repeating selection on additional synthetic clips}
\label{app:selection_replication}
Table~\ref{tab:selection_replication} repeats CogVideoX-2B block, timestep,
confidence-exponent and visibility selection. S0 uses the original 20
clips, S1 uses the next 20, and S2 uses clips 27 to 46 in the same fixed
MOVi-E export. Both additional sets exclude S0; they share 13 clips with
one another and therefore are not independent replications of each other.
Each subset uses the same 270-cell block/scheduler grid, then selects the
confidence exponent from $0,0.5,1,2,4,8,16$ and visibility from its own
anchor-pass predictions. All settings are fixed before DAVIS evaluation.

Every subset selects block 17, $t=20$, $\beta=2$, and the smoothed combined
visibility rule with thresholds $(0.16,1.00)$. Their DAVIS predictions are
identical, reaching \CxSelectionDavisAJ{} AJ. The common grid's requested
log-SNR 2.87 maps to $t=20$; the main method retains $t=19$ from its earlier
search. This control tests
repeatability within the same 47-clip pool and candidate grid, rather than
invariance to arbitrary synthetic data. It does not repeat selection for
Wan or Cosmos or change the main benchmark configuration.
\begin{table}[t]
\centering\footnotesize
\setlength{\tabcolsep}{4pt}
\caption{\textbf{Repeating joint selection on additional synthetic clips.} CogVideoX-2B: a common grid of 30 blocks and nine scheduler levels, followed by seven confidence exponents and visibility selection, all using only the named 20-clip subset. Every subset selects block 17, requested log-SNR 2.87 ($t=20$), $\beta=2$, and the median-smoothed combined visibility rule with score/cycle thresholds $(0.16,1.00)$. Clip numbers index the fixed MOVi-E export. S1 and S2 each exclude S0 but share 13 clips with one another. DAVIS evaluates all 30 videos and 650 queries with unchanged selected settings. Brackets give 95\% video intervals. Grid scores use cached features and uniform heads; final selection and DAVIS use anchor passes.}
\label{tab:selection_replication}
\begin{tabular*}{\linewidth}{@{\extracolsep{\fill}}llrrrrr@{}}
\toprule
Subset & Clip numbers & Grid $\delta\!\uparrow$ & Anchor $\delta\!\uparrow$ & DAVIS AJ$\uparrow$ [95\% CI] & DAVIS $\delta\!\uparrow$ & OA$\uparrow$\\
\midrule
S0 & 0 to 19 & 65.96 & 69.75 & 45.33 [39.71, 51.18] & 61.35 & 76.20\\
S1 & 20 to 39 & 69.09 & 73.14 & 45.33 [39.71, 51.18] & 61.35 & 76.20\\
S2 & 27 to 46 & 68.39 & 72.33 & 45.33 [39.71, 51.18] & 61.35 & 76.20\\
\bottomrule
\end{tabular*}
\end{table}
 
\FloatBarrier
\section{Evaluation protocols and reference results}
\label{app:protocol}
We compute 95\% percentile bootstrap intervals from 10,000 video resamples
with seed zero. Comparisons resample the same videos for both methods.
These intervals condition on the queries and selected configurations;
they do not include synthetic-calibration uncertainty or numerical
variation across runs. Exploratory intervals are not adjusted for
multiple comparisons.

\paragraph{Reference executions.}
The main benchmark, decoder and head tables share CogVideoX predictions
with \CxMainCogDavAJ{} AJ and \CxMainCogDavDelta{} $\delta$. Earlier feature-reuse,
source-resolution, calibration-subset, direction and error-stratification
controls, and the qualitative examples, retain an earlier execution: \OursAJ{} AJ and
\OursDelta{} $\delta$ at the same settings. These are numerical differences
between executions, not different deployed configurations. Each comparison
uses its own saved reference; we never pair aggregate scores from different runs.

TAP-Vid supplies point annotations and evaluation protocols for videos
from the DAVIS 2017 validation set~\citep{davis2017} and Kinetics-700
validation set~\citep{kinetics7002019}. Both tracking subsets and their
metrics are introduced in the TAP-Vid paper~\citep{tapvid2022}.

\subsection{DAVIS and the DiffTrack reproduction}
The TAP-Vid first evaluation on DAVIS uses all \AuditedDavisQueries{}
queries. The frame-zero subset contains 538 queries and is used only
for the DiffTrack reproduction and explicitly labelled additional
experiments. Table~\ref{tab:reproduction} distinguishes the published
DiffTrack score, our execution of the released code and our reimplementation.
The reimplementation uses posterior-mode VAE latents and the documented
decoder coordinate convention; the released pipeline samples its VAE
posterior. This reproduction provides a reference for the subsequent
changes to localisation and aggregation.

Table~\ref{tab:matched} uses this reimplementation on all first-visible
queries. It retains uniform head averaging, bidirectional query-key
matching and DiffTrack's decoder: find the target argmax for each source
token, then bilinearly sample that position field at the query using
DiffTrack's coordinate convention. Queries after frame zero use our
anchor-pass extraction. To obtain AJ and OA, we add score and cycle
visibility checks, selecting their thresholds separately on Kubric for
this readout. Thus this row compares an adapted DiffTrack readout with
our method; it is not the unmodified released tracker.

For orientation, benchmark, decoder and confidence tables use anchor
passes and the selected peak rule, except the explicitly varied rows.
The block/timestep grid and the older cross-model head diagnostics use
cached features and uniform heads. The size study first selects a grid
cell with that cached readout, then evaluates anchor passes with
checkpoint-specific confidence and visibility. Each paired comparison
uses the reference predictions identified in its caption.

\begin{table}[htbp]
\centering\small
\renewcommand{\arraystretch}{1.12}
\caption{\textbf{DiffTrack reproduction on DAVIS frame-zero queries.} All rows concern the 538 frame-zero queries. The official-code result averages its logged, rounded per-video scores. Our reimplementation uses posterior-mode VAE latents and DiffTrack's released decoder.}
\label{tab:reproduction}
\begin{tabular*}{\linewidth}{@{\extracolsep{\fill}}lr@{}}
\toprule
Implementation & Position accuracy $\delta\!\uparrow$\\
\midrule
DiffTrack (published) & \DiffTrackPaperDelta\\
Released DiffTrack implementation & 46.21\\
DiffTrack readout reimplementation & 46.47\\
\bottomrule
\end{tabular*}
\end{table}
 
\subsection{HeFT reproduction and first-mode adaptation}
\label{app:heft}
We use the released HeFT repository at revision
\texttt{040959e4} (full revision retained in the run manifests).
The initial reproduction executes its scripts with unchanged defaults:
frame-zero queries, the query frame included in evaluation, and incomplete
final 25-frame chunks discarded. Its CogVideoX AJ is \CxHeFTInitialCogAJ{},
\CxHeFTInitialGap{} below the published \HeFTcogDavAJ{}, outside our
predefined tolerance of $\pm1.0$ AJ. We do not
tune the method to close that gap. Subsequent features evaluated with
HeFT's own evaluator give \RevHeFTOwnCogDavAJ{}, \RevHeFTOwnWanDavAJ{}
and \RevHeFTOwnCosDavAJ{} AJ for CogVideoX, Wan and Cosmos; the published
values are \HeFTcogDavAJ{}, \HeFTwanDavAJ{} and \HeFTcosmosDavAJ{}.
The protocol table below uses these subsequent executions. Reproduction
differences and protocol differences must therefore be considered separately.

For first-visible queries, we group queries by anchor frame, start the
released tracking loop there and stop its backward walk at the anchor.
Search, descriptor updates, interpolation and consistency checks retain
released settings. We repeat the last input frame to complete the final
chunk, then trim tracks to the true length. On every DAVIS video and all
three backbones, frame-zero positions and visibility exactly match the
original tracker on the same padded features. This verifies the adapter,
not equivalence to extracting a truncated video.

Both methods are scored with the same vendored TAP-Vid code on identical
query annotations and frames. HeFT converts a normalised horizontal query
$x$ to $x(W-1)$ model pixels; ours uses $xW$. This difference can approach
one model pixel. Each method's output is converted back through its own
convention. Common annotations therefore do not imply identical feature
sampling. HeFT uses direct Lanczos4 resizing; ours uses the benchmark
resize followed by bilinear resizing. For all three backbone controls in
Table~\ref{tab:heft_input}, HeFT instead receives exactly our float-valued
input frames after both resizes, without its own Lanczos operation.
We pass queries at $xW-0.5$ in HeFT's pixel-index convention and map output
index $p$ back through $(p+0.5)/W$. This gives identical physical query
locations. The adapter's frame-zero parity check still passes.
Changing HeFT's input changes AJ by \RevCommonShiftCogDavAJ{}
\ciRevCommonShiftCogDavAJ{} on CogVideoX, \CxWanInputShiftAJ{}
\ciCxWanInputShiftAJ{} on Wan and \CxCosInputShiftAJ{}
\ciCxCosInputShiftAJ{} on Cosmos. Our CogVideoX and Wan AJ advantages remain
\CxLeadCommonHeFTCogDavAJ{} \ciCxLeadCommonHeFTCogDavAJ{} and
\CxWanInputLeadAJ{} \ciCxWanInputLeadAJ{}, respectively. Matching the
inputs therefore does not explain either advantage. The Cosmos AJ
difference becomes \CxCosInputLeadAJ{} \ciCxCosInputLeadAJ{}, still
uncertain, while its OA difference is \CxCosInputLeadOA{}
\ciCxCosInputLeadOA{}. HeFT's Cosmos visibility advantage therefore
persists with identical inputs.

HeFT's authors selected its head and frequency settings on DAVIS; our
method uses Kubric. The comparison does not isolate selection-dataset
choice. Published HeFT values are in Table~\ref{tab:main};
the standard TAP-Vid first comparisons are in Table~\ref{tab:matched}.
\emph{Published} denotes a score copied from HeFT's paper;
\emph{release protocol} denotes our execution scored with HeFT's evaluator;
\emph{TAP-Vid first} denotes our execution scored with the official
TAP-Vid first-query metric. Table~\ref{tab:heft_protocols} makes these
score sources explicit. We also score our saved predictions using HeFT's
unchanged evaluator on the same 538 frame-zero queries and complete
25-frame chunks, including the query frame and using its 255-coordinate
normalisation. The CogVideoX and Wan AJ advantages remain
\CxReleaseCogAJ{} \ciCxReleaseCogAJ{} and \CxReleaseWanAJ{}
\ciCxReleaseWanAJ{}; the Cosmos difference remains uncertain. Every HeFT
per-video score is reproduced before scoring ours. This isolates the
evaluation choice, not the effect of re-extracting features after truncation.
The official metric and query samplers are
vendored without modification from TAP-Net revision \texttt{730cda1c}.
The numerical reproduction gap is reported separately from the change
in evaluation protocol.

\begin{table}[t]
\centering\footnotesize
\setlength{\tabcolsep}{4pt}
\caption{\textbf{Both readouts under HeFT and TAP-Vid evaluation on DAVIS.} Published scores are copied from HeFT. The remaining rows score saved predictions. The release protocol scores frame-zero queries, drops incomplete final chunks and includes the query frame. TAP-Vid first uses all 650 first-visible queries, full video lengths and scores strictly after the query with the official metric. Release scores use HeFT\textquotesingle s unchanged evaluator and its 255-coordinate normalisation. This controls evaluation, not feature extraction after truncation. All entries are AJ$\uparrow$; native preprocessing and matched dimensions are retained. Difference intervals are paired over 30 videos.}
\label{tab:heft_protocols}
\begin{tabular*}{\linewidth}{@{\extracolsep{\fill}}lrrr@{}}
\toprule
Score source / evaluation & CogVideoX-2B & Wan2.1-1.3B & Cosmos-2B\\
\midrule
HeFT (published) & \HeFTcogDavAJ & \HeFTwanDavAJ & \HeFTcosmosDavAJ\\
HeFT (release protocol) & \RevHeFTOwnCogDavAJ & \RevHeFTOwnWanDavAJ & \RevHeFTOwnCosDavAJ\\
Ours (release protocol) & \CxReleaseCogOursAJ & \CxReleaseWanOursAJ & \CxReleaseCosOursAJ\\
Ours - HeFT (release) & \CxReleaseCogAJ{} \ciCxReleaseCogAJ & \CxReleaseWanAJ{} \ciCxReleaseWanAJ & \CxReleaseCosAJ{} \ciCxReleaseCosAJ\\
\midrule
HeFT (TAP-Vid first) & \RevHeFTCogDavAJ & \RevHeFTWanDavAJ & \RevHeFTCosDavAJ\\
Ours (TAP-Vid first) & \CxMainCogDavAJ & \BBWanDavisAJ & \HiresAJ\\
Ours - HeFT (first) & \CxLeadHeFTCogDavAJ{} \ciCxLeadHeFTCogDavAJ & \RevLeadWanDavAJ{} \ciRevLeadWanDavAJ & \RevLeadCosDavAJ{} \ciRevLeadCosDavAJ\\
\bottomrule
\end{tabular*}
\end{table}
\begin{table}[t]
\centering\footnotesize
\setlength{\tabcolsep}{4pt}
\caption{\textbf{HeFT with identical model inputs and query locations.} DAVIS, all 30 videos and 650 queries, TAP-Vid first. Each shared-input row gives HeFT our resized frames and maps queries to the same physical positions. The last column is our AJ minus each HeFT row, with paired 95\% intervals.}
\label{tab:heft_input}
\begin{tabular*}{\linewidth}{@{\extracolsep{\fill}}lrrrr@{}}
\toprule
Method / preprocessing & AJ$\uparrow$ & $\delta\!\uparrow$ & OA$\uparrow$ & Ours - HeFT AJ$\uparrow$ [95\% CI]\\
\midrule
\multicolumn{5}{l}{\textit{CogVideoX-2B, $480\times720$}}\\
HeFT (native) & \RevHeFTCogDavAJ & \RevHeFTCogDavDelta & \RevHeFTCogDavOA & \CxLeadHeFTCogDavAJ{} \ciCxLeadHeFTCogDavAJ\\
HeFT (shared input) & \RevHeFTCommonCogDavAJ & \RevHeFTCommonCogDavDelta & \RevHeFTCommonCogDavOA & \CxLeadCommonHeFTCogDavAJ{} \ciCxLeadCommonHeFTCogDavAJ\\
Ours & \CxMainCogDavAJ & \CxMainCogDavDelta & \CxMainCogDavOA & \notrep\\
\midrule\multicolumn{5}{l}{\textit{Wan2.1-1.3B, $480\times832$}}\\
HeFT (native) & \CxWanInputNativeAJ & \CxWanInputNativeDelta & \CxWanInputNativeOA & \RevLeadWanDavAJ{} \ciRevLeadWanDavAJ\\
HeFT (shared input) & \CxWanInputCommonAJ & \CxWanInputCommonDelta & \CxWanInputCommonOA & \CxWanInputLeadAJ{} \ciCxWanInputLeadAJ\\
Ours & \CxWanInputOursAJ & \CxWanInputOursDelta & \CxWanInputOursOA & \notrep\\
\midrule\multicolumn{5}{l}{\textit{Cosmos-2B, $704\times1280$}}\\
HeFT (native) & \CxCosInputNativeAJ & \CxCosInputNativeDelta & \CxCosInputNativeOA & \RevLeadCosDavAJ{} \ciRevLeadCosDavAJ\\
HeFT (shared input) & \CxCosInputCommonAJ & \CxCosInputCommonDelta & \CxCosInputCommonOA & \CxCosInputLeadAJ{} \ciCxCosInputLeadAJ\\
Ours & \CxCosInputOursAJ & \CxCosInputOursDelta & \CxCosInputOursOA & \notrep\\
\bottomrule
\end{tabular*}
\end{table}
 
On Kinetics, Table~\ref{tab:heft_kinetics} compares both methods on identical
clips and queries. Both CogVideoX and Wan cover all \RevClipsCogKin{}
recovered clips and 32,267 first-mode queries. Under HeFT's own
evaluator and released protocol, CogVideoX obtains
\RevHeFTOwnCogKinAJ{} AJ on the recovered clips, below the published
\HeFTcogKinAJ{}. Their overlap with HeFT's original clips is unverified;
we do not attribute this difference solely to the evaluator. Wan likewise
obtains \RevHeFTOwnWanKinAJ{} under HeFT's evaluator versus the published
\HeFTwanKinAJ{}. These remaining shortfalls of about 3.5 and 3.7 AJ could reflect the source clips, the unreleased
Kinetics driver or execution differences; their cause is unresolved. The CoTracker3
check below does not validate HeFT's implementation. Our claim concerns
the released code evaluated on our recovered clips, not an exact
reproduction of HeFT's published Kinetics result.

Cosmos covers the same seeded 200-clip subset used by the other subset
controls, with 5,589 first-mode queries. Our default run uses
$480\times720$ inputs; HeFT uses its released $704\times1280$ setting.
The AJ difference is \CxCosKinSubLeadAJ{} \ciCxCosKinSubLeadAJ{}.
This comparison controls clips and queries, but not input dimensions;
it does not establish a result on all recovered Kinetics clips.
HeFT's frame-zero parity check is exact on all 197 subset videos with
frame-zero queries; the remaining three have none. Its own-evaluator
score on this subset is not directly comparable with its published
full-set score.

\begin{table}[t]
\centering\footnotesize
\setlength{\tabcolsep}{4pt}
\caption{\textbf{Kinetics comparisons on identical clips and queries under TAP-Vid first.} Within each group, both methods use identical recovered clips and queries, backbone checkpoints and the official metric. Preprocessing is native to each method. CogVideoX and Wan match input dimensions and cover all 1,144 recovered clips and 32,267 queries. Cosmos covers a seeded 200-clip subset (5,589 queries) and uses different input dimensions, shown below. The last column is ours minus HeFT, with paired 95\% intervals.}
\label{tab:heft_kinetics}
\begin{tabular*}{\linewidth}{@{\extracolsep{\fill}}lrrrr@{}}
\toprule
Method & AJ$\uparrow$ & $\delta\!\uparrow$ & OA$\uparrow$ & Ours - HeFT AJ$\uparrow$ [95\% CI]\\
\midrule
\multicolumn{5}{l}{\textit{CogVideoX-2B, $480\times720$, all \RevClipsCogKin{} clips}}\\
HeFT (TAP-Vid first) & \RevHeFTCogKinAJ & \RevHeFTCogKinDelta & \RevHeFTCogKinOA & \notrep\\
Ours & \RevOursCogKinAJ & \RevOursCogKinDelta & \RevOursCogKinOA & \RevLeadCogKinAJ{} \ciRevLeadCogKinAJ\\
\midrule\multicolumn{5}{l}{\textit{Wan2.1-1.3B, $480\times832$, all \RevClipsWanKin{} clips}}\\
HeFT (TAP-Vid first) & \RevHeFTWanKinAJ & \RevHeFTWanKinDelta & \RevHeFTWanKinOA & \notrep\\
Ours & \RevOursWanKinAJ & \RevOursWanKinDelta & \RevOursWanKinOA & \RevLeadWanKinAJ{} \ciRevLeadWanKinAJ\\
\midrule\multicolumn{5}{l}{\textit{Cosmos-2B, seeded 200-clip subset}}\\
HeFT ($704\times1280$) & \CxCosKinSubHeFTAJ & \CxCosKinSubHeFTDelta & \CxCosKinSubHeFTOA & \notrep\\
Ours ($480\times720$) & \CxCosKinSubOursAJ & \CxCosKinSubOursDelta & \CxCosKinSubOursOA & \CxCosKinSubLeadAJ{} \ciCxCosKinSubLeadAJ\\
\bottomrule
\end{tabular*}
\end{table}
 
Table~\ref{tab:kinetics_subset_readouts} adds the adapted DiffTrack readout
on 200 clips drawn without using performance (seed 0) from the recovered
Kinetics set. All three readouts use the same \CxKinSubsetQueries{}
first-mode queries. Our AJ advantage over the adapted DiffTrack readout is
\RevLeadDiffTrackKinSubAJ{} \ciRevLeadDiffTrackKinSubAJ{}.
This subset evaluation does not fill its missing full-set Table~\ref{tab:main} cells.
\begin{table}[t]
\centering\footnotesize
\setlength{\tabcolsep}{4pt}
\caption{\textbf{Three readouts on the same seeded Kinetics subset.} CogVideoX-2B, $480\times720$, 200 clips and \CxKinSubsetQueries{} first-mode queries, seed 0. This subset was drawn without using performance from the 1,144 recovered clips. All rows use the official TAP-Vid metric and identical queries, with native preprocessing. The adapted DiffTrack readout has uniform heads, its argmax position-field decoder and Kubric-selected visibility. These are complete-system comparisons. Brackets give 95\% video intervals, paired for differences; subset scores must not be compared with full-set rows.}
\label{tab:kinetics_subset_readouts}
\begin{tabular*}{\linewidth}{@{\extracolsep{\fill}}lrrr@{}}
\toprule
Method & AJ$\uparrow$ [95\% CI] & $\delta\!\uparrow$ [95\% CI] & OA$\uparrow$ [95\% CI]\\
\midrule
HeFT (TAP-Vid first) & 22.91 [21.27, 24.56] & 39.83 [38.03, 41.63] & 69.20 [67.09, 71.34]\\
DiffTrack readout + visibility & 31.83 [29.80, 33.88] & 42.00 [39.87, 44.10] & 75.76 [73.75, 77.74]\\
Ours & 40.80 [38.32, 43.26] & 56.43 [53.95, 58.83] & 77.80 [76.12, 79.40]\\
\midrule
Ours - DiffTrack readout & +8.97 [+8.03, +9.93] & +14.43 [+13.39, +15.51] & +2.04 [+1.01, +3.11]\\
Ours - HeFT & +17.90 [+16.54, +19.20] & +16.60 [+15.25, +17.89] & +8.60 [+6.46, +10.80]\\
\bottomrule
\end{tabular*}
\end{table}
 
\subsection{Transfer to RGB-Stacking}
Table~\ref{tab:rgbstacking} evaluates the same CogVideoX-2B configuration
on a synthetic manipulation domain without selection on its annotations.
The two readout rows change only visibility at fixed positions. CoTracker3
uses its scaled offline checkpoint, with window length 60, $384\times512$
internal resizing and the released visibility-confidence product threshold
of 0.6. Its primary row processes all queries jointly, as in our other
CoTracker3 evaluations. The single-point check processes one query at a time
with an $8\times8$ support grid. Both use the same 50 videos, 1,498 queries
and metric as our readout. CoTracker3 is ahead on every video; single-point
evaluation changes its AJ by only \CxRgbSingleJointAJ{}
\ciCxRgbSingleJointAJ{}. These results establish transfer
of our fixed configuration, but no generalisation advantage over the
trained tracker on this domain.
\begin{table}[t]
\centering\footnotesize
\setlength{\tabcolsep}{4pt}
\caption{\textbf{RGB-Stacking transfer and a trained reference on identical queries.} All rows use the same 50 synthetic robot-manipulation videos, 1,498 first-mode queries and official TAP-Vid metric. For our CogVideoX-2B readout, the DAVIS/Kinetics configuration is unchanged: block 17, $t=19$, $\beta=2$, anchor passes, $480\times720$, local $5\times5$ decoding. The selected visibility rule uses Kubric thresholds 0.16 and 1.0. Intervals resample videos. CoTracker3 uses its scaled offline checkpoint and released evaluation settings; joint queries are the primary comparison. Only the two readout rows share positions. Differences have paired intervals.}
\label{tab:rgbstacking}
\begin{tabular*}{\linewidth}{@{\extracolsep{\fill}}lrrr@{}}
\toprule
Method / setting & AJ$\uparrow$ [95\% CI] & $\delta\!\uparrow$ [95\% CI] & OA$\uparrow$ [95\% CI]\\
\midrule
Ours, always visible & 51.48 [48.52, 54.48] & 73.49 [71.41, 75.53] & 80.95 [77.92, 83.77]\\
Ours, Kubric visibility & 54.21 [51.33, 57.03] & 73.49 [71.41, 75.53] & 77.70 [75.65, 79.74]\\
CoTracker3, joint & 74.49 [72.02, 76.84] & 85.00 [83.15, 86.75] & 91.54 [90.35, 92.67]\\
CoTracker3, single point & 74.60 [72.21, 76.89] & 85.34 [83.59, 87.01] & 92.16 [91.05, 93.23]\\
\midrule
Ours - CoTracker3 joint & -20.28 [-22.39, -18.24] & -11.51 [-12.76, -10.24] & -13.85 [-15.47, -12.24]\\
CoTracker3 single - joint & +0.11 [-0.54, +0.77] & +0.34 [-0.00, +0.71] & +0.62 [+0.09, +1.14]\\
\bottomrule
\end{tabular*}
\end{table}

\subsection{Kinetics reconstruction and validation}
We recover \KineticsClipsOurs{} of the \KineticsClipsFull{} labelled clips.
The available archive lacks \texttt{BBSK3Wv0jXM\_000112\_000122},
\texttt{G4Z1Ug34B5I\_000224\_000234} and
\texttt{pk1yi\_HMsAI\_000053\_000063}; no fallback copy was recovered.
Source identifiers and temporal alignment are recorded in the
reconstruction manifest. For each complete backbone run, we check all
70 expected shard partitions: video names, query counts, saved predictions
and consistent extraction and decoding settings. The three backbone runs
cover the same recovered clips and use their unchanged synthetic
visibility rules.

A CoTracker3 offline check obtains \CTKineticsAJ{} AJ, compared with the
published \CTKineticsPaperAJ{}~\citep{cotracker3}. We process benchmark
queries jointly, while the paper evaluates each query separately with
support points. The similar scores provide a basic pipeline check, but
do not establish identical tracking protocols or source-video reconstruction.

\subsection{Published comparisons}
Table~\ref{tab:references} identifies the source of each published benchmark
entry. Our recovered Kinetics clip set and HeFT's published evaluation
are not verified to be identical. Point Prompting reports a 30-clip
Kinetics sample; Opt-CWM values are taken from HeFT's reference table,
which does not specify their clip count. DiffTrack's DAVIS and Kinetics
entries also come from separate reported evaluations.

\begin{table}[htbp]
\centering\footnotesize
\renewcommand{\arraystretch}{1.12}
\caption{\textbf{Sources and scope of published benchmark results.} Provenance of the reference entries in Table~\ref{tab:main}. Values come from the listed publications; evaluations run by us are reported separately.}
\label{tab:references}
\begin{tabular*}{\linewidth}{@{\extracolsep{\fill}}lll@{}}
\toprule
Entry & Source & Scope\\
\midrule
HeFT & Table 1, v2~\citep{heft2025} & Kinetics clip count unstated\\
CoTracker3, TAPNext & HeFT Table 1, v2 & reference values from that table\\
DiTracker & Table 3, v2~\citep{ditracker2025} & trained CoTracker3 head + DiT\\
Opt-CWM, DIFT & HeFT Table 1, v2 & clip count not specified there\\
DiffTrack, DAVIS & original paper~\citep{difftrack2025} & frame-zero queries\\
DiffTrack, Kinetics & HeFT Table 1, v2 & separate reported evaluation\\
Point Prompting & Table 1, v2~\citep{pointprompting2025} & one query/video; 30 Kinetics clips\\
KL-tracing & Table 3~\citep{kltracing2025} & DAVIS first mode\\
\bottomrule
\end{tabular*}
\end{table}
 
\FloatBarrier
\section{Computational cost}
\label{app:cost}
\begin{figure}[htbp]
\centering
\includegraphics[width=\linewidth]{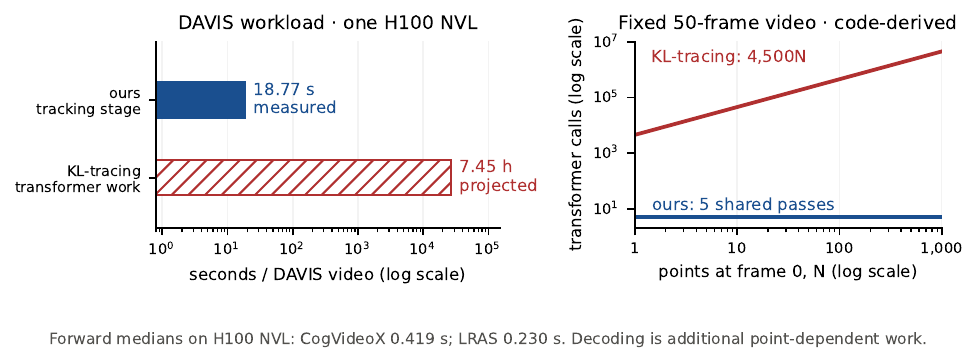}
\caption{\textbf{Shared inference and repeated query-conditioned calls.}
Left: our measured tracking stage and projected KL-tracing transformer
work for the DAVIS workload on the same H100 NVL. LRAS uses its released
architecture with random weights; this is not an end-to-end comparison.
Right: counted transformer calls for a 50-frame video with all queries
at frame zero. Decoding grows with query count, and new anchors can add
shared passes.}
\label{fig:cost}
\end{figure}

The cost comparison combines measured tracking-stage time, measured
transformer-call time and workload counts. This section specifies each
quantity and derives the projections in Figure~\ref{fig:cost}.

\subsection{Timing measurements}
The headline timer starts after input resizing and ends after CUDA
synchronisation, before final predictions are copied to the host.
It includes VAE encoding, transformer passes, score-map construction,
head weighting, position decoding and cycle-consistency checks. It excludes
dataset/model loading, resizing, final host copies, separate visibility
smoothing and thresholding, metric evaluation and output serialisation.

Table~\ref{tab:timings} reports this tracking stage separately from
individual transformer calls. Call measurements use bfloat16 on one H100
NVL, with 15 repetitions after warm-up. We report their median and observed
range. For KL-tracing, we instantiate its LRAS backbone with random weights
at the released call shape: 6,552 tokens, including 922 target tokens.
This measures the architecture's call cost without reproducing its tracking
predictions. The forward-only median is \KLForwardSeconds{} seconds;
including mask construction gives \KLMaskForwardSeconds{} seconds.

\begin{table}[htbp]
\centering\small
\renewcommand{\arraystretch}{1.12}
\caption{\textbf{Measured timings on one H100 NVL.} The tracking stage covers encoding through position decoding and cycle-consistency checks; timer boundaries are specified in the text. Transformer calls use bfloat16 and 15 timed repetitions after warm-up. LRAS uses random weights in the released architecture. The KL-tracing rows are individual call measurements, not full-tracker runtimes.}
\label{tab:timings}
\begin{tabular*}{\linewidth}{@{\extracolsep{\fill}}llrr@{}}
\toprule
Workload & Statistic & Seconds$\downarrow$ & Call range (s)$\downarrow$\\
\midrule
ours, DAVIS video & mean over 30 videos & 18.77 & -\\
CogVideoX, 13-frame call & median & 0.419 & 0.418-0.421\\
LRAS, cached-mask call & median & 0.230 & 0.214-0.241\\
LRAS, mask creation + call & median & 0.262 & 0.260-0.270\\
\bottomrule
\end{tabular*}
\end{table}
 
\subsection{KL-tracing workload projection}
The DAVIS workload contains \DavisVideos{} videos,
\AuditedDavisFrames{} frames, \AuditedDavisQueries{} queries and
\AuditedDavisEntries{} point-frame entries. Entries include the query
frames, following KL-tracing's preprocessing. Its released inference loop
uses nine zoom evaluations, five mask rollouts and two predictive calls
per entry, giving 90 transformer calls per entry and
\AuditedKLForwards{} calls in total.

Multiplying this count by the measured forward-only median and dividing
by the number of videos gives \KLProjectedHoursVideo{} hours of transformer
work per average video. Including mask construction gives
\KLMaskProjectedHoursVideo{} hours. These projections omit quantisation,
perturbation preparation, KL-map computation, remaining orchestration and
I/O. They quantify transformer work on the measured hardware, rather than
complete end-to-end tracking latency.

\subsection{Dependence on query count}
The right panel of Figure~\ref{fig:cost} fixes a separate workload:
a 50-frame video with every query at frame zero. We run the chunk
construction function to count the shared transformer passes and plot
that count as the number of points $N$ increases. For a video of $T$
frames, KL-tracing uses $90NT$ calls in this setting, including the query
frame. The panel compares transformer-call counts, not total runtime.

For our readout, fixing the video, resolution and anchors fixes the shared
encoding, transformer execution and score-map construction. Each added
point requires row interpolation, local decoding, a cycle-consistency check and
visibility processing. This point-dependent work grows with $N$, while
the per-point share of extraction falls as more points reuse it. Adding
new anchor frames can increase the shared work as well. The computational
advantage therefore comes from reusing inference, without requiring a
perfectly flat total-runtime curve.

\subsection{Operation counts and feature caching}
Table~\ref{tab:operations} reports call counts and measured per-call FLOPs.
The headline readout dispatches \AuditedHeadlineForwards{} transformer
passes: 1,033 contain 13 frames and seven contain 12. Applying the measured
13-frame cost to every call approximates the transformer total.
VAE encoding is counted per distinct video frame and shared across anchors.

The cached variant uses \AuditedCachedForwards{} transformer passes on the
same videos. Its saved runtime was measured on a different GPU, so the
comparison establishes a reduction in calls rather than a matched latency
improvement. We likewise do not assign these per-call costs to HeFT or
Point Prompting, whose tokenisation, input shapes and inference procedures
would need separate measurements.

\begin{table}[htbp]
\centering\small
\renewcommand{\arraystretch}{1.12}
\caption{\textbf{Operation accounting for the DAVIS workload.} Readout call counts are recorded in the runs; the KL count follows the released preprocessing and inference loops. Per-call FLOPs count dispatched operations, not every operation in a tracking pipeline. The CogVideoX call cost is for 13 frames; seven anchor-pass calls have only 12. VAE encoding is separate and shared across anchors.}
\label{tab:operations}
\begin{tabular*}{\linewidth}{@{\extracolsep{\fill}}lrr@{}}
\toprule
Operation & Calls & TFLOP / call$\downarrow$\\
\midrule
CogVideoX, anchor passes & 1,040 & 120.00\\
CogVideoX, cached extraction & 277 & 120.00\\
CogVideoX VAE, one frame & 1,999 & 4.78\\
LRAS, 6,552 tokens & 3,499,290 & 107.44\\
\bottomrule
\end{tabular*}
\end{table}
\FloatBarrier
\section{Controlled localisation experiments}
\label{app:decoder}
Tables~\ref{tab:decoder_full} and~\ref{tab:decoder_contrasts} report the
full set of component combinations underlying Table~\ref{tab:decoder_controlled}.
All variants share one feature extraction per video, descriptors, head
weights, block, timestep, queries and visibility predictions.
For each coordinate convention we test nearest and bilinear source-row
sampling and windows of $1\times1$, $3\times3$ and $5\times5$ tokens.
The one-token case returns argmax; larger windows average existing scores
without another softmax or a fitted temperature.
Bidirectional score averaging is held fixed in the decoder controls;
Appendix~\ref{app:direction} tests it separately.

The DiffTrack rows use the coordinate mapping in its released decoder.
Source queries at model-pixel coordinates $(x_m,y_m)$ map to normalised
sampling coordinates
\[
g_x=2\frac{x_m/16}{w-m}-1,\qquad
g_y=2\frac{y_m/16}{h-m}-1,\qquad m=\frac{W}{64\cdot16}.
\]
Here $W$ is the model-input width and $h,w$ are the token-grid dimensions.
DiffTrack converts decoded target token coordinates $(u,v)$ to model pixels
as $(16u,16v)$. The token-centre convention instead samples source rows at
$(x_m/16-1/2,y_m/16-1/2)$, normalised by $(w-1,h-1)$, and returns target
pixels $(16(u+1/2),16(v+1/2))$.
For example, target token index zero maps to pixel zero under DiffTrack's
convention and pixel eight under the token-centre convention, in each axis.
Table~\ref{tab:decoder_controlled} switches both source and target mappings
together; these are coordinate changes within the same readout.
Two additional controls change only one side's convention. Both are worse
here, showing why a consistent source/target convention matters.

The position-field controls first decode a target argmax at each source token,
then interpolate the resulting positions at the query. They separate
the stage of interpolation from its use. The rounding control starts
from the current local prediction and rounds it to the nearest corrected
token centre. The nearest-ground-truth-token row uses annotated positions;
it gives the best possible position accuracy when outputs are restricted
to token centres.

Tables~\ref{tab:main} to~\ref{tab:heads_controlled} use the same CogVideoX-2B
DAVIS reference predictions, including their visibility masks. This
shared extraction gives \CxDecoderCurrentDav{} $\delta$; an earlier
execution of the same configuration gave \OursDelta{}. We recompute the
HeFT and DiffTrack differences and visibility controls from the shared
reference. Earlier feature-reuse, source-resolution, calibration-subset and
error-stratification studies retain their original predictions and references.
Kubric scores are selection-set diagnostics. DAVIS measures transfer of
the fixed interventions.
\begin{table}[t]
\centering\footnotesize
\setlength{\tabcolsep}{4pt}
\caption{\textbf{Complete decoder controls.} Same features and visibility throughout. DiffTrack denotes its coordinate convention, not its complete readout. Field rows decode each source token before interpolating positions; all other rows interpolate scores before decoding. The final row uses annotations and only bounds token-centre outputs.}
\label{tab:decoder_full}
\begin{tabular*}{\linewidth}{@{\extracolsep{\fill}}lrrr@{}}
\toprule
Decoder variant & Kubric $\delta\!\uparrow$ & DAVIS AJ$\uparrow$ & DAVIS $\delta\!\uparrow$\\
\midrule
Nearest, DiffTrack, $1\times1$ & 43.79 & 28.23 & 40.84\\
Nearest, DiffTrack, $3\times3$ & 47.54 & 31.02 & 44.18\\
Nearest, DiffTrack, $5\times5$ & 47.60 & 30.86 & 44.09\\
Bilinear, DiffTrack, $1\times1$ & 47.04 & 30.45 & 43.35\\
Bilinear, DiffTrack, $3\times3$ & 58.21 & 37.07 & 51.57\\
Bilinear, DiffTrack, $5\times5$ & 59.19 & 37.70 & 52.42\\
Nearest, token centres, $1\times1$ & 47.66 & 32.52 & 45.40\\
Nearest, token centres, $3\times3$ & 51.99 & 36.32 & 49.79\\
Nearest, token centres, $5\times5$ & 51.81 & 35.83 & 49.14\\
Bilinear, token centres, $1\times1$ & 50.34 & 34.15 & 47.71\\
Bilinear, token centres, $3\times3$ & 68.17 & 44.93 & 60.96\\
Bilinear, token centres, $5\times5$ & 69.74 & 45.21 & 61.27\\
Interpolate argmax field, DiffTrack coordinates & 49.82 & 31.66 & 45.09\\
Interpolate argmax field, centres & 53.35 & 36.93 & 51.12\\
DiffTrack source, centre target (argmax) & 42.73 & 28.19 & 40.31\\
Centre source, DiffTrack target (argmax) & 37.36 & 23.95 & 34.95\\
Round current prediction to token centre & 51.86 & 35.10 & 48.85\\
GT nearest target token (diagnostic) & 63.40 & 41.42 & 63.35\\
\bottomrule
\end{tabular*}
\end{table}
\begin{table}[t]
\centering\scriptsize
\setlength{\tabcolsep}{4pt}
\caption{\textbf{Controlled changes in decoder position accuracy.} Source interpolation compares bilinear sampling with the nearest source token. Intervals use paired video bootstrap resampling. The interaction subtracts the nearest-source local-decoding gain from the bilinear-source gain. These contrasts do not form an additive attribution.}
\label{tab:decoder_contrasts}
\begin{tabular*}{\linewidth}{@{\extracolsep{\fill}}lrr@{}}
\toprule
Change & Kubric $\Delta\delta\!\uparrow$ [95\% CI] & DAVIS $\Delta\delta\!\uparrow$ [95\% CI]\\
\midrule
Source interpolation (argmax, token centres) & +2.68 [+2.33, +2.99] & +2.31 [+1.78, +2.83]\\
Source interpolation (local mean, token centres) & +17.93 [+16.20, +19.63] & +12.13 [+10.11, +14.30]\\
Local mean vs argmax (bilinear source, token centres) & +19.41 [+17.51, +21.26] & +13.56 [+11.31, +15.95]\\
Interaction: window size and source sampling & +15.26 [+13.54, +16.96] & +9.82 [+7.84, +12.06]\\
Local mean vs its rounded prediction & +17.89 [+16.19, +19.54] & +12.42 [+10.20, +14.78]\\
Rounded local mean vs argmax & +1.52 [+1.15, +1.87] & +1.15 [+0.71, +1.62]\\
Full decoder vs interpolated argmax (DiffTrack coordinates) & +19.92 [+18.10, +21.63] & +16.18 [+13.86, +18.72]\\
Interpolate scores vs positions (token centres) & -3.02 [-5.43, -0.72] & -3.42 [-6.16, -0.92]\\
Interpolate scores vs positions (DiffTrack coordinates) & -2.78 [-4.47, -1.08] & -1.74 [-3.28, -0.15]\\
\bottomrule
\end{tabular*}
\end{table}
 
\paragraph{Replication on Wan.}
Tables~\ref{tab:decoder_wan_full} and~\ref{tab:decoder_wan_contrasts}
repeat the decoder controls on Wan2.1-1.3B at its original selected
configuration. Each variant uses the same extracted features and the
reference's actual visibility mask, not just the same visibility thresholds.
The local mean improves DAVIS $\delta$ by \CxWanLocalGain{}
\ciCxWanLocalGain{} over argmax with bilinear source sampling and
token-centre coordinates fixed. Rounding removes \CxWanSubtokenGain{}
\ciCxWanSubtokenGain{} points; the source-sampling interaction is
\CxWanInteraction{} \ciCxWanInteraction{}. Thus the sub-token explanation
and the interaction both extend to a second backbone.
This new paired extraction gives \CxWanDecoderRefDelta{} DAVIS $\delta$,
compared with \BBWanDavisDelta{} in the earlier benchmark run. All decoder
differences use the new shared extraction; the benchmark tables retain
their original reference. No hyperparameters are reselected.
\begin{table}[t]
\centering\footnotesize
\setlength{\tabcolsep}{4pt}
\caption{\textbf{Decoder controls repeated on Wan2.1-1.3B.} Block 18, $t=129$, $\beta=2$, clean latents, anchor passes and $480\times832$ input. All variants share features, queries and the reference\textquotesingle s predicted visibility mask (cycle threshold 1.5); no settings are reselected. The 20 Kubric clips and 30 DAVIS videos are the same as in the CogVideoX control. DiffTrack denotes the coordinate formula in Appendix~\ref{app:decoder}, not a released Wan tracker. The final row uses annotations.}
\label{tab:decoder_wan_full}
\begin{tabular*}{\linewidth}{@{\extracolsep{\fill}}lrrr@{}}
\toprule
Decoder variant & Kubric $\delta\!\uparrow$ & DAVIS AJ$\uparrow$ & DAVIS $\delta\!\uparrow$\\
\midrule
Nearest, DiffTrack, $1\times1$ & 40.84 & 27.87 & 40.12\\
Nearest, DiffTrack, $3\times3$ & 43.90 & 30.54 & 43.39\\
Nearest, DiffTrack, $5\times5$ & 43.77 & 30.39 & 43.16\\
Bilinear, DiffTrack, $1\times1$ & 43.73 & 29.65 & 41.82\\
Bilinear, DiffTrack, $3\times3$ & 53.71 & 36.17 & 50.22\\
Bilinear, DiffTrack, $5\times5$ & 54.12 & 37.09 & 51.38\\
Nearest, token centres, $1\times1$ & 44.87 & 32.37 & 44.76\\
Nearest, token centres, $3\times3$ & 48.68 & 35.85 & 48.93\\
Nearest, token centres, $5\times5$ & 48.48 & 35.20 & 48.03\\
Bilinear, token centres, $1\times1$ & 46.77 & 34.56 & 46.21\\
Bilinear, token centres, $3\times3$ & 59.89 & 43.59 & 57.41\\
Bilinear, token centres, $5\times5$ & 60.33 & 43.61 & 57.40\\
Interpolate argmax field, DiffTrack coordinates & 45.59 & 29.30 & 42.48\\
Interpolate argmax field, centres & 47.98 & 33.82 & 47.31\\
DiffTrack source, centre target (argmax) & 38.57 & 26.86 & 38.31\\
Centre source, DiffTrack target (argmax) & 35.29 & 25.35 & 34.70\\
Round current prediction to token centre & 48.46 & 35.56 & 47.34\\
GT nearest target token (diagnostic) & 64.91 & 44.93 & 64.74\\
\bottomrule
\end{tabular*}
\end{table}
\begin{table}[t]
\centering\scriptsize
\setlength{\tabcolsep}{4pt}
\caption{\textbf{Controlled decoder differences on Wan2.1-1.3B.} Definitions match Table~\ref{tab:decoder_contrasts}; 95\% intervals use paired video resampling. Every contrast uses the shared extraction in Table~\ref{tab:decoder_wan_full}. Bilinear source sampling and local decoding again interact.}
\label{tab:decoder_wan_contrasts}
\begin{tabular*}{\linewidth}{@{\extracolsep{\fill}}lrr@{}}
\toprule
Change & Kubric $\Delta\delta\!\uparrow$ [95\% CI] & DAVIS $\Delta\delta\!\uparrow$ [95\% CI]\\
\midrule
Source interpolation (argmax, token centres) & +1.90 [+1.54, +2.24] & +1.45 [+0.97, +1.95]\\
Source interpolation (local mean, token centres) & +11.85 [+10.55, +13.18] & +9.37 [+7.57, +11.30]\\
Local mean vs argmax (bilinear source, token centres) & +13.56 [+12.11, +14.98] & +11.18 [+9.40, +13.00]\\
Interaction: window size and source sampling & +9.95 [+8.84, +11.11] & +7.91 [+6.32, +9.62]\\
Local mean vs its rounded prediction & +11.87 [+10.60, +13.13] & +10.06 [+8.53, +11.64]\\
Rounded local mean vs argmax & +1.69 [+1.36, +2.01] & +1.12 [+0.53, +1.74]\\
Full decoder vs interpolated argmax (DiffTrack coordinates) & +14.74 [+12.67, +16.65] & +14.91 [+12.77, +17.01]\\
Interpolate scores vs positions (token centres) & -1.20 [-3.03, +0.62] & -1.10 [-3.34, +1.11]\\
Interpolate scores vs positions (DiffTrack coordinates) & -1.87 [-3.48, -0.28] & -0.67 [-2.61, +1.24]\\
\bottomrule
\end{tabular*}
\end{table}
 
\subsection{Matching direction}
\label{app:direction}
Equation~\ref{eq:corr} averages forward query-key scores and transposed
backward query-key scores. Tables~\ref{tab:direction_results}
and~\ref{tab:direction_contrasts} replace this average with either direction
alone on all three backbones. The selected block, timestep, input size,
head-weighting rule and local decoder remain fixed. Confidence weights are
computed from each direction's maps, so the intervention measures the
effect of matching direction within the current aggregation rule.

We distinguish three visibility controls. Copying the bidirectional
reference's actual masks to each variant isolates position changes in AJ.
Applying the original thresholds to a variant's new scores and cycles
also changes visibility; this is a separate control. Finally, reselecting
visibility on that variant's Kubric predictions evaluates the recalibrated
system. All six single-direction variants have lower DAVIS AJ in every
comparison, with paired intervals below zero. Five also have lower
position accuracy; backward-only Wan has a change of
\CxDirectionWanBwdMaskDelta{} \ciCxDirectionWanBwdMaskDelta{}.
Its AJ still falls with fixed masks and after recalibration.

The reference predictions come from earlier executions at the same
settings, rather than a shared extraction with the variants. Their
CogVideoX score is \OursAJ{} AJ; the main comparison retains
\CxMainCogDavAJ{} from the later common reference. The intervals describe
variation across videos, not numerical variation across devices.
\begin{table}[t]
\centering\footnotesize
\setlength{\tabcolsep}{4pt}
\caption{\textbf{Forward, backward and bidirectional matching.} Original blocks, timesteps, input sizes, clean latents, anchor passes, head-weighting rules and local decoder are fixed. Head weights are computed from each variant\textquotesingle s maps. Kubric uses 20 selection clips; DAVIS uses 30 videos and 650 first-mode queries. DAVIS AJ and OA use each variant\textquotesingle s Kubric-selected visibility rule. Bidirectional references retain the earlier executions used by this study; the CogVideoX reference is \OursAJ{} AJ, rather than the later shared extraction in Table~\ref{tab:main}.}
\label{tab:direction_results}
\begin{tabular*}{\linewidth}{@{\extracolsep{\fill}}lrrrr@{}}
\toprule
Matching direction & Kubric $\delta\!\uparrow$ & DAVIS AJ$\uparrow$ & DAVIS $\delta\!\uparrow$ & DAVIS OA$\uparrow$\\
\midrule
\multicolumn{5}{l}{\textit{CogVideoX-2B, $480\times720$}}\\
Bidirectional & 69.72 & 45.31 & 61.29 & 76.19\\
Forward only & 68.74 & 44.13 & 60.07 & 76.07\\
Backward only & 66.90 & 43.13 & 58.96 & 78.18\\
\addlinespace
\multicolumn{5}{l}{\textit{Wan2.1-1.3B, $480\times832$}}\\
Bidirectional & 60.34 & 43.64 & 57.42 & 79.22\\
Forward only & 52.52 & 39.74 & 50.19 & 76.49\\
Backward only & 60.46 & 41.23 & 58.48 & 79.94\\
\addlinespace
\multicolumn{5}{l}{\textit{Cosmos-2B, $480\times720$}}\\
Bidirectional & 63.84 & 39.73 & 54.83 & 74.64\\
Forward only & 53.35 & 35.36 & 48.77 & 75.56\\
Backward only & 54.35 & 34.11 & 48.19 & 75.38\\
\addlinespace
\bottomrule
\end{tabular*}
\end{table}
\begin{table}[t]
\centering\scriptsize
\setlength{\tabcolsep}{4pt}
\caption{\textbf{Separating position and visibility effects of matching direction.} Each entry is the single direction minus its bidirectional reference, with a paired 95\% video interval. Fixed masks copy the reference\textquotesingle s predicted visibility to the variant positions, isolating position changes in AJ. Retained thresholds apply the original rule to the variant\textquotesingle s own scores and cycles; recalibrated rules are selected on its Kubric predictions. Position accuracy is independent of these masks. All settings other than matching direction and the stated visibility intervention are fixed. References and variants were extracted in separate runs.}
\label{tab:direction_contrasts}
\begin{tabular*}{\linewidth}{@{\extracolsep{\fill}}llrrrr@{}}
\toprule
Backbone & Direction & $\Delta\delta\!\uparrow$ & $\Delta$AJ$\uparrow$: fixed masks & $\Delta$AJ$\uparrow$: retained thresholds & $\Delta$AJ$\uparrow$: recalibrated\\
\midrule
CogVideoX-2B & Forward & -1.22 [-1.87, -0.55] & -0.81 [-1.33, -0.31] & -1.05 [-1.93, -0.20] & -1.18 [-1.98, -0.42]\\
CogVideoX-2B & Backward & -2.34 [-2.96, -1.71] & -1.79 [-2.36, -1.23] & -2.52 [-3.82, -1.22] & -2.18 [-3.30, -1.08]\\
Wan2.1-1.3B & Forward & -7.23 [-8.22, -6.25] & -7.30 [-8.43, -6.23] & -3.88 [-4.93, -2.75] & -3.90 [-4.99, -2.76]\\
Wan2.1-1.3B & Backward & +1.06 [-0.04, +2.20] & -1.59 [-2.14, -1.07] & -4.51 [-5.40, -3.68] & -2.41 [-3.62, -1.19]\\
Cosmos-2B & Forward & -6.06 [-7.34, -4.83] & -4.63 [-5.74, -3.58] & -4.33 [-5.51, -3.21] & -4.38 [-5.52, -3.31]\\
Cosmos-2B & Backward & -6.64 [-8.09, -5.17] & -5.14 [-6.42, -3.90] & -5.78 [-7.18, -4.40] & -5.62 [-6.94, -4.34]\\
\bottomrule
\end{tabular*}
\end{table}
 
\FloatBarrier
\section{Confidence statistics and deployable head rules}
\label{app:confidence}
\begin{figure}[t]
\centering
\includegraphics[width=.82\linewidth]{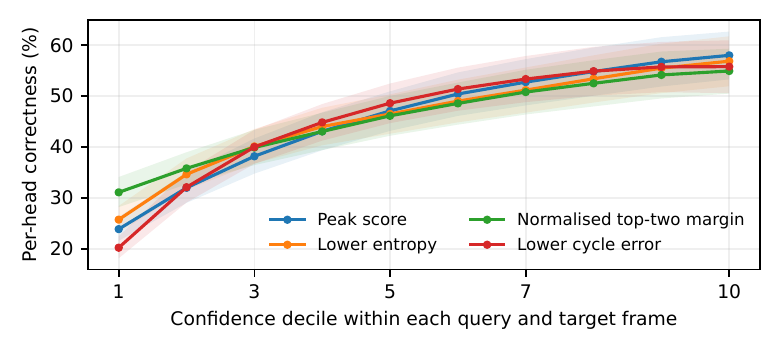}
\caption{\textbf{Confidence and per-head correctness.}
CogVideoX-2B on DAVIS. Heads are ranked within each visible query/target
pair and grouped into confidence deciles, controlling query difficulty.
The vertical axis averages correctness over the five TAP-Vid distance
thresholds, then over videos. Shading gives 95\% video bootstrap intervals.
Lower entropy and cycle error are treated as higher confidence.
These are retrospective measurements of annotation-free statistics;
annotations are not supplied to the aggregation rules.}
\label{fig:confidence}
\end{figure}

Figure~\ref{fig:confidence} relates head confidence to correctness;
Table~\ref{tab:heads_full} reports the annotation-free rules and oracle diagnostics.
For a score row $S_h$, let
$z_h=\sum_j S_h(j)$ and $p_h=S_h/z_h$.
Peak confidence is $\max_j S_h(j)$.
Entropy is $H_h=-\sum_jp_h(j)\log p_h(j)/\log M$.
We save both the raw top-two difference and the difference divided by
$z_h$; the deployable margin rule uses the latter.
Cycle error applies the same local forward and reverse decoder to each
head and measures return distance in token coordinates.

Weights are proportional to squared peak score, $\exp(-H_h/0.3)$,
normalised margin, or $\exp(-e_h)$, respectively, then normalised across
heads. Peak exponents were swept on Kubric; entropy, margin and cycle
weighting use single fixed scales. Their comparison is not a ranking after
equal hyperparameter-search budgets. None is fitted on DAVIS.
Top-$k$ rules equally average the best
$k\in\{1,2,4\}$ heads according to each statistic.
All deployable rules compute weights at source tokens before continuous
query interpolation and before repeated-pair averaging, as in the
current readout.

The confidence analysis measures statistics at continuous query locations
after repeated-pair averaging. It correlates confidence ranks with negative
Euclidean position error within each visible query/target pair, averages
within videos and bootstraps videos. Lower entropy and cycle error count
as higher confidence.
The correlation describes the relation between confidence and correctness;
the aggregation experiment tests whether using that confidence improves tracks.

Peak weighting and the deployable fixed head are selected by Kubric
position accuracy. Retrospective choices use DAVIS annotations to select
a fixed head, a head for each video, or one head for each complete query
trajectory. Results use the official metric's pooling of visible positions
within videos. They differ from the earlier equal-query, cached-feature
diagnostic in Appendix~\ref{app:oracles}.
All controlled rows use the peak rule's predicted visibility mask.
A separate full-system check selects visibility independently on Kubric.
Peak weighting gives \CxReviewPeakAJ{} AJ, \CxReviewPeakDelta{} $\delta$ and
\CxReviewPeakOA{} OA, versus \CxReviewUniformAJ{}, \CxReviewUniformDelta{} and
\CxReviewUniformOA{} for uniform averaging. Paired peak-minus-uniform
differences are \CxReviewHeadAJ{} \ciCxReviewHeadAJ{} AJ,
\CxReviewHeadDelta{} \ciCxReviewHeadDelta{} $\delta$ and
\CxReviewHeadOA{} \ciCxReviewHeadOA{} OA. The localisation and AJ gains
persist; the OA difference remains uncertain.
No benchmark annotation enters a deployable selection rule.
The head gain in Table~\ref{tab:heads_controlled} is conditional on the
local decoder. The adapted DiffTrack row uses uniform heads from a separate
extraction; comparing it with the peak-weighted position-field control
does not form a shared-feature head-by-decoder factorial experiment.
\begin{table}[t]
\centering\footnotesize
\setlength{\tabcolsep}{4pt}
\caption{\textbf{All annotation-free head rules and oracle diagnostics.} DAVIS video means and 95\% video bootstrap intervals. All rows use the same visibility predictions.}
\label{tab:heads_full}
\begin{tabular*}{\linewidth}{@{\extracolsep{\fill}}lrrr@{}}
\toprule
Rule & AJ$\uparrow$ & $\delta\!\uparrow$ [95\% CI] & OA$\uparrow$\\
\midrule
Cycle weighting & 44.33 & 59.91 [54.90, 64.89] & 76.14\\
Cycle top 1 & 42.06 & 56.99 [51.78, 62.18] & 76.14\\
Cycle top 2 & 44.03 & 59.29 [54.02, 64.50] & 76.14\\
Cycle top 4 & 45.12 & 60.76 [55.47, 65.97] & 76.14\\
Entropy weighting & 44.54 & 60.27 [55.28, 65.23] & 76.14\\
Entropy top 1 & 43.35 & 59.03 [54.33, 63.63] & 76.14\\
Entropy top 2 & 44.54 & 60.55 [55.79, 65.24] & 76.14\\
Lowest-entropy four heads & 45.42 & 61.54 [56.67, 66.35] & 76.14\\
Margin weighting & 44.09 & 59.86 [54.98, 64.69] & 76.14\\
Margin top 1 & 41.18 & 56.20 [51.71, 60.63] & 76.14\\
Margin top 2 & 42.30 & 57.80 [53.29, 62.23] & 76.14\\
Margin top 4 & 43.30 & 58.92 [54.28, 63.50] & 76.14\\
Peak weighting (selected) & 45.21 & 61.27 [56.26, 66.23] & 76.14\\
Peak top 1 & 42.78 & 58.48 [53.95, 62.92] & 76.14\\
Peak top 2 & 43.73 & 59.64 [55.00, 64.18] & 76.14\\
Peak top 4 & 44.65 & 60.67 [55.87, 65.40] & 76.14\\
Uniform mean & 42.96 & 58.37 [53.65, 62.98] & 76.14\\
Fixed head selected on Kubric & 42.42 & 57.05 [51.88, 62.14] & 76.14\\
\midrule\multicolumn{4}{l}{\textit{Retrospective oracles using DAVIS annotations}}\\
Best fixed head (DAVIS oracle) & 42.83 & 57.50 [52.34, 62.61] & 76.14\\
Per-video head (oracle) & 43.54 & 59.50 [54.91, 64.17] & 76.14\\
Per-query head (oracle) & 47.43 & 65.78 [61.41, 70.15] & 76.14\\
\bottomrule
\end{tabular*}
\end{table}
 
\FloatBarrier
\section{Visibility controls and calibration sensitivity}
\label{app:visibility}
Tables~\ref{tab:visibility_cog}, \ref{tab:visibility_wan} and
\ref{tab:visibility_cos} hold positions fixed and vary visibility.
Rows with retained thresholds use the current rule's values for available cues;
for a cue absent from the current rule, we use its Kubric-selected
single-cue threshold. Rows with reselected thresholds maximise each rule's
synthetic AJ. This separates a change to the rule from
a change to its calibration. Smoothing uses a three-frame median with
replicated endpoints. Delta is identical for all rules within a model
and benchmark.

Within each video, the visible-to-occluded error rate is the fraction of
annotated visible positions predicted as occluded. The occluded-to-visible
rate is the fraction of annotated occluded positions predicted as visible.
We average each rate over videos containing positions of that class.
OA instead measures the fraction of all evaluated positions classified
correctly within each video, then averages over videos. Because the
proportion of visible positions varies between videos, the two averaged
error rates alone do not determine OA. We save the underlying counts and
the number of videos contributing to each rate.

Table~\ref{tab:heft_visibility} applies current, always-visible and annotated
visibility to saved HeFT and readout positions. The entries using predicted visibility reproduce
the common scorer's per-video metrics to numerical tolerance.
This differs from removing a visibility check inside HeFT: that change
can also alter search and descriptor updates, and hence positions.

Table~\ref{tab:calibration_subsets} repeats only visibility selection.
A seed-zero permutation partitions the original 20 Kubric clips into
disjoint groups at each size. Groups at different sizes overlap; size
20 has only one group. Each selected rule transfers unchanged to DAVIS
and Kinetics. The expanded candidate set can select a different full-set
rule from the original deployment rule, as for Wan. Specifically, the
original combined rule always smoothed both cues; this ablation also
allows their unsmoothed conjunction. We report that
conditional study separately rather than replacing the benchmark setting.
Appendix~\ref{app:selection_replication} separately repeats joint
block, timestep, confidence and visibility selection on additional
CogVideoX calibration clips.
\subsection{Results at fixed positions}
Table~\ref{tab:visibility_controlled} changes visibility while keeping
positions fixed. Each deployable rule selects its thresholds on Kubric.
For CogVideoX, the selected combined rule improves AJ over declaring
every point visible. Score alone with median smoothing gives a similar
DAVIS AJ point estimate; the data do not establish that adding cycle
consistency is necessary for this configuration.
\begin{table}[t]
\centering\footnotesize
\setlength{\tabcolsep}{4pt}
\caption{\textbf{Visibility at fixed CogVideoX positions.} Each deployable row selects thresholds on Kubric. DAVIS $\delta$ stays at \CxMainCogDavDelta{}; Kinetics $\delta$ stays at \OursKinDelta{}. False occlusion is the fraction of visible points predicted occluded; missed occlusion is the fraction of occluded points predicted visible. Rates (\%) average videos containing that class. Median uses three frames.}
\label{tab:visibility_controlled}
\begin{tabular*}{\linewidth}{@{\extracolsep{\fill}}lrrrrr@{}}
\toprule
 & \multicolumn{4}{c}{DAVIS} & Kinetics\\\cmidrule(lr){2-5}\cmidrule(lr){6-6}
Visibility rule & AJ$\uparrow$ & OA$\uparrow$ & \shortstack{False\\occlusion $\downarrow$} & \shortstack{Missed\\occlusion $\downarrow$} & AJ$\uparrow$\\
\midrule
Always visible & 40.13 & 75.13 & 0.00 & 100.00 & 36.32\\
Peak score & 44.82 & 75.89 & 23.03 & 30.51 & 43.53\\
Peak score + median & 45.29 & 76.49 & 22.53 & 30.00 & 43.86\\
Cycle consistency & 42.39 & 76.47 & 14.03 & 52.19 & 40.44\\
Cycle + median & 42.51 & 76.81 & 13.37 & 52.86 & 40.59\\
Score + cycle & 45.06 & 76.41 & 22.17 & 31.06 & 43.71\\
Score + cycle + median & 45.21 & 76.14 & 23.69 & 27.57 & 44.00\\
Selected method & 45.21 & 76.14 & 23.69 & 27.57 & 44.00\\
Oracle visibility & 50.70 & 100.00 & 0.00 & 0.00 & 48.60\\
\bottomrule
\end{tabular*}
\end{table}
 
Replacing predicted visibility with annotated visibility raises CogVideoX
AJ to \CxVisOracleDav{} on DAVIS and \CxVisOracleKin{} on Kinetics:
gains of \CxVisGapDav{} \ciCxVisGapDav{} and
\CxVisGapKin{} \ciCxVisGapKin{}, respectively.
This diagnostic isolates the effect of correcting visibility at fixed
positions. It is not a general upper bound on AJ, because suppressing an
incorrect visible prediction can sometimes increase that metric.

For Cosmos at matched input dimensions, HeFT labels fewer visible points
as occluded (\CxCosHeFTFalseOcc{}\% versus \CxCosOursFalseOcc{}\%),
but misses more actual occlusions
(\CxCosHeFTMissedOcc{}\% versus \CxCosOursMissedOcc{}\%).
Its higher OA therefore combines opposing class-error differences.
Giving both methods annotated visibility leaves an AJ difference of
\CxCosOracleDifference{} \ciCxCosOracleDifference{}.
This result does not establish whether visibility accounts for the Cosmos
AJ difference.
The following tables give all backbones and both benchmarks.

\paragraph{Calibration sensitivity.}
Holding features, positions and confidence weighting fixed, we repeat
visibility selection on disjoint subsets of the original synthetic clips.
With one clip, CogVideoX DAVIS AJ ranges from
\CxCalOneMin{} to \CxCalOneMax{}; with five clips, it ranges from
\CxCalFiveMin{} to \CxCalFiveMax{}.
Table~\ref{tab:calibration_subsets} gives all subset sizes and backbones.
This tests visibility calibration conditional on the selected features,
not the robustness of block, timestep or confidence-exponent selection.

\begin{table}[t]
\centering\scriptsize
\setlength{\tabcolsep}{4pt}
\caption{\textbf{Visibility rules and threshold selection: CogVideoX-2B.} Retained thresholds come from the selected method, or from the Kubric single-cue selection if that cue is absent from the method. Reselected thresholds maximise Kubric AJ for that rule. Positions remain fixed. Median uses three frames. False and missed occlusion are class-conditional error rates (\%), defined in Table~\ref{tab:visibility_controlled}. Oracle visibility uses benchmark annotations. $\delta$ is \CxMainCogDavDelta{} on DAVIS and \OursKinDelta{} on Kinetics.}
\label{tab:visibility_cog}
\begin{tabular*}{\linewidth}{@{\extracolsep{\fill}}llrrrrrrrr@{}}
\toprule
 & & \multicolumn{4}{c}{DAVIS} & \multicolumn{4}{c}{Kinetics}\\\cmidrule(lr){3-6}\cmidrule(lr){7-10}
Visibility rule & Thresholds & AJ$\uparrow$ & OA$\uparrow$ & \shortstack{False\\occl. $\downarrow$} & \shortstack{Missed\\occl. $\downarrow$} & AJ$\uparrow$ & OA$\uparrow$ & \shortstack{False\\occl. $\downarrow$} & \shortstack{Missed\\occl. $\downarrow$}\\
\midrule
Always visible & \notrep & 40.13 & 75.13 & 0.00 & 100.00 & 36.32 & 68.14 & 0.00 & 100.00\\
Selected method & Original & 45.21 & 76.14 & 23.69 & 27.57 & 44.00 & 79.08 & 23.24 & 27.46\\
Peak score & Retained & 44.82 & 75.89 & 23.03 & 30.51 & 43.53 & 78.65 & 22.54 & 30.39\\
Peak score & Reselected & 44.82 & 75.89 & 23.03 & 30.51 & 43.53 & 78.65 & 22.54 & 30.39\\
Peak score + median & Retained & 45.29 & 76.49 & 22.53 & 30.00 & 43.86 & 79.07 & 22.40 & 29.59\\
Peak score + median & Reselected & 45.29 & 76.49 & 22.53 & 30.00 & 43.86 & 79.07 & 22.40 & 29.59\\
Cycle consistency & Retained & 42.35 & 77.66 & 8.60 & 66.41 & 39.85 & 76.30 & 8.15 & 61.89\\
Cycle consistency & Reselected & 42.39 & 76.47 & 14.03 & 52.19 & 40.44 & 76.56 & 12.49 & 52.57\\
Cycle consistency + median & Retained & 42.30 & 77.74 & 7.78 & 68.61 & 39.89 & 76.61 & 7.55 & 62.13\\
Cycle consistency + median & Reselected & 42.51 & 76.81 & 13.37 & 52.86 & 40.59 & 77.01 & 12.08 & 52.15\\
Score + cycle & Retained & 44.77 & 75.53 & 24.40 & 27.82 & 43.69 & 78.66 & 23.51 & 28.01\\
Score + cycle & Reselected & 45.06 & 76.41 & 22.17 & 31.06 & 43.71 & 79.17 & 21.47 & 30.58\\
Score + cycle + median & Retained & 45.21 & 76.14 & 23.69 & 27.57 & 44.00 & 79.08 & 23.24 & 27.46\\
Score + cycle + median & Reselected & 45.21 & 76.14 & 23.69 & 27.57 & 44.00 & 79.08 & 23.24 & 27.46\\
\midrule
Oracle visibility & \notrep & 50.70 & 100.00 & 0.00 & 0.00 & 48.60 & 100.00 & 0.00 & 0.00\\
\bottomrule
\end{tabular*}
\end{table}
\begin{table}[t]
\centering\scriptsize
\setlength{\tabcolsep}{4pt}
\caption{\textbf{Visibility rules and threshold selection: Wan2.1-1.3B.} Retained thresholds come from the selected method, or from the Kubric single-cue selection if that cue is absent from the method. Reselected thresholds maximise Kubric AJ for that rule. Positions remain fixed. Median uses three frames. False and missed occlusion are class-conditional error rates (\%), defined in Table~\ref{tab:visibility_controlled}. Oracle visibility uses benchmark annotations. $\delta$ is \BBWanDavisDelta{} on DAVIS and \BBWanKinDelta{} on Kinetics.}
\label{tab:visibility_wan}
\begin{tabular*}{\linewidth}{@{\extracolsep{\fill}}llrrrrrrrr@{}}
\toprule
 & & \multicolumn{4}{c}{DAVIS} & \multicolumn{4}{c}{Kinetics}\\\cmidrule(lr){3-6}\cmidrule(lr){7-10}
Visibility rule & Thresholds & AJ$\uparrow$ & OA$\uparrow$ & \shortstack{False\\occl. $\downarrow$} & \shortstack{Missed\\occl. $\downarrow$} & AJ$\uparrow$ & OA$\uparrow$ & \shortstack{False\\occl. $\downarrow$} & \shortstack{Missed\\occl. $\downarrow$}\\
\midrule
Always visible & \notrep & 36.87 & 75.13 & 0.00 & 100.00 & 31.39 & 68.14 & 0.00 & 100.00\\
Selected method & Original & 43.64 & 79.22 & 16.60 & 37.29 & 38.98 & 79.55 & 17.91 & 32.74\\
Peak score & Retained & 38.93 & 75.89 & 12.61 & 62.46 & 34.83 & 72.04 & 21.94 & 46.21\\
Peak score & Reselected & 38.93 & 75.89 & 12.61 & 62.46 & 34.83 & 72.04 & 21.94 & 46.21\\
Peak score + median & Retained & 38.93 & 75.85 & 11.55 & 65.51 & 35.07 & 72.31 & 21.79 & 45.79\\
Peak score + median & Reselected & 38.93 & 75.85 & 11.55 & 65.51 & 35.07 & 72.31 & 21.79 & 45.79\\
Cycle consistency & Retained & 43.64 & 79.22 & 16.60 & 37.29 & 38.98 & 79.55 & 17.91 & 32.74\\
Cycle consistency & Reselected & 43.64 & 79.22 & 16.60 & 37.29 & 38.98 & 79.55 & 17.91 & 32.74\\
Cycle consistency + median & Retained & 43.50 & 80.76 & 15.22 & 36.20 & 39.10 & 80.49 & 17.40 & 31.21\\
Cycle consistency + median & Reselected & 43.49 & 80.40 & 16.34 & 34.47 & 39.20 & 80.18 & 18.78 & 29.02\\
Score + cycle & Retained & 43.62 & 77.75 & 22.20 & 27.99 & 38.77 & 76.56 & 28.70 & 20.10\\
Score + cycle & Reselected & 43.97 & 79.44 & 17.40 & 34.34 & 39.48 & 79.34 & 21.01 & 27.61\\
Score + cycle + median & Retained & 43.50 & 79.13 & 20.18 & 29.07 & 38.96 & 77.18 & 28.06 & 19.67\\
Score + cycle + median & Reselected & 43.69 & 80.80 & 15.76 & 34.41 & 39.53 & 80.12 & 20.18 & 27.15\\
\midrule
Oracle visibility & \notrep & 46.19 & 100.00 & 0.00 & 0.00 & 41.95 & 100.00 & 0.00 & 0.00\\
\bottomrule
\end{tabular*}
\end{table}
\begin{table}[t]
\centering\scriptsize
\setlength{\tabcolsep}{4pt}
\caption{\textbf{Visibility rules and threshold selection: Cosmos-2B.} Retained thresholds come from the selected method, or from the Kubric single-cue selection if that cue is absent from the method. Reselected thresholds maximise Kubric AJ for that rule. Positions remain fixed. Median uses three frames. False and missed occlusion are class-conditional error rates (\%), defined in Table~\ref{tab:visibility_controlled}. Oracle visibility uses benchmark annotations. $\delta$ is \BBCosDavisDelta{} on DAVIS and \BBCosKinDelta{} on Kinetics.}
\label{tab:visibility_cos}
\begin{tabular*}{\linewidth}{@{\extracolsep{\fill}}llrrrrrrrr@{}}
\toprule
 & & \multicolumn{4}{c}{DAVIS} & \multicolumn{4}{c}{Kinetics}\\\cmidrule(lr){3-6}\cmidrule(lr){7-10}
Visibility rule & Thresholds & AJ$\uparrow$ & OA$\uparrow$ & \shortstack{False\\occl. $\downarrow$} & \shortstack{Missed\\occl. $\downarrow$} & AJ$\uparrow$ & OA$\uparrow$ & \shortstack{False\\occl. $\downarrow$} & \shortstack{Missed\\occl. $\downarrow$}\\
\midrule
Always visible & \notrep & 35.18 & 75.13 & 0.00 & 100.00 & 33.16 & 68.14 & 0.00 & 100.00\\
Selected method & Original & 39.73 & 74.64 & 26.46 & 25.13 & 39.63 & 77.58 & 23.04 & 31.73\\
Peak score & Retained & 39.32 & 74.44 & 25.83 & 27.10 & 39.28 & 77.25 & 22.12 & 34.71\\
Peak score & Reselected & 39.32 & 74.44 & 25.83 & 27.10 & 39.28 & 77.25 & 22.12 & 34.71\\
Peak score + median & Retained & 39.88 & 75.04 & 25.49 & 25.82 & 39.51 & 77.64 & 22.02 & 33.96\\
Peak score + median & Reselected & 39.88 & 75.04 & 25.49 & 25.82 & 39.51 & 77.64 & 22.02 & 33.96\\
Cycle consistency & Retained & 36.73 & 75.96 & 7.89 & 71.42 & 35.24 & 72.89 & 7.39 & 72.40\\
Cycle consistency & Reselected & 36.79 & 74.83 & 12.72 & 61.49 & 35.91 & 73.49 & 11.43 & 62.14\\
Cycle consistency + median & Retained & 36.61 & 76.25 & 6.32 & 75.32 & 35.20 & 73.02 & 6.49 & 73.54\\
Cycle consistency + median & Reselected & 36.76 & 75.27 & 11.20 & 64.00 & 35.96 & 73.82 & 10.61 & 62.63\\
Score + cycle & Retained & 39.16 & 73.89 & 27.21 & 25.23 & 39.41 & 77.13 & 23.39 & 32.21\\
Score + cycle & Reselected & 39.49 & 75.53 & 22.87 & 30.92 & 39.02 & 77.55 & 19.75 & 38.06\\
Score + cycle + median & Retained & 39.73 & 74.64 & 26.46 & 25.13 & 39.63 & 77.58 & 23.04 & 31.73\\
Score + cycle + median & Reselected & 39.73 & 74.64 & 26.46 & 25.13 & 39.63 & 77.58 & 23.04 & 31.73\\
\midrule
Oracle visibility & \notrep & 44.13 & 100.00 & 0.00 & 0.00 & 43.66 & 100.00 & 0.00 & 0.00\\
\bottomrule
\end{tabular*}
\end{table}
\begin{table}[t]
\centering\footnotesize
\setlength{\tabcolsep}{4pt}
\caption{\textbf{Visibility diagnostics for HeFT and our readout on DAVIS.} Predicted positions are held fixed within each method. Inputs have matched dimensions (Cosmos: $704\times1280$) but retain native preprocessing. Both methods use TAP-Vid first. Oracle visibility uses annotations. Error rates (\%) use each method\textquotesingle s predicted visibility and the definitions in Table~\ref{tab:visibility_controlled}.}
\label{tab:heft_visibility}
\begin{tabular*}{\linewidth}{@{\extracolsep{\fill}}lrrrrrr@{}}
\toprule
 & & \multicolumn{3}{c}{AJ$\uparrow$ with indicated visibility} & \multicolumn{2}{c}{Error rate (\%)$\downarrow$}\\\cmidrule(lr){3-5}\cmidrule(lr){6-7}
Backbone & Method & Predicted & All visible & Oracle & \shortstack{False\\occlusion $\downarrow$} & \shortstack{Missed\\occlusion $\downarrow$}\\
\midrule
CogVideoX-2B & HeFT & 32.11 & 29.51 & 36.97 & 13.17 & 55.92\\
CogVideoX-2B & Ours & 45.21 & 40.13 & 50.70 & 23.69 & 27.57\\
Wan2.1-1.3B & HeFT & 34.33 & 30.97 & 38.56 & 15.35 & 46.14\\
Wan2.1-1.3B & Ours & 43.64 & 36.87 & 46.19 & 16.60 & 37.29\\
Cosmos-2B & HeFT & 41.47 & 37.27 & 46.67 & 12.87 & 54.23\\
Cosmos-2B & Ours & 39.93 & 35.81 & 44.29 & 31.64 & 26.64\\
\bottomrule
\end{tabular*}
\end{table}
\begin{table}[t]
\centering\footnotesize
\setlength{\tabcolsep}{4pt}
\caption{\textbf{Sensitivity of visibility selection to the synthetic subset.} Mean and range of real-video AJ after selection, not confidence intervals. Groups are disjoint within each size and drawn from the original 20 clips; different sizes overlap. Block, timestep, confidence exponent and positions remain fixed. CogVideoX uses the earlier reference execution described in Appendix~\ref{app:decoder}.}
\label{tab:calibration_subsets}
\begin{tabular*}{\linewidth}{@{\extracolsep{\fill}}lrrrr@{}}
\toprule
Backbone & \shortstack{Clips per\\subset} & Subsets & DAVIS AJ$\uparrow$ [min, max] & Kinetics AJ$\uparrow$ [min, max]\\
\midrule
CogVideoX-2B & 1 & 20 & 44.47 [41.31, 45.47] & 43.36 [41.90, 44.00]\\
CogVideoX-2B & 5 & 4 & 45.24 [44.77, 45.47] & 43.96 [43.86, 44.00]\\
CogVideoX-2B & 10 & 2 & 45.36 [45.31, 45.40] & 44.00 [43.99, 44.00]\\
CogVideoX-2B & 20 & 1 & 45.31 [45.31, 45.31] & 44.00 [44.00, 44.00]\\
Wan2.1-1.3B & 1 & 20 & 43.50 [38.54, 43.97] & 39.01 [34.80, 39.48]\\
Wan2.1-1.3B & 5 & 4 & 43.87 [43.75, 43.97] & 39.39 [39.35, 39.48]\\
Wan2.1-1.3B & 10 & 2 & 43.96 [43.95, 43.97] & 39.46 [39.43, 39.48]\\
Wan2.1-1.3B & 20 & 1 & 43.97 [43.97, 43.97] & 39.48 [39.48, 39.48]\\
Cosmos-2B & 1 & 20 & 38.78 [32.07, 39.94] & 38.81 [36.07, 39.71]\\
Cosmos-2B & 5 & 4 & 39.71 [39.65, 39.76] & 39.55 [39.26, 39.66]\\
Cosmos-2B & 10 & 2 & 39.76 [39.65, 39.87] & 39.44 [39.21, 39.66]\\
Cosmos-2B & 20 & 1 & 39.73 [39.73, 39.73] & 39.63 [39.63, 39.63]\\
\bottomrule
\end{tabular*}
\end{table}
 
\FloatBarrier
\section{Frequency bands and HeFT components}
\label{app:cosmos_components}
\subsection{Transferring HeFT's feature choices}
Table~\ref{tab:cosmos_components} tests HeFT components in our Cosmos
readout at $704\times1280$. The key-key row replaces query-key descriptors;
the block/timestep row uses block 18 and $t=2$ together. The frequency band
retains HeFT's $(0.1,1.0)$ channel range. HeFT selected this range on DAVIS,
so it is a benchmark-informed diagnostic. Each row recalibrates visibility
on Kubric because the matching-score distribution changes.

The band improves AJ by \CxCosBandGain{} \ciCxCosBandGain{}.
Key-key descriptors instead change AJ by \CxCosKkGain{}, and HeFT's block
and timestep change it by \CxCosLayerStepGain{}. Combining the descriptors,
band, block and timestep gives \CxCosAllAj{} AJ, below the original
\HiresAJ{}. These effects depend on the readout in which the features are used;
a favourable result for one component does not justify transferring all of them.
\begin{table}[t]
\centering\footnotesize
\setlength{\tabcolsep}{4pt}
\caption{\textbf{Transferring HeFT components into our Cosmos readout.} DAVIS, $704\times1280$ input; each row recalibrates visibility on Kubric. The frequency band is HeFT\textquotesingle s DAVIS-selected value, so rows containing it are diagnostics. The block/timestep row changes both settings together. AJ differences are relative to the unchanged readout, with paired video intervals.}
\label{tab:cosmos_components}
\begin{tabular*}{\linewidth}{@{\extracolsep{\fill}}lrrrr@{}}
\toprule
Change to our readout & AJ$\uparrow$ & $\delta\!\uparrow$ & OA$\uparrow$ & AJ$\uparrow$ change [95\% CI]\\
\midrule
Current readout & 39.93 & 56.37 & 70.52 & \notrep\\
Key-key descriptors & 35.60 & 52.09 & 73.27 & -4.33 [-6.43, -2.45]\\
HeFT frequency band (DAVIS-selected) & 45.04 & 60.15 & 76.11 & +5.11 [+3.99, +6.37]\\
HeFT block and timestep & 9.03 & 17.65 & 75.13 & -30.90 [-36.47, -25.64]\\
Key-key + band + block/timestep & 20.50 & 34.48 & 59.94 & -19.43 [-23.86, -15.22]\\
\bottomrule
\end{tabular*}
\end{table}
 
Table~\ref{tab:cosmos_layer_timestep} separates block and timestep on Kubric
using cached features and uniform heads. Switching from $t=308$ to $t=2$
reduces accuracy at either block, while changing block at a fixed timestep
has a smaller effect. Input latents remain clean: this tests timestep
conditioning, not the effect of adding noise. Its extraction settings differ
from the preceding anchor-pass experiment, so the changes are not additive.
\begin{table}[t]
\centering\small
\setlength{\tabcolsep}{4pt}
\caption{\textbf{Separating block choice from timestep conditioning on Cosmos.} Kubric position accuracy $\delta$, with clean latents, cached extraction, uniform heads and $480\times720$ input. No noise is added to the input; $t$ changes the transformer\textquotesingle s conditioning. Block 26 and $t=308$ are our choices; block 18 and $t=2$ are HeFT\textquotesingle s. This extraction differs from the anchor-pass component comparison in Table~\ref{tab:cosmos_components}.}
\label{tab:cosmos_layer_timestep}
\begin{tabular*}{\linewidth}{@{\extracolsep{\fill}}lrr@{}}
\toprule
Block & $t=308$: $\delta\!\uparrow$ & $t=2$: $\delta\!\uparrow$\\
\midrule
26 & 62.53 & 42.76\\
18 & 60.68 & 42.44\\
\bottomrule
\end{tabular*}
\end{table}
 
\subsection{Band selection using only synthetic annotations}
For Wan and Cosmos, we select the lower band edge from
$\{0,0.05,0.1,0.15,0.2,0.3\}$ on the same 20 Kubric clips, with upper edge
fixed at 1 (Table~\ref{tab:band_selection}). These fractions index the
rotary channel pairs using HeFT's convention, separately for the temporal
and two spatial axes. Zero retains all channels. Matching uses the
retained query/key channels and their dimension for score normalisation.
Block, timestep, confidence exponent, extraction, input size and decoder
remain fixed. CogVideoX-2B has no rotary positional embedding, so this
intervention does not apply to it.
\begin{table}[t]
\centering\footnotesize
\setlength{\tabcolsep}{4pt}
\caption{\textbf{Selecting the rotary frequency band on Kubric.} Position accuracy $\delta\!\uparrow$ on the same 20 synthetic clips, with the original block, timestep, confidence exponent, anchor passes and decoder fixed. The upper band edge is 1; columns give the lower edge in HeFT\textquotesingle s channel-index convention. Zero retains all channels. Bold entries are selected by synthetic position accuracy. Cosmos uses $480\times720$ input and Wan $480\times832$.}
\label{tab:band_selection}
\begin{tabular*}{\linewidth}{@{\extracolsep{\fill}}lrrrrrr@{}}
\toprule
Backbone & 0 & 0.05 & 0.1 & 0.15 & 0.2 & 0.3\\
\midrule
Cosmos-2B & 63.84 & \textbf{64.71} & 63.97 & 63.37 & 63.27 & 62.21\\
Wan2.1-1.3B & 60.34 & 60.35 & 60.70 & \textbf{60.75} & 59.17 & 47.66\\
\bottomrule
\end{tabular*}
\end{table}
 
The selected lower edges are \RevBandEdgeCos{} for Cosmos and
\RevBandEdgeWan{} for Wan. Their Kubric gains are
\CxBandKubCosGain{} and \CxBandKubWanGain{} $\delta$, respectively.
For each chosen band, we select visibility thresholds on its own Kubric
predictions and transfer them unchanged to DAVIS. Table~\ref{tab:band_transfer}
reports both the original visibility thresholds and those reselected on
Kubric for the band. With thresholds retained, Cosmos gains
\CxBandCosFixedGain{} \ciCxBandCosFixedGain{} AJ. Recalibration adds
\CxBandCosRecalGain{} \ciCxBandCosRecalGain{} at unchanged positions.
The AJ gain therefore persists with the original thresholds.
After recalibration, Cosmos gains \RevBandCosDavAJ{} \ciRevBandCosDavAJ{} AJ, with an increase
on every video. Wan has no clear AJ change
(\RevBandWanDavAJ{} \ciRevBandWanDavAJ{}) and its position accuracy changes by
\RevBandWanDavDelta{} \ciRevBandWanDavDelta{}.
Synthetic gains therefore do not predict the direction of real-video
localisation changes for both backbones.
\begin{table}[t]
\centering\footnotesize
\setlength{\tabcolsep}{4pt}
\caption{\textbf{Transfer of Kubric-selected frequency bands to DAVIS.} All 30 videos, TAP-Vid first. Bands are selected on Kubric. Retained visibility thresholds come from the original method; reselected thresholds use the band\textquotesingle s Kubric predictions. Both rules transfer unchanged to DAVIS. Positions are identical between these two band rows. AJ differences are relative to all channels, with paired video intervals. These are controlled band ablations; the default method in Table~\ref{tab:main} retains all channels.}
\label{tab:band_transfer}
\begin{tabular*}{\linewidth}{@{\extracolsep{\fill}}llrrrr@{}}
\toprule
Channels & Visibility thresholds & AJ$\uparrow$ & $\delta\!\uparrow$ & OA$\uparrow$ & AJ$\uparrow$ change [95\% CI]\\
\midrule
\multicolumn{6}{l}{\textit{Cosmos-2B, $480\times720$}}\\
All channels & Original & 39.73 & 54.83 & 74.64 & \notrep\\
Selected band & Retained & 42.83 & 57.44 & 77.14 & +3.09 [+2.56, +3.71]\\
Selected band & Reselected & 43.03 & 57.44 & 78.47 & +3.30 [+2.70, +3.95]\\
\addlinespace
\multicolumn{6}{l}{\textit{Wan2.1-1.3B, $480\times832$}}\\
All channels & Original & 43.64 & 57.42 & 79.22 & \notrep\\
Selected band & Retained & 43.60 & 56.27 & 78.86 & -0.04 [-0.71, +0.57]\\
Selected band & Reselected & 43.60 & 56.27 & 78.86 & -0.04 [-0.71, +0.57]\\
\addlinespace
\bottomrule
\end{tabular*}
\end{table}
 
The same Cosmos band transfers to the seeded 200-clip Kinetics subset
(Table~\ref{tab:band_kinetics}). Retaining the original visibility thresholds
gives \CxBandCosKinFixedGain{} \ciCxBandCosKinFixedGain{} AJ; transferring
the thresholds reselected on Kubric gives \RevBandCosKinSubAJ{}
\ciRevBandCosKinSubAJ{}. Recalibration contributes
\CxBandCosKinRecalGain{} \ciCxBandCosKinRecalGain{} at fixed positions.
The position gain is \RevBandCosKinSubDelta{} \ciRevBandCosKinSubDelta{}.
This supports transfer of the band effect beyond DAVIS without attributing
it to visibility recalibration.
\begin{table}[t]
\centering\footnotesize
\setlength{\tabcolsep}{4pt}
\caption{\textbf{Transfer of the selected Cosmos band to Kinetics.} Cosmos-2B, $480\times720$, the same seeded 200 clips and \CxKinSubsetQueries{} first-mode queries as Table~\ref{tab:kinetics_subset_readouts}. The lower band edge 0.05 and both visibility settings were selected on Kubric. The retained row uses the original thresholds (0.08, 1.75); the reselected row uses (0.07, 1.25). All other settings are fixed. The band rows have identical positions. Differences are relative to all channels, with paired 95\% video intervals; this is an ablation, not a change to the default method.}
\label{tab:band_kinetics}
\begin{tabular*}{\linewidth}{@{\extracolsep{\fill}}llrrrr@{}}
\toprule
Channels & Visibility & AJ$\uparrow$ & $\delta\!\uparrow$ & OA$\uparrow$ & $\Delta$AJ$\uparrow$ [95\% CI]\\
\midrule
All channels & Original & 35.83 & 50.90 & 75.37 & \notrep\\
Selected band & Retained & 39.05 & 52.81 & 78.35 & +3.22 [+2.66, +3.81]\\
Selected band & Reselected & 39.07 & 52.81 & 79.21 & +3.24 [+2.69, +3.82]\\
\bottomrule
\end{tabular*}
\end{table}
 
Table~\ref{tab:band_heft} compares the band variants with released HeFT
under TAP-Vid first. Cosmos uses $480\times720$ input while HeFT uses
$704\times1280$. Its AJ difference changes from \RevLeadLowresCosDavAJ{}
without the band to \RevLeadBandCosDavAJ{} \ciRevLeadBandCosDavAJ{}
with the band. The interval includes zero, so the higher point estimate
does not establish an advantage over HeFT. Wan retains an AJ lead of
\CxBandLeadWanAJ{} \ciCxBandLeadWanAJ{}, and CogVideoX retains its
unmodified comparison in Table~\ref{tab:matched}. The band remains an
ablation, separate from the proposed method.
\begin{table}[t]
\centering\footnotesize
\setlength{\tabcolsep}{4pt}
\caption{\textbf{Band ablations compared with HeFT under TAP-Vid first.} DAVIS: identical videos, queries, checkpoints and metric implementation; native preprocessing. Cosmos input dimensions differ, as shown. Differences are band minus HeFT with paired 95\% intervals. CogVideoX-2B has no rotary band and retains the result in Table~\ref{tab:matched}.}
\label{tab:band_heft}
\begin{tabular*}{\linewidth}{@{\extracolsep{\fill}}lllrrr@{}}
\toprule
Backbone & Band input & HeFT input & Band AJ$\uparrow$ & HeFT AJ$\uparrow$ & $\Delta$AJ$\uparrow$ [95\% CI]\\
\midrule
Cosmos-2B & $480\times720$ & $704\times1280$ & 43.03 & 41.47 & +1.56 [-1.45, +4.69]\\
Wan2.1-1.3B & $480\times832$ & $480\times832$ & 43.60 & 34.33 & +9.27 [+6.81, +11.71]\\
\bottomrule
\end{tabular*}
\end{table}
 
\subsection{Removing components from HeFT}
Table~\ref{tab:heft_components} changes one component at a time inside
HeFT while retaining its other released settings. Query-key descriptors
reduce AJ on all three backbones; descriptor averaging improves Wan and
Cosmos. Removing the band changes Cosmos AJ by
\RevRmCosBandAJ{} \ciRevRmCosBandAJ{} but has no clear effect on Wan.
Removing the backward-consistency visibility check lowers AJ on all three
backbones. This check also controls search and descriptor updates, so the
intervention changes positions as well as visibility; Table~\ref{tab:heft_visibility}
separately holds positions fixed. Removing the local search restriction
has paired AJ intervals containing zero on all three backbones.

For Cosmos, unrestricted search uses HeFT's existing global-search path
because a frame-covering radius exceeds the local kernel's grid limit.
A Wan control gives a global-minus-local difference of
\CxHeFTSearchCheck{} \ciCxHeFTSearchCheck{} AJ.
No component setting is selected on DAVIS here.
\begin{table}[t]
\centering\scriptsize
\setlength{\tabcolsep}{4pt}
\caption{\textbf{Removing components from HeFT.} Change in DAVIS AJ relative to the complete released tracker under TAP-Vid first; paired 95\% intervals over 30 videos. Native inputs are $480\times720$ (CogVideoX), $480\times832$ (Wan) and $704\times1280$ (Cosmos). Removing the backward check also changes search and descriptor updates, so positions are not fixed. Cosmos uses HeFT\textquotesingle s global search path for the final row. CogVideoX has no rotary band.}
\label{tab:heft_components}
\begin{tabular*}{\linewidth}{@{\extracolsep{\fill}}lrrr@{}}
\toprule
Change to HeFT ($\Delta$AJ$\uparrow$) & CogVideoX-2B & Wan2.1-1.3B & Cosmos-2B\\
\midrule
Key-key to query-key & -11.32 [-13.68, -9.07] & -9.40 [-11.23, -7.63] & -2.37 [-3.45, -1.29]\\
Remove frequency band & \notrep & +0.44 [-0.64, +1.52] & -1.19 [-1.85, -0.56]\\
Remove descriptor averaging & -0.54 [-1.46, +0.44] & -2.62 [-3.93, -1.43] & -3.25 [-4.61, -1.88]\\
Remove backward visibility check & -4.10 [-5.82, -2.62] & -5.27 [-7.96, -3.04] & -6.34 [-9.30, -3.87]\\
Remove local search restriction & +0.12 [-0.60, +0.78] & -0.34 [-1.18, +0.34] & -0.47 [-1.51, +0.52]\\
\bottomrule
\end{tabular*}
\end{table}
 \FloatBarrier

\section{Attributing the gain over HeFT}
\label{app:heft_attribution}
Section~\ref{sec:matched} compares complete systems. Here we separate HeFT's
extraction from its tracker on CogVideoX-2B. All rows use DAVIS under TAP-Vid
first and report position accuracy only, because visibility does not explain
the gap: HeFT's OA is higher than ours (Table~\ref{tab:matched}).

\paragraph{Our readout on HeFT's features.}
We re-ran released HeFT and stored the features its tracker consumes: layer 15,
noised latents at $t=19$ (step 49 of 50) with classifier-free guidance and an
empty prompt, and consecutive 25-frame chunks, both for its selected head 16
and for all 30 heads. HeFT's tracker gives \RbHeftTrackerDelta{} $\delta$ on
this re-extraction, against \RevHeFTCogDavDelta{} for the run in
Table~\ref{tab:matched} on different GPU hardware.
Table~\ref{tab:heft_readout} decodes the same features with our readout. On
HeFT's head, our decoder changes $\delta$ by \RbHeadKKGain{} with HeFT's
key-key similarity and by \RbHeadQKGain{} with query-key. Over all heads,
confidence weighting adds \RbConfGainQK{} (query-key) and \RbConfGainKK{}
(key-key) over uniform weights. Every readout stays within \RbReadoutMinGain{}
to \RbReadoutMaxGain{} of HeFT's tracker, with intervals that include zero,
against a total gap of \RbFullGap{}. Which similarity is better depends on the
other choices, consistent with Table~\ref{tab:heft_components}.
\begin{table}[t]
\centering\scriptsize
\setlength{\tabcolsep}{4pt}
\caption{\textbf{Our readout on HeFT\textquotesingle s features.} CogVideoX-2B, DAVIS, TAP-Vid first, position accuracy only (predicted visibility is not used). Features are HeFT\textquotesingle s own extraction (released code: layer 15, one guided denoising step at $t=19$, consecutive 25-frame chunks), stored once and decoded by HeFT\textquotesingle s tracker or by our softargmax decoder ($5\times5$, token centres). $\Delta$ is relative to HeFT\textquotesingle s tracker on the same features, with paired 95\% intervals over 30 videos. The last row is our full pipeline (Table~\ref{tab:matched}).}
\label{tab:heft_readout}
\begin{tabular*}{\linewidth}{@{\extracolsep{\fill}}lllrr@{}}
\toprule
Features & Readout & Head weighting & $\delta\!\uparrow$ & $\Delta$ vs.\ HeFT tracker\\
\midrule
HeFT, head 16 & HeFT tracker (key-key) & -- & 47.32 & --\\
HeFT, head 16 & Ours, key-key & -- & 45.68 & -1.64 [-3.43, +0.21]\\
HeFT, head 16 & Ours, query-key & -- & 48.09 & +0.78 [-1.15, +2.89]\\
HeFT, all 30 heads & Ours, query-key & Uniform & 46.25 & -1.07 [-2.98, +1.04]\\
HeFT, all 30 heads & Ours, query-key & Confidence, $\beta=2$ & 47.19 & -0.12 [-2.46, +2.36]\\
HeFT, all 30 heads & Ours, key-key & Uniform & 47.34 & +0.02 [-1.81, +2.11]\\
HeFT, all 30 heads & Ours, key-key & Confidence, $\beta=2$ & 49.11 & +1.79 [-0.25, +4.01]\\
\midrule
Ours & Ours, query-key & Confidence, $\beta=2$ & 61.27 & +13.95 [+10.75, +17.54]\\
\bottomrule
\end{tabular*}
\end{table}
 
\paragraph{Moving our extraction toward HeFT's.}
Table~\ref{tab:extraction_split} starts from our selected configuration, rerun
in this pipeline (\RbSplitRefDelta{}; \CxMainCogDavDelta{} in
Table~\ref{tab:matched}), and changes one extraction choice at a time with our
readout fixed. Chunking dominates. In our interleaved chunks every target is
processed in the same transformer pass as the anchor, so each match is
computed under joint attention with the query frame. Consecutive chunks
process an anchor only with the frames of its own chunk, and lower $\delta$ by
\RbSplitConsecDrop{}; dropping the per-anchor passes alone accounts for
\RbSplitCachedDrop{}. Shorter consecutive chunks lose more
(\RbSplitConsecShortDrop{} at 13 frames). HeFT's block and noised latents cost
\RbSplitBlockDrop{} and \RbSplitNoiseDrop{}. With all three changes, our
pipeline gives \RbSplitAllDelta{}, within \RbSplitAllVsHeftFeat{} of our readout
on HeFT's own features with the same similarity and head weighting
(\RbAllQKConfDelta{}), so these choices account for the gap.
\begin{table}[t]
\centering\scriptsize
\setlength{\tabcolsep}{4pt}
\caption{\textbf{Moving our extraction toward HeFT\textquotesingle s, one choice at a time.} CogVideoX-2B, DAVIS, TAP-Vid first, our readout throughout (query-key, confidence weighting $\beta=2$, softargmax $5\times5$). The reference reruns the selected configuration (block 17, $t=19$, clean latents, anchor passes over interleaved 13-frame chunks) in this pipeline. Consecutive chunks cannot contain each query\textquotesingle s frame, so those rows also drop the per-anchor passes. $\Delta$ is relative to the reference, with paired 95\% intervals over 30 videos.}
\label{tab:extraction_split}
\begin{tabular*}{\linewidth}{@{\extracolsep{\fill}}lrr@{}}
\toprule
Change toward HeFT & $\delta\!\uparrow$ & $\Delta$\\
\midrule
Reference (selected configuration) & 61.29 & --\\
Block 15 instead of 17 & 57.21 & -4.09 [-5.16, -3.02]\\
Noised instead of clean latents at $t=19$ & 60.29 & -1.01 [-1.32, -0.71]\\
No per-anchor passes (cached interleaved chunks) & 60.23 & -1.06 [-1.56, -0.58]\\
Consecutive 25-frame chunks (no anchor passes) & 47.89 & -13.41 [-16.67, -10.36]\\
Consecutive 13-frame chunks (no anchor passes) & 41.39 & -19.91 [-24.80, -15.28]\\
Block 15, noised latents and consecutive 25-frame chunks & 46.24 & -15.05 [-18.26, -12.18]\\
\bottomrule
\end{tabular*}
\end{table}
 
\section{Image-model features through our readout}
\label{app:image_baselines}
To test whether a video model is needed, we pass features of three image
models through the same readout and selection rule
(Table~\ref{tab:image_baselines}): DINOv3 ViT-B/16~\citep{dinov3}, DINOv2
ViT-g/14 with registers~\citep{dinov2,registers2024} and
SD3.5-medium~\citep{sd3}. Each frame is processed independently, at an input
size giving the same $30\times45$ token grid as CogVideoX-2B. Settings are
selected by $\delta$ on the same 20 Kubric clips and applied to DAVIS
unchanged. The strongest image model, DINOv2-g, trails CogVideoX-2B by
\RbDinoTwoGapAbs{} $\delta$; the consecutive-chunk variant of
Appendix~\ref{app:heft_attribution}, which also loses joint attention with the
query frame, falls below it.

SD3.5 selects $t=0$, the smallest timestep; at its selected block and $\beta$,
Kubric $\delta$ varies by \RbSdThreeTimestepRange{} over
$t\in\{0,2,5,10,20\}$.
\begin{table}[t]
\centering\scriptsize
\setlength{\tabcolsep}{4pt}
\caption{\textbf{Image-model features through our readout.} Settings selected by $\delta$ on the same 20 Kubric clips as ours and applied to DAVIS unchanged (TAP-Vid first, position accuracy only). Inputs are sized to the same $30\times45$ token grid; DINO similarities are cosine with temperature $\tau$, SD3.5 uses query-key attention logits with confidence weighting $\beta$ on clean latents at timestep $t$. Each search was widened in rounds along any axis whose optimum lay on the grid edge (ranges covered: DINOv3 blocks 2--11, $\tau$ 0.002--0.2; DINOv2 blocks 8--39, $\tau$ 0.002--0.4; SD3.5 blocks 0--20, $t$ 0--300, $\beta$ 0--16); the selected setting is the Kubric optimum over all rounds. $\Delta$ is relative to CogVideoX-2B, with paired 95\% intervals over 30 videos.}
\label{tab:image_baselines}
\begin{tabular*}{\linewidth}{@{\extracolsep{\fill}}llrrr@{}}
\toprule
Features & Kubric-selected setting & Kubric $\delta\!\uparrow$ & DAVIS $\delta\!\uparrow$ & $\Delta$ vs.\ ours\\
\midrule
DINOv3 ViT-B/16 & block 6, $\tau=0.01$ & 54.70 & 47.48 & -13.79 [-17.82, -10.47]\\
DINOv2 ViT-g/14 (reg.) & block 16, $\tau=0.05$ & 59.30 & 52.89 & -8.38 [-10.69, -6.11]\\
SD3.5-medium & block 5, $t=0$, $\beta=4$ & 51.72 & 45.91 & -15.36 [-17.43, -13.11]\\
\midrule
CogVideoX-2B (ours) & block 17, $t=19$, $\beta=2$ & 69.74 & 61.27 & --\\
\bottomrule
\end{tabular*}
\end{table}
  \FloatBarrier

\section{Where correspondence errors occur}
\label{app:strata}
Tables~\ref{tab:strata_davis} and~\ref{tab:strata_kinetics} stratify saved
predictions by annotated displacement from the query, time since the
query, and reappearance after occlusion. Bins are specified before
analysis and do not select deployment settings. A reappearance begins
at an annotated occluded-to-visible transition after the query and ends
at the next occlusion. We report the first three visible frames and
compare them with visible frames without prior occlusion.

Accuracy is lower at large displacements and longer intervals from the
query, and on the frames immediately after reappearance. These are
descriptive comparisons between different populations, not causal
estimates of occlusion effects. The uniform-head DAVIS comparison uses
the current visibility mask but separately extracted historical features;
the controlled shared-feature head comparison remains
Table~\ref{tab:heads_controlled}. These strata compare our readouts only.
\begin{table}[t]
\centering\scriptsize
\setlength{\tabcolsep}{4pt}
\caption{\textbf{Position accuracy by motion and visibility: DAVIS.} All positions use evaluation coordinates. Scores average videos with a defined denominator; different rows therefore describe different populations. Cog, Wan and Cosmos denote CogVideoX-2B, Wan2.1-1.3B and Cosmos-2B. Cosmos uses $480\times720$ input. The uniform-head comparison uses separately extracted features.}
\label{tab:strata_davis}
\begin{tabular*}{\linewidth}{@{\extracolsep{\fill}}lrrrrrr@{}}
\toprule
Evaluation subset & Videos & Visible positions & Cog $\delta\!\uparrow$ & Wan $\delta\!\uparrow$ & Cosmos $\delta\!\uparrow$ & Cog uniform $\delta\!\uparrow$\\
\midrule
Displacement [0,4) px & 29 & 3,071 & 84.12 & 74.24 & 79.86 & 79.38\\
Displacement [4,16) px & 30 & 7,130 & 69.27 & 63.89 & 61.73 & 66.21\\
Displacement [16,64) px & 30 & 13,019 & 53.32 & 51.91 & 46.30 & 51.25\\
Displacement $\geq64$ px & 29 & 4,954 & 43.93 & 41.23 & 36.93 & 41.32\\
1 to 5 frames after query & 30 & 3,147 & 80.08 & 74.11 & 73.75 & 75.90\\
6 to 15 frames after query & 30 & 5,419 & 67.07 & 63.98 & 60.38 & 63.93\\
16 to 30 frames after query & 30 & 6,873 & 57.12 & 54.37 & 51.81 & 54.58\\
$\geq31$ frames after query & 30 & 12,735 & 46.62 & 42.95 & 41.28 & 44.59\\
First 3 visible frames after occlusion & 25 & 1,329 & 49.78 & 44.01 & 43.83 & 49.20\\
Visible, no previous occlusion & 30 & 21,375 & 62.72 & 58.73 & 55.82 & 59.53\\
\bottomrule
\end{tabular*}
\end{table}
\begin{table}[t]
\centering\scriptsize
\setlength{\tabcolsep}{4pt}
\caption{\textbf{Position accuracy by motion and visibility: Kinetics.} All positions use evaluation coordinates. Scores average videos with a defined denominator; different rows therefore describe different populations. Cog, Wan and Cosmos denote CogVideoX-2B, Wan2.1-1.3B and Cosmos-2B. Cosmos uses $480\times720$ input. }
\label{tab:strata_kinetics}
\begin{tabular*}{\linewidth}{@{\extracolsep{\fill}}lrrrrr@{}}
\toprule
Evaluation subset & Videos & Visible positions & Cog $\delta\!\uparrow$ & Wan $\delta\!\uparrow$ & Cosmos $\delta\!\uparrow$\\
\midrule
Displacement [0,4) px & 1143 & 1,520,840 & 81.81 & 68.43 & 80.76\\
Displacement [4,16) px & 1140 & 1,035,715 & 62.27 & 54.90 & 57.60\\
Displacement [16,64) px & 1116 & 1,455,010 & 42.76 & 43.46 & 37.51\\
Displacement $\geq64$ px & 1119 & 687,087 & 26.07 & 28.30 & 19.55\\
1 to 5 frames after query & 1144 & 158,324 & 80.82 & 70.74 & 78.41\\
6 to 15 frames after query & 1144 & 299,323 & 71.33 & 63.05 & 66.20\\
16 to 30 frames after query & 1144 & 416,451 & 65.76 & 59.12 & 59.90\\
$\geq31$ frames after query & 1144 & 3,824,554 & 56.21 & 50.23 & 51.41\\
First 3 visible frames after occlusion & 1061 & 76,757 & 41.55 & 37.51 & 36.79\\
Visible, no previous occlusion & 1144 & 3,682,155 & 63.15 & 56.01 & 58.28\\
\bottomrule
\end{tabular*}
\end{table}
 \FloatBarrier
 
\FloatBarrier
\section{Head-selection diagnostics}
\label{app:oracles}
The head-selection experiment asks whether different queries benefit from
different individual heads. Table~\ref{tab:headdiagnostics} compares uniform
averaging with three retrospective choices: the best head over the dataset,
the best head for each video and the best head for each query trajectory.

For each valid query, we compute position accuracy using every individual
head and uniform averaging. We average these query scores within each
video, then average videos equally. This gives each query equal weight
within its video; the headline TAP-Vid metric instead pools evaluated
visible positions before averaging videos. All columns use the same
649 valid queries. One of the 650 queries has no evaluated visible frame
and is omitted throughout.

\begin{table}[htbp]
\centering\small
\renewcommand{\arraystretch}{1.12}
\caption{\textbf{Retrospective head selection on DAVIS.}
Equal-video means of query-level position accuracy, using the same 649
valid queries throughout. All runs use cached features; block/timestep
pairs are 17/19 for CogVideoX, 18/129 for Wan and 26/308 for Cosmos.
Uniform averaging uses no annotations; the three head choices use ground
truth retrospectively. These scores use a different aggregation from
the headline benchmark results.}
\label{tab:headdiagnostics}
\begin{tabular*}{\linewidth}{@{\extracolsep{\fill}}lrrrr@{}}
\toprule
Backbone & Uniform $\delta\!\uparrow$ & Fixed-head $\delta\!\uparrow$ & Per-video $\delta\!\uparrow$ & Per-query $\delta\!\uparrow$\\
\midrule
CogVideoX-2B & \DiagCogUniform & \DiagCogFixed & \DiagCogVideo & \DiagCogQuery\\
Wan2.1-1.3B & \DiagWanUniform & \DiagWanFixed & \DiagWanVideo & \DiagWanQuery\\
Cosmos-2B & \DiagCosUniform & \DiagCosFixed & \DiagCosVideo & \DiagCosQuery\\
\bottomrule
\end{tabular*}
\end{table}

The fixed choice does not consistently improve on averaging, while
per-query choices improve the diagnostic score on every backbone.
This measures a retrospective improvement, whose recoverability must be
tested using annotation-free signals. The experiment itself does not
provide such a selector: all three choices use annotations. Their
performance on unseen videos would require a separate evaluation, and
selecting one head does not bound weighted combinations of heads.

\subsection{Head selection across model sizes}
Table~\ref{tab:size_head_diagnostics} extends the same cached-feature
analysis to CogVideoX-5B, Wan-14B and Cosmos-14B. Wan-14B has a strong fixed head:
selected retrospectively on DAVIS, it improves on uniform averaging by
\CxSizeWanLargeFixedGain{} \ciCxSizeWanLargeFixedGain{}, versus
\CxSizeWanSmallFixedGain{} \ciCxSizeWanSmallFixedGain{} for Wan-1.3B.
CogVideoX-5B also has a fixed-head advantage of \CxSizeCogLargeFixedGain{}
\ciCxSizeCogLargeFixedGain{}; Cosmos-14B has none. These comparisons reveal
information missed by uniform averaging but do not supply a deployable
head selector.
\begin{table}[t]
\centering\footnotesize
\setlength{\tabcolsep}{4pt}
\caption{\textbf{Model size and retrospective head selection on DAVIS.} Cached features at each checkpoint\textquotesingle s Kubric-selected block and timestep, with the equal-query-within-video statistic of Table~\ref{tab:headdiagnostics}. Both head choices use DAVIS annotations. Gains are in position accuracy ($\Delta\delta\!\uparrow$) relative to uniform averaging, with paired video intervals. More heads provide more opportunities for oracle selection.}
\label{tab:size_head_diagnostics}
\begin{tabular*}{\linewidth}{@{\extracolsep{\fill}}lrrrr@{}}
\toprule
Checkpoint & Heads & Uniform $\delta\!\uparrow$ & Best fixed gain [95\% CI] & Per-query gain [95\% CI]\\
\midrule
CogVideoX-2B & 30 & 57.70 & -1.15 [-2.31, -0.03] & +8.34 [+7.17, +9.45]\\
CogVideoX-5B & 48 & 53.62 & +2.94 [+1.45, +4.46] & +10.63 [+9.40, +11.94]\\
Wan2.1-1.3B & 12 & 56.51 & +0.41 [-0.83, +1.68] & +6.86 [+5.66, +8.10]\\
Wan2.1-14B & 40 & 56.09 & +6.90 [+5.55, +8.40] & +15.10 [+14.01, +16.24]\\
Cosmos-2B & 16 & 54.72 & -4.36 [-5.92, -2.91] & +3.09 [+1.62, +4.53]\\
Cosmos-14B & 40 & 53.14 & -3.01 [-4.96, -1.29] & +7.87 [+6.29, +9.59]\\
\bottomrule
\end{tabular*}
\end{table}
 
The per-query oracle also has more heads to choose from in the larger
models. To assess that effect, Table~\ref{tab:head_selection_null} compares
its gain over the best fixed head with a simulated reference. We fit
additive mean effects for head quality and query difficulty, then simulate
Gaussian residuals with the observed covariance across heads. Scores are
pooled equally over all valid queries in both observed and simulated data.
The observed gains do not exceed this reference for either size in any
of the three families. Oracle headroom alone therefore does not establish that heads
specialise for different queries; the confidence analysis in
Appendix~\ref{app:confidence} tests whether annotation-free signals identify
useful heads. This simulation is a diagnostic with a Gaussian assumption,
not a proof that query-dependent head selection cannot help.
\begin{table}[t]
\centering\small
\setlength{\tabcolsep}{4pt}
\caption{\textbf{Observed oracle gains and a reference model of head variation.} Gain of per-query selection over the best fixed head, pooling all 649 valid DAVIS queries equally. The reference simulation preserves mean head quality, query difficulty and residual covariance across heads, using Gaussian residuals (400 draws, seed zero). This uses a different averaging rule from Table~\ref{tab:size_head_diagnostics}. The final column is observed minus simulated gain; this diagnostic is not a test of a deployable selector.}
\label{tab:head_selection_null}
\begin{tabular*}{\linewidth}{@{\extracolsep{\fill}}lrrr@{}}
\toprule
Checkpoint & Observed $\Delta\delta\!\uparrow$ & Simulated $\Delta\delta\!\uparrow$ & Difference\\
\midrule
CogVideoX-2B & +9.89 & +11.29 & -1.40\\
CogVideoX-5B & +7.89 & +9.32 & -1.43\\
Wan2.1-1.3B & +6.69 & +8.45 & -1.76\\
Wan2.1-14B & +8.17 & +10.51 & -2.33\\
Cosmos-2B & +7.53 & +9.37 & -1.84\\
Cosmos-14B & +11.31 & +15.04 & -3.73\\
\bottomrule
\end{tabular*}
\end{table}
 
\clearpage
\section{Combining score maps across blocks}
\label{app:blocks}
We test two ways to combine block score maps before localisation.
Both use fixed weights across queries and compare with a single-block
reference under the same extraction and head-aggregation settings.

\subsection{Uniform block averages}
Table~\ref{tab:blockaverages} uses the default CogVideoX configuration:
anchor passes, confidence exponent two and the same \KubricClips{}
synthetic clips. All three tested combinations score below the block-17
reference, supporting the simpler single-block choice for this readout.

\begin{table}[htbp]
\centering\small
\renewcommand{\arraystretch}{1.12}
\caption{\textbf{Uniform averages of block score maps.}
CogVideoX-2B on \KubricClips{} Kubric clips, with anchor passes,
$\beta=2$, $t=19$ and $480\times720$ input. Localisation follows the
average across the listed blocks.}
\label{tab:blockaverages}
\begin{tabular*}{0.85\linewidth}{@{\extracolsep{\fill}}lr@{}}
\toprule
Blocks & Position accuracy $\delta\!\uparrow$\\
\midrule
17 & \AblRefDelta\\
15,17 & \AblBlocksFifteenSeventeen\\
17,20 & \AblBlocksSeventeenTwenty\\
15,17,20 & \AblBlocksThree\\
\bottomrule
\end{tabular*}
\end{table}

\subsection{Weighted block mixtures}
Table~\ref{tab:blockmixtures} reports a broader sweep with cached features,
uniform heads, timestep 19 and $480\times720$ input. We form
\[
 P=\alpha P_{17}+(1-\alpha)P_b,
 \qquad b\in\{14,15,16,18,20,24\},
 \quad \alpha\in\{0.5,0.7,0.8,0.9,0.95\},
\]
then localise using the mixed map. The complete 30-combination sweep is
shown. Its highest score is \MixBestScore{}, compared with
\MixReferenceScore{} for a separately executed block-17 reference with
the same configuration and sample list. This small difference provides
little evidence of a practical benefit from the tested mixtures.

\begin{table}[htbp]
\centering\small
\renewcommand{\arraystretch}{1.12}
\caption{\textbf{Fixed convex mixtures of block score maps.} Position accuracy $\delta\!\uparrow$ on 20 Kubric clips. Columns give block 17's coefficient $\alpha$; the partner receives $1-\alpha$. Cached features, uniform heads, $t=19$, input $480\times720$. The separately executed block-17 reference scores 65.94.}
\label{tab:blockmixtures}
\begin{tabular*}{\linewidth}{@{\extracolsep{\fill}}lrrrrr@{}}
\toprule
Partner block & $\alpha=0.5$ & $\alpha=0.7$ & $\alpha=0.8$ & $\alpha=0.9$ & $\alpha=0.95$\\
\midrule
14 & 62.53 & 64.17 & 64.84 & 65.43 & 65.71\\
15 & 62.72 & 64.27 & 64.93 & 65.45 & 65.71\\
16 & 61.53 & 63.78 & 64.68 & 65.41 & 65.70\\
18 & 65.99 & 66.05 & 66.04 & 65.99 & 65.97\\
20 & 62.92 & 64.45 & 65.04 & 65.53 & 65.74\\
24 & 64.02 & 65.07 & 65.42 & 65.71 & 65.81\\
\bottomrule
\end{tabular*}
\end{table}
 
Both experiments combine completed matching maps. A decoder operating
jointly on features, query-dependent or signed combinations, and refinement
of one block's prediction by another remain distinct possibilities.
The present results support the selected readout without establishing
a limit on tracking information available across depth.

\clearpage
\section{Model size and input resolution}
\label{app:scale}
\label{app:resolution}
Model size, source-image preprocessing and backbone input dimensions can
all affect accuracy. The comparisons below vary these choices separately.

\subsection{Increasing model size}
Table~\ref{tab:size_settings} gives the completed three-family DAVIS study
summarised in Table~\ref{tab:size_davis}. Each larger checkpoint uses the
best cell from the matched scheduler grid, followed by its own Kubric
confidence and visibility selection. The paired differences use the
canonical CogVideoX-2B reference. Cosmos-14B improves OA by
\CxScaleCosOA{} \ciCxScaleCosOA{}; neither its nor Wan-14B's
position-accuracy interval excludes zero. These intervals allow positive
gains and do not establish equality. The checkpoints also differ in
pretraining and architecture, so these are empirical comparisons of
available models rather than a controlled intervention on parameter count.
\begin{table}[t]
\centering\footnotesize
\setlength{\tabcolsep}{4pt}
\caption{\textbf{Settings and absolute DAVIS scores for the completed size study.} Both checkpoints use the same resolution within each family: CogVideoX and Cosmos $480\times720$, Wan $480\times832$. All use clean latents, anchor passes, a local $5\times5$ decoder and peak weighting. Blocks and timesteps come from the common-level Kubric grid; confidence and visibility are subsequently selected on Kubric. The CogVideoX-2B scores use the canonical reference in Tables~\ref{tab:main} to~\ref{tab:heads_controlled}. Cosmos-14B offloads 16 blocks to host memory. The earlier fixed-exponent Wan study in Table~\ref{tab:scaling} is a separate setting.}
\label{tab:size_settings}
\begin{tabular*}{\linewidth}{@{\extracolsep{\fill}}lrrrlrrr@{}}
\toprule
Checkpoint & Block & $t$ & $\beta$ & Visibility & AJ$\uparrow$ & $\delta\!\uparrow$ & OA$\uparrow$\\
\midrule
CogVideoX-2B & 17 & 19 & 2.0 & combo 0.16, 1 & 45.21 & 61.27 & 76.14\\
CogVideoX-5B & 16 & 4 & 1.0 & combo 0.1, 1.25 & 39.06 & 54.65 & 73.50\\
Wan2.1-1.3B & 18 & 129 & 2.0 & cycle 1.5 & 43.64 & 57.42 & 79.22\\
Wan2.1-14B & 17 & 129 & 4.0 & combo 0.12, 1.25 & 42.33 & 58.07 & 77.33\\
Cosmos-2B & 26 & 308 & 1.0 & combo 0.08, 1.75 & 39.73 & 54.83 & 74.64\\
Cosmos-14B & 31 & 308 & 2.0 & combo 0.07, 1.25 & 41.67 & 56.31 & 78.99\\
\bottomrule
\end{tabular*}
\end{table}
 
Table~\ref{tab:scaling} separates our Wan size comparison from Point
Prompting's published ablation~\citep{pointprompting2025}. Each row
supports its own within-method size trend. Comparing the gains between
rows would also involve their different query and source-image protocols,
as discussed in Section~\ref{sec:scale}.

\begin{table}[htbp]
\centering\small
\renewcommand{\arraystretch}{1.12}
\caption{\textbf{Tracking accuracy with two Wan model sizes.} Our DAVIS pair uses all 650 first-mode queries, benchmark-resolution source frames, $480\times832$ backbone input, anchor passes and $\beta=2$; selected blocks are 18 and 17. Point Prompting's published ablation uses one query per video and original-resolution source frames~\citep{pointprompting2025}. Compare model sizes within each row.}
\label{tab:scaling}
\begin{tabular*}{\linewidth}{@{\extracolsep{\fill}}lrrr@{}}
\toprule
Method and setting & 1.3B $\delta\!\uparrow$ & 14B $\delta\!\uparrow$ & Change in $\delta\!\uparrow$\\
\midrule
Ours (TAP-Vid first) & 57.42 & 57.94 & +0.52\\
Point Prompting, published & \PPwanSmallDelta & \PPwanLargeDelta & \PPWanScaleGain\\
\bottomrule
\end{tabular*}
\end{table}
 
\subsection{Source-frame preprocessing}
Table~\ref{tab:sourceinput} changes the source-frame resize while holding
backbone input dimensions and readout settings fixed. This study retains
its original reference execution (more details in Appendix~\ref{app:decoder}). The direct path skips
the intermediate $256\times256$ resize. It increases the CogVideoX point estimate and leaves Wan almost unchanged.
The Cosmos increase has a paired interval including zero. The standard
path is retained for the main benchmark comparisons.

\begin{table}[htbp]
\centering\small
\renewcommand{\arraystretch}{1.12}
\caption{\textbf{Source-frame resizing.} DAVIS position accuracy with fixed backbone input size and readout settings. The standard path resizes to $256\times256$ before the backbone input; the direct path skips that intermediate resize. All 650 first-mode queries are scored.}
\label{tab:sourceinput}
\begin{tabular*}{\linewidth}{@{\extracolsep{\fill}}lrrr@{}}
\toprule
Checkpoint & Backbone input & Via $256^2$: $\delta\!\uparrow$ & Direct source: $\delta\!\uparrow$\\
\midrule
CogVideoX-2B & $480\times720$ & 61.29 & 62.07\\
Wan2.1-1.3B & $480\times832$ & 57.42 & 57.38\\
Cosmos-2B & $480\times720$ & 54.83 & 55.57\\
\bottomrule
\end{tabular*}
\end{table}
 
\subsection{Backbone input resolution}
Increasing the Cosmos input resolution raises the position-accuracy point
estimate, with paired interval \ciHiresGainDelta{}, and lowers OA, with
interval \ciHiresGainOA{} (Table~\ref{tab:cosmosresolution}). We keep
the standard source-frame path and recalibrate visibility on synthetic
data for each size. These full-system changes do not isolate visibility
errors; Appendix~\ref{app:visibility} examines visibility at fixed positions.
The direct HeFT comparison in Table~\ref{tab:matched} shares input dimensions
and has an uncertain AJ difference.

\begin{table}[htbp]
\centering\small
\renewcommand{\arraystretch}{1.12}
\caption{\textbf{Backbone input resolution on Cosmos-2B.} Our runs share the standard source-frame path and decoder, with visibility calibrated on synthetic data separately for each size. HeFT retains its native preprocessing and tracking settings. Its TAP-Vid first row uses the same queries and frames as ours; its published row uses a different protocol (more details in Appendix~\ref{app:heft}).}
\label{tab:cosmosresolution}
\begin{tabular*}{\linewidth}{@{\extracolsep{\fill}}lrrrr@{}}
\toprule
Method & Input & AJ$\uparrow$ & $\delta\!\uparrow$ & OA$\uparrow$\\
\midrule
Ours & $480\times720$ & 39.73 & 54.83 & 74.64\\
Ours & $704\times1280$ & 39.93 & 56.37 & 70.52\\
HeFT (TAP-Vid first) & $704\times1280$ & \RevHeFTCosDavAJ & \RevHeFTCosDavDelta & \RevHeFTCosDavOA\\
HeFT (published) & $704\times1280$ & \HeFTcosmosDavAJ & \HeFTcosmosDavDelta & \HeFTcosmosDavOA\\
\bottomrule
\end{tabular*}
\end{table}
 
\clearpage
\section{Adaptation and trajectory decoding}
\label{app:tto}
We investigate three additional ways to use the frozen generator:
changing its input latents, fitting head weights for each video and
decoding a trajectory jointly across frames. Table~\ref{tab:adaptation}
compares each with a reference that uses the same query set and extraction
mode. These experiments use CogVideoX-2B and uniform-head references,
separately from the final confidence-weighted configuration.

\subsection{Latent inversion}
DDIM inversion~\citep{ddim2021} offers an alternative to reading features
from clean latents at a nonzero timestep. We deterministically invert the
per-frame latents along CogVideoX's velocity-prediction schedule, using an
empty prompt and no guidance. The inversion grid follows the 50-step
trailing schedule, starting with cumulative signal coefficient one and
retaining latents at the requested timestep. The comparison reads block 17
at timestep 19 using identical frame-zero anchor chunks.
Inverted chunk latents are cached before readout. The stored timer excludes
cache construction, so it does not measure total adaptation cost.

\subsection{Per-video head weights}
To test adaptation of the aggregation rule, we fit one vector of normalised
head weights per video and discard it afterwards. The objective combines
VAE-latent appearance agreement, cycle consistency, temporal smoothness
and regularisation towards uniform weights. Their coefficients are 10,
one, $0.1$ and $0.01$, respectively. Optimisation uses up to 150 steps,
with held-out within-video triplets for early stopping.

Cycle consistency alone can reward a head that always matches a location to
itself. A motion-based guard therefore excludes such heads, and the
objectives give greater weight to moving regions. This experiment asks
whether the remaining heads can be combined more effectively using these
within-video objectives.

\subsection{Joint trajectory decoding}
With cached features, we construct both anchor-to-target appearance scores
and consecutive-frame transition scores. Dynamic programming selects the
token path maximising their summed log scores, with a transition coefficient
of $0.5$ selected on synthetic data. Local sub-cell refinement then adjusts
the selected state in each frame. We evaluate both frame-zero and
TAP-Vid first queries against their respective cached local-decoder
references.

\begin{table}[htbp]
\centering\small
\renewcommand{\arraystretch}{1.12}
\caption{\textbf{Adaptation and trajectory decoding on DAVIS.} Each row has a reference with the same query set and extraction mode. Frame-zero rows use 538 queries; all-first uses 650. CogVideoX-2B, block 17, $t=19$, $480\times720$ input. References use uniform heads; the fitted-weight variant replaces that aggregation. The path coefficient is 0.5, selected on synthetic data. These references differ from the final confidence-weighted readout.}
\label{tab:adaptation}
\begin{tabular*}{\linewidth}{@{\extracolsep{\fill}}lllrr@{}}
\toprule
Variant & Query set & Extraction & Reference $\delta\!\uparrow$ & Variant $\delta\!\uparrow$\\
\midrule
DDIM inversion & frame zero & anchor pass & 59.64 & 59.56\\
fitted head weights & frame zero & anchor pass & 59.64 & 59.31\\
path decoder & frame zero & cached & 58.83 & 58.78\\
path decoder & all first & cached & 57.36 & 57.29\\
\bottomrule
\end{tabular*}
\end{table}
 
All three alternatives yield position scores close to their references.
Paired intervals for their localisation differences include zero, so these
experiments do not establish either a gain or a loss. They provide no clear
benefit warranting inclusion in the current readout.
The comparisons concern these particular objectives, schedules and decoding
rules; they leave other forms of adaptation and joint feature decoding open.

\clearpage
\section{Tracking through occlusion}
\label{app:qualitative}

Figure~\ref{fig:qualitative} shows examples of the complete readout.

\begin{figure}[htbp]
\centering
\includegraphics[width=\linewidth]{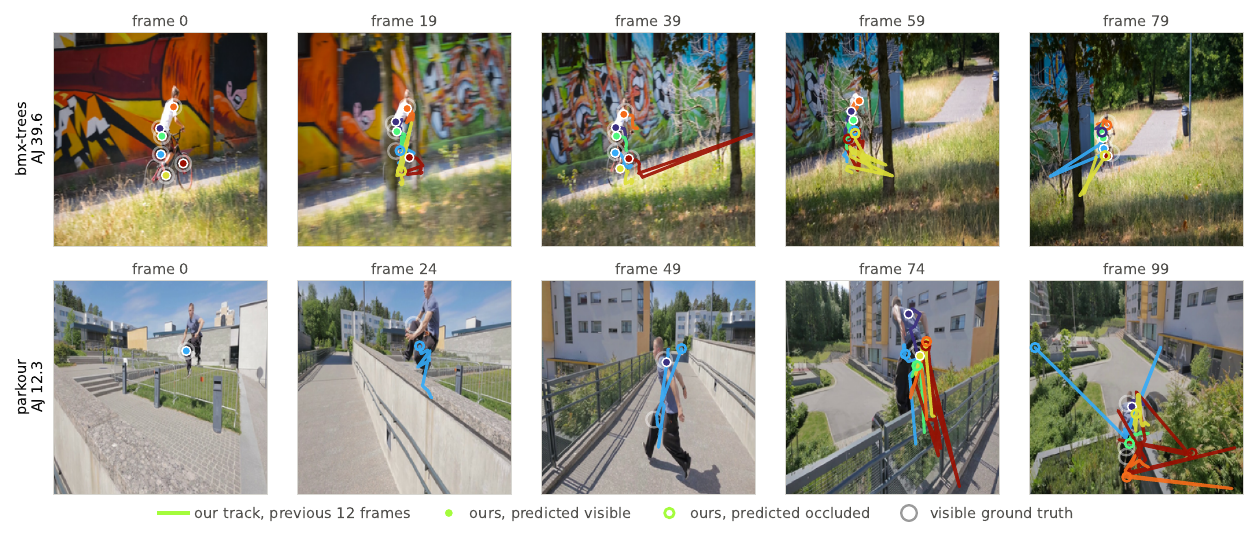}
\caption{\textbf{Occlusion and reappearance on DAVIS.}
Predictions from the headline CogVideoX readout with its selected visibility
rule. Six evenly spaced query indices are displayed per video; AJ scores
all queries over all evaluated frames. Tracks appear only from their query
time onward. Colours identify tracks, filled/hollow markers denote predicted
visibility/occlusion, and pale rings mark visible ground truth. Lines show
the preceding 12 frames. The examples include both recovered matches and
errors after occlusion.}
\label{fig:qualitative_extra}
\end{figure}

Figure~\ref{fig:qualitative_extra} shows two additional DAVIS videos,
\emph{bmx-trees} and \emph{parkour}, chosen for repeated annotated occlusion
and reappearance. In \emph{bmx-trees}, several tracks stay close to the
rider while others make large excursions. \emph{Parkour} includes
later-starting queries and substantial errors as pose and viewpoint change.
These examples make the failure modes visible alongside successful matches;
benchmark accuracy is assessed over all videos in Table~\ref{tab:main}.

\FloatBarrier
 

\begin{thebibliography}{28}
\providecommand{\natexlab}[1]{#1}
\providecommand{\url}[1]{\texttt{#1}}
\expandafter\ifx\csname urlstyle\endcsname\relax
  \providecommand{\doi}[1]{doi: #1}\else
  \providecommand{\doi}{doi: \begingroup \urlstyle{rm}\Url}\fi

\bibitem[Carreira et~al.(2019)Carreira, Noland, Hillier, and
  Zisserman]{kinetics7002019}
Jo{\~a}o Carreira, Eric Noland, Chloe Hillier, and Andrew Zisserman.
\newblock A short note on the {Kinetics-700} human action dataset.
\newblock \emph{arXiv preprint arXiv:1907.06987}, 2019.
\newblock URL \url{https://arxiv.org/abs/1907.06987}.

\bibitem[Darcet et~al.(2024)Darcet, Oquab, Mairal, and
  Bojanowski]{registers2024}
Timoth{\'e}e Darcet, Maxime Oquab, Julien Mairal, and Piotr Bojanowski.
\newblock Vision transformers need registers.
\newblock In \emph{International Conference on Learning Representations}, 2024.
\newblock URL \url{https://arxiv.org/abs/2309.16588}.

\bibitem[Doersch et~al.(2022)Doersch, Gupta, Markeeva, Recasens, Smaira, Aytar,
  ao~Carreira, Zisserman, and Yang]{tapvid2022}
Carl Doersch, Ankush Gupta, Larisa Markeeva, Adri\`a Recasens, Lucas Smaira,
  Yusuf Aytar, Jo\ ao~Carreira, Andrew Zisserman, and Yi~Yang.
\newblock Tap-vid: A benchmark for tracking any point in a video.
\newblock In \emph{NeurIPS Datasets and Benchmarks Track}, 2022.
\newblock URL \url{https://arxiv.org/abs/2211.03726}.

\bibitem[Doersch et~al.(2023)Doersch, Yang, Vecerik, Gokay, Gupta, Aytar,
  Carreira, and Zisserman]{tapir2023}
Carl Doersch, Yi~Yang, Mel Vecerik, Dilara Gokay, Ankush Gupta, Yusuf Aytar,
  Joao Carreira, and Andrew Zisserman.
\newblock Tapir: Tracking any point with per-frame initialization and temporal
  refinement.
\newblock \emph{arXiv preprint arXiv:2306.08637}, 2023.
\newblock URL \url{https://arxiv.org/abs/2306.08637}.

\bibitem[Esser et~al.(2024)Esser, Kulal, Blattmann, et~al.]{sd3}
Patrick Esser, Sumith Kulal, Andreas Blattmann, et~al.
\newblock Scaling rectified flow transformers for high-resolution image
  synthesis.
\newblock In \emph{International Conference on Machine Learning}, 2024.
\newblock URL \url{https://arxiv.org/abs/2403.03206}.

\bibitem[Greff et~al.(2022)Greff, Belletti, Beyer, Doersch, Du, Duckworth,
  Fleet, Gnanapragasam, Golemo, Herrmann, Kipf, Kundu, Lagun, Laradji, Liu,
  Meyer, Miao, Nowrouzezahrai, Oztireli, Pot, Radwan, Rebain, Sabour, Sajjadi,
  Sela, Sitzmann, Stone, Sun, Vora, Wang, Wu, Yi, Zhong, and
  Tagliasacchi]{kubric2022}
Klaus Greff, Francois Belletti, Lucas Beyer, Carl Doersch, Yilun Du, Daniel
  Duckworth, David~J. Fleet, Dan Gnanapragasam, Florian Golemo, Charles
  Herrmann, Thomas Kipf, Abhijit Kundu, Dmitry Lagun, Issam Laradji,
  Hsueh-Ti~(Derek) Liu, Henning Meyer, Yishu Miao, Derek Nowrouzezahrai, Cengiz
  Oztireli, Etienne Pot, Noha Radwan, Daniel Rebain, Sara Sabour, Mehdi S.~M.
  Sajjadi, Matan Sela, Vincent Sitzmann, Austin Stone, Deqing Sun, Suhani Vora,
  Ziyu Wang, Tianhao Wu, Kwang~Moo Yi, Fangcheng Zhong, and Andrea
  Tagliasacchi.
\newblock {Kubric}: A scalable dataset generator.
\newblock In \emph{Proceedings of the IEEE/CVF Conference on Computer Vision
  and Pattern Recognition}, 2022.
\newblock URL \url{https://arxiv.org/abs/2203.03570}.

\bibitem[Jeong et~al.(2025)Jeong, Huang, Ye, Mitra, and Ceylan]{track4gen2025}
Hyeonho Jeong, Chun-Hao~P. Huang, Jong~Chul Ye, Niloy~J. Mitra, and Duygu
  Ceylan.
\newblock {Track4Gen}: Teaching video diffusion models to track points improves
  video generation.
\newblock In \emph{Proceedings of the IEEE/CVF Conference on Computer Vision
  and Pattern Recognition}, pp.\  7276--7287, 2025.
\newblock URL
  \url{https://openaccess.thecvf.com/content/CVPR2025/html/Jeong_Track4Gen_Teaching_Video_Diffusion_Models_to_Track_Points_Improves_Video_CVPR_2025_paper.html}.

\bibitem[Karaev et~al.(2024)Karaev, Makarov, Wang, Neverova, Vedaldi, and
  Rupprecht]{cotracker3}
Nikita Karaev, Iurii Makarov, Jianyuan Wang, Natalia Neverova, Andrea Vedaldi,
  and Christian Rupprecht.
\newblock Cotracker3: Simpler and better point tracking by pseudo-labelling
  real videos.
\newblock \emph{arXiv preprint arXiv:2410.11831}, 2024.
\newblock URL \url{https://arxiv.org/abs/2410.11831}.

\bibitem[Kim et~al.(2025{\natexlab{a}})Kim, Aw, Kotar, Eyzaguirre, Lee, Liu,
  Watrous, Stojanov, Niebles, Wu, and Yamins]{kltracing2025}
Seungwoo Kim, Khai~Loong Aw, Klemen Kotar, Cristobal Eyzaguirre, Wanhee Lee,
  Yunong Liu, Jared Watrous, Stefan Stojanov, Juan~Carlos Niebles, Jiajun Wu,
  and Daniel L.~K. Yamins.
\newblock Taming generative video models for zero-shot optical flow extraction.
\newblock \emph{arXiv preprint arXiv:2507.09082}, 2025{\natexlab{a}}.
\newblock URL \url{https://arxiv.org/abs/2507.09082}.

\bibitem[Kim et~al.(2025{\natexlab{b}})Kim, Kim, Han, and Seo]{drift2025}
Youngseo Kim, Dohyun Kim, Geonhee Han, and Paul~Hongsuck Seo.
\newblock Image diffusion models exhibit emergent temporal propagation in
  videos.
\newblock \emph{arXiv preprint arXiv:2511.19936}, 2025{\natexlab{b}}.
\newblock URL \url{https://arxiv.org/abs/2511.19936}.

\bibitem[Luo et~al.(2023)Luo, Dunlap, Park, Holynski, and
  Darrell]{hyperfeatures2023}
Grace Luo, Lisa Dunlap, Dong~Huk Park, Aleksander Holynski, and Trevor Darrell.
\newblock Diffusion hyperfeatures: Searching through time and space for
  semantic correspondence.
\newblock \emph{arXiv preprint arXiv:2305.14334}, 2023.
\newblock URL \url{https://arxiv.org/abs/2305.14334}.

\bibitem[Nam et~al.(2025)Nam, Son, Chung, Kim, Jin, Hur, and
  Kim]{difftrack2025}
Jisu Nam, Soowon Son, Dahyun Chung, Jiyoung Kim, Siyoon Jin, Junhwa Hur, and
  Seungryong Kim.
\newblock Emergent temporal correspondences from video diffusion transformers.
\newblock \emph{arXiv preprint arXiv:2506.17220}, 2025.
\newblock URL \url{https://arxiv.org/abs/2506.17220}.

\bibitem[{NVIDIA}(2025)]{cosmospredict2025}
{NVIDIA}.
\newblock {Cosmos-Predict2}, 2025.
\newblock URL \url{https://github.com/nvidia-cosmos/cosmos-predict2}.

\bibitem[Oquab et~al.(2024)Oquab, Darcet, Moutakanni, et~al.]{dinov2}
Maxime Oquab, Timoth{\'e}e Darcet, Th{\'e}o Moutakanni, et~al.
\newblock {DINOv2}: Learning robust visual features without supervision.
\newblock \emph{Transactions on Machine Learning Research}, 2024.
\newblock URL \url{https://arxiv.org/abs/2304.07193}.

\bibitem[Pont-Tuset et~al.(2017)Pont-Tuset, Perazzi, Caelles, Arbel{\'a}ez,
  Sorkine-Hornung, and Gool]{davis2017}
Jordi Pont-Tuset, Federico Perazzi, Sergi Caelles, Pablo Arbel{\'a}ez, Alex
  Sorkine-Hornung, and Luc~Van Gool.
\newblock The 2017 {DAVIS} challenge on video object segmentation.
\newblock \emph{arXiv preprint arXiv:1704.00675}, 2017.
\newblock URL \url{https://arxiv.org/abs/1704.00675}.

\bibitem[Shrivastava \& Owens(2024)Shrivastava and Owens]{gmrw2024}
Ayush Shrivastava and Andrew Owens.
\newblock Self-supervised any-point tracking by contrastive random walks.
\newblock \emph{arXiv preprint arXiv:2409.16288}, 2024.
\newblock URL \url{https://arxiv.org/abs/2409.16288}.

\bibitem[Shrivastava et~al.(2025)Shrivastava, Mehta, Geng, and
  Owens]{pointprompting2025}
Ayush Shrivastava, Sanyam Mehta, Daniel Geng, and Andrew Owens.
\newblock Point prompting: Counterfactual tracking with video diffusion models.
\newblock \emph{arXiv preprint arXiv:2510.11715}, 2025.
\newblock URL \url{https://arxiv.org/abs/2510.11715}.

\bibitem[Sim{\'e}oni et~al.(2025)]{dinov3}
Oriane Sim{\'e}oni et~al.
\newblock {DINOv3}.
\newblock \emph{arXiv preprint arXiv:2508.10104}, 2025.
\newblock URL \url{https://arxiv.org/abs/2508.10104}.

\bibitem[Son et~al.(2025)Son, An, Nam, Ko, Kim, Chung, Jin, Yi, Hur, and
  Kim]{ditracker2025}
Soowon Son, Honggyu An, Jisu Nam, Hyunah Ko, Chaehyun Kim, Dahyun Chung, Siyoon
  Jin, Jung Yi, Junhwa Hur, and Seungryong Kim.
\newblock Probing and leveraging video diffusion transformer features for
  robust point tracking.
\newblock \emph{arXiv preprint arXiv:2512.20606}, 2025.
\newblock URL \url{https://arxiv.org/abs/2512.20606}.

\bibitem[Song et~al.(2021)Song, Meng, and Ermon]{ddim2021}
Jiaming Song, Chenlin Meng, and Stefano Ermon.
\newblock Denoising diffusion implicit models.
\newblock In \emph{International Conference on Learning Representations}, 2021.
\newblock URL \url{https://arxiv.org/abs/2010.02502}.

\bibitem[Stojanov et~al.(2025)Stojanov, Wendt, Kim, Venkatesh, Feigelis, Wu,
  and Yamins]{optcwm2025}
Stefan Stojanov, David Wendt, Seungwoo Kim, Rahul Venkatesh, Kevin Feigelis,
  Jiajun Wu, and Daniel~LK Yamins.
\newblock Self-supervised learning of motion concepts by optimizing
  counterfactuals.
\newblock \emph{arXiv preprint arXiv:2503.19953}, 2025.
\newblock URL \url{https://arxiv.org/abs/2503.19953}.

\bibitem[Tang et~al.(2023)Tang, Jia, Wang, Phoo, and Hariharan]{dift2023}
Luming Tang, Menglin Jia, Qianqian Wang, Cheng~Perng Phoo, and Bharath
  Hariharan.
\newblock Emergent correspondence from image diffusion.
\newblock \emph{arXiv preprint arXiv:2306.03881}, 2023.
\newblock URL \url{https://arxiv.org/abs/2306.03881}.

\bibitem[Tumanyan et~al.(2024)Tumanyan, Singer, Bagon, and
  Dekel]{dinotracker2024}
Narek Tumanyan, Assaf Singer, Shai Bagon, and Tali Dekel.
\newblock Dino-tracker: Taming dino for self-supervised point tracking in a
  single video.
\newblock \emph{arXiv preprint arXiv:2403.14548}, 2024.
\newblock URL \url{https://arxiv.org/abs/2403.14548}.

\bibitem[{WanTeam}(2025)]{wan2025}
{WanTeam}.
\newblock Wan: Open and advanced large-scale video generative models.
\newblock \emph{arXiv preprint arXiv:2503.20314}, 2025.
\newblock URL \url{https://arxiv.org/abs/2503.20314}.

\bibitem[Yang et~al.(2024)Yang, Teng, Zheng, Ding, Huang, Xu, Yang, Hong,
  Zhang, Feng, Yin, Gu, Zhang, Wang, Cheng, Liu, Xu, Dong, and
  Tang]{cogvideox2024}
Zhuoyi Yang, Jiayan Teng, Wendi Zheng, Ming Ding, Shiyu Huang, Jiazheng Xu,
  Yuanming Yang, Wenyi Hong, Xiaohan Zhang, Guanyu Feng, Da~Yin, Xiaotao Gu,
  Yuxuan Zhang, Weihan Wang, Yean Cheng, Ting Liu, Bin Xu, Yuxiao Dong, and Jie
  Tang.
\newblock Cogvideox: Text-to-video diffusion models with an expert transformer.
\newblock \emph{arXiv preprint arXiv:2408.06072}, 2024.
\newblock URL \url{https://arxiv.org/abs/2408.06072}.

\bibitem[Yuan et~al.(2025)Yuan, Yang, Chen, Yao, and Qian]{heft2025}
Tianyu Yuan, Yuanbo Yang, Lin-Zhuo Chen, Yao Yao, and Zhuzhong Qian.
\newblock Denoise to track: Harnessing video diffusion priors for robust
  correspondence.
\newblock \emph{arXiv preprint arXiv:2512.04619}, 2025.
\newblock URL \url{https://arxiv.org/abs/2512.04619}.

\bibitem[Zhang et~al.(2025)Zhang, Zhang, Chung, Kweon, Kim, and Mao]{ted2025}
Chenshuang Zhang, Kang Zhang, Joon~Son Chung, In~So Kweon, Junmo Kim, and
  Chengzhi Mao.
\newblock Video diffusion models excel at tracking similar-looking objects
  without supervision.
\newblock In \emph{Advances in Neural Information Processing Systems}, 2025.
\newblock URL \url{https://arxiv.org/abs/2512.02339}.

\bibitem[Zholus et~al.(2025)Zholus, Doersch, Yang, Koppula, Patraucean, He,
  Rocco, Sajjadi, Chandar, and Goroshin]{tapnext2025}
Artem Zholus, Carl Doersch, Yi~Yang, Skanda Koppula, Viorica Patraucean,
  Xu~Owen He, Ignacio Rocco, Mehdi S.~M. Sajjadi, Sarath Chandar, and Ross
  Goroshin.
\newblock Tapnext: Tracking any point (tap) as next token prediction.
\newblock \emph{arXiv preprint arXiv:2504.05579}, 2025.
\newblock URL \url{https://arxiv.org/abs/2504.05579}.

\end{thebibliography}
\end{document}